\documentclass[10pt,twocolumn,letterpaper]{article}

\usepackage[pagenumbers]{cvpr}
\usepackage{tabularx}
\usepackage{multirow}
\usepackage{wrapfig}
\usepackage{etoc}
\definecolor{cvprblue}{rgb}{0.21,0.49,0.74}
\usepackage[pagebackref,breaklinks,colorlinks,allcolors=cvprblue]{hyperref}

\def\confName{CVPR}
\def\confYear{2027}

\title{Padding Picks a Corner: Understanding and Mitigating the Corner Sink in Hierarchical Vision Transformers}

\author{
Ziang Fu$^{1,*}$ \quad
Yanbin Liu$^{2,*}$ \quad
Xiaolin Zhang$^{3}$ \quad
Bao Trung Nguyen$^{1}$ \quad
Xin Yu$^{4}$ \quad
Ling Chen$^{2}$\\
$^{1}$Auckland University of Technology \quad
$^{2}$University of Technology Sydney\\
$^{3}$Shandong University of Science and Technology \quad
$^{4}$University of Adelaide\\
{\small $^{*}$Corresponding authors: \tt ziang.fu@autuni.ac.nz \quad yanbin.liu@uts.edu.au}
}
\makeatletter
\apptocmd{\@maketitle}{\vspace{-20pt}
\begin{minipage}{\textwidth}
\centering
\includegraphics[width=\linewidth]{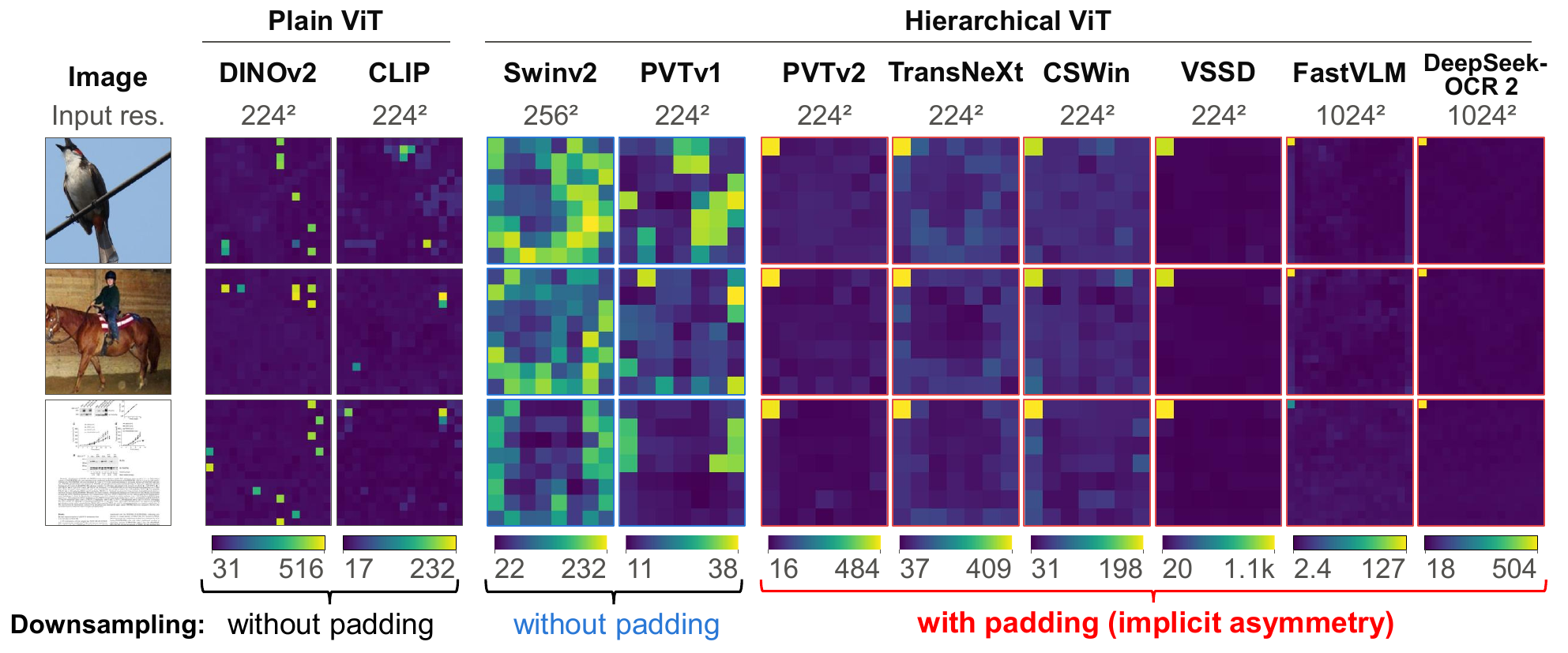}
\captionsetup{type=figure,skip=0.5pt}
\caption{
\textbf{The Corner Sink across architectures.}
Token $\ell_2$-norm maps reveal a striking spatial pattern: HViTs with padded downsampling (\textcolor{red}{red}; implicit asymmetry) consistently exhibit a fixed high-norm token at the top-left corner, unlike plain ViTs and HViTs without padded downsampling. We term this recurring phenomenon the \emph{Corner Sink}.
}
\label{fig:crossarch}
\end{minipage}
\par\vspace{12pt}
}{}{}
\makeatother
\begin{document}
\etocdepthtag.toc{main}
\maketitle
\flushbottom
\begin{abstract}

High-norm outliers and attention sinks in plain ViTs have been well studied and motivated register-based approaches. Hierarchical ViTs (HViTs) improve efficiency through progressive spatial reduction and convolutional operators, but how these architectural choices shape sink behavior remains less understood. In this paper, we uncover a distinct phenomenon, the \textbf{Corner Sink}: HViTs with padded downsampling consistently develop a high-norm token at the top-left corner across inputs and architectures. To understand this behavior, we conduct a controlled study of PVTv2 and trace its lifecycle from corner-feature formation to attention-sink selection. We find that asymmetric padding exposure induces padding-sensitive convolutional responses that progressively form and amplify a shared corner component. A learned query bias then selects this component as a persistent attention sink. We further show that corner-feature formation and sink selection are distinct but connected. Based on this insight, we introduce two complementary training-free interventions. \textbf{Dual-Padding Register} (DPR) separates the sink from spatial features, while \textbf{Informative Value Readout} (IVR) makes its readout image-dependent. DPR suppresses corner dominance across diverse HViTs and yields cleaner spatial representations. Combined with IVR, it improves frozen-backbone segmentation and depth estimation while largely preserving classification accuracy.

\end{abstract}

\section{Introduction}
\label{sec:intro}

High-norm outlier tokens and attention sinks have received growing attention in plain Vision Transformers (ViTs), where they can introduce artifacts in feature and attention maps~\cite{darcet2024registers,jiang2026vision}. These outliers often emerge at image-dependent locations and can encode global image information despite weak local semantics. Darcet \etal~\cite{darcet2024registers} introduced learned register tokens to separate such representations from image patches, inspiring subsequent approaches based on feature denoising, model repair, and improved register design~\cite{yang2024denoising,wang2024sinder,yan2025selfdistilled,shi2026morethanregisters}. More recently, Jiang \etal~\cite{jiang2026vision} traced high-norm outliers to sparse register neurons and showed that register-like behavior can be induced at test time without retraining. Together, these studies have substantially advanced current understanding and mitigation of high-norm artifacts in plain ViTs.

However, the behavior of attention sinks in hierarchical ViTs (HViTs) remains less understood. HViTs differ from plain ViTs through progressive spatial reduction and hierarchical feature transformations, often combining attention with convolutional operators for efficient multi-scale representation learning~\cite{liu2021swin,wang2022pvt}. Recent cross-architectural studies suggest that high-norm outliers in HViTs can exhibit different properties from those in plain ViTs~\cite{baxevanakis2026all}, while convolutional padding is known to introduce spatially dependent boundary effects~\cite{kayhan2020translation,alsallakh2021mindpad}. Nonetheless, how these architectural characteristics shape persistent outliers and attention-sink behavior remains unclear.

In this work, we uncover a distinct phenomenon in HViTs, which we term the \textbf{Corner Sink}. As shown in Fig.~\ref{fig:crossarch}, HViTs with padded downsampling consistently develop a high-norm token at the top-left (TL) corner across inputs and architectures. Unlike the image-dependent outliers commonly observed in plain ViTs, this response is spatially fixed and is absent from the examined HViTs without padded downsampling. This raises two key questions: what architectural mechanisms produce this persistent corner representation, and how does it subsequently become an attention sink?

To answer these questions, we conduct a controlled study on the PVTv2 architecture~\cite{wang2022pvt}, a representative HViT containing the relevant padded and convolutional operators. We find that asymmetric padding exposure induces padding-sensitive convolutional responses, which progressively form and amplify a shared TL component. A learned query bias subsequently selects this representation as a persistent attention sink. Importantly, corner-feature formation and sink selection are distinct but connected mechanisms.

Based on these findings, we introduce two complementary training-free interventions. \emph{Dual-Padding Register} (DPR) targets the padding-sensitive operators that form the corner component, suppressing it in spatial features while preserving the learned sink in an auxiliary register. \emph{Informative Value Readout} (IVR) makes the sink readout image-dependent while retaining its learned attention allocation. DPR suppresses corner dominance and restores spatial structure across diverse HViTs. Combined with IVR, it improves frozen-backbone segmentation and depth estimation while largely preserving classification accuracy.

Our contributions are summarized as follows:
\begin{itemize}
    \item We identify the \emph{Corner Sink}, a spatially fixed top-left high-norm phenomenon associated with padded downsampling, and demonstrate its recurrence across diverse HViTs in both vision and vision-language models.
    \item Through a controlled study on PVTv2, we trace corner-feature formation to asymmetric padding exposure and padding-sensitive convolutional responses, and subsequent sink selection to learned query bias.
    \item We introduce two complementary training-free interventions, DPR and IVR, which suppress corner dominance, restore spatial structure, and improve frozen-backbone dense prediction with minimal loss in classification accuracy.
\end{itemize}

\section{Related Work}
\label{sec:related}

\paragraph{High-norm tokens and registers.}
High-norm tokens in ViTs often emerge in low-information regions and encode global information, motivating the introduction of learned registers~\cite{darcet2024registers}. Subsequent studies have addressed such feature artifacts through positional denoising, weight regularization, and register-based approaches~\cite{yang2024denoising,wang2024sinder,yan2025selfdistilled}. Registers have also been explored in small ViTs, Vision Mamba, and pixel-space diffusion transformers~\cite{bach2025registers,wang2025mamba,starodubcev2026registers}, while random registers have been used to improve cross-domain few-shot transfer through attention perturbation~\cite{yi2025random}. Test-time registers (TTR) further redirect outlier-associated activations from spatial tokens to an additional register token without retraining~\cite{jiang2026vision}. Cross-architectural studies reveal distinct outlier behaviors in ViTs and HViTs, including spatial localization and positional information in PVTv2~\cite{baxevanakis2026all}. Building on these observations, we investigate the formation of padding-induced Corner Outliers in HViTs.

\paragraph{Padding and implicit positional information.}
Boundary artifacts have long been studied in image restoration~\cite{aghdasi1996reduction}. In CNNs, boundary effects and padding can encode absolute positional information~\cite{kayhan2020translation,islam2020position,islam2024position}. Beyond this positional effect, \emph{Mind the Pad}~\cite{alsallakh2021mindpad} shows that uneven padding exposure during padded downsampling can induce spatial biases and asymmetric learned filters. At the filter level, \emph{Padding-aware Neurons}~\cite{garciagasulla2023pan} further shows that networks can learn to recognize specific padding patterns. These findings are particularly relevant to many HViTs, which incorporate padded downsampling and depthwise convolutions that provide implicit positional information~\cite{chu2023cpvt,wang2022pvt,li2023localvit}.

\paragraph{Attention sinks and massive activations.}
Attention sinks attract disproportionate attention, often independent of semantic relevance~\cite{xiao2024efficient}, whereas massive activations can provide nearly input-independent bias contributions~\cite{sun2024massive}. Sinks may arise through key biases with limited informative value transfer~\cite{gu2025attention}, and need not coincide with massive activations~\cite{sun2026spike}. By directing attention to tokens with near-zero value contributions, they can also act as implicit gates that attenuate attention-head updates~\cite{bondarenko2023quantizable,sun2026spike,fu2026attention}. Architecture further shapes these dynamics: hybrid linear-attention LLMs exhibit activation spikes before full-attention layers and plateaus across intermediate linear-attention layers~\cite{su2026massive}. Attention sinks have also been exploited for efficient LLM inference~\cite{xiao2024efficient,xiao2025duoattention}, visual grounding and reasoning~\cite{kang2025see}, grounded decoding~\cite{shukla2026sage}, and semantic readout from ViT sink tokens~\cite{luo2026sink}. We study how padding-induced corner representations become persistent sinks in HViTs and enable informative readout.

\begin{table}[!t]
\centering
\small
\setlength{\tabcolsep}{0pt}
\begin{tabular}{@{}l@{\hspace{12pt}}r@{\hspace{14pt}}r@{}}
\toprule
Model & $R_{\mathrm{TL}}$ & $P_{\mathrm{TL}}$ (\%) \\
\midrule
\multicolumn{3}{l}{\textit{Plain ViTs}} \\
DINOv2 & 0.10 & 0.0 \\
CLIP & 0.11 & 0.0 \\
\midrule
\multicolumn{3}{l}{\textit{HViTs without padded downsampling}} \\
SwinV2 & 0.36 & 0.0 \\
PVTv1 & 0.46 & 2.0 \\
\midrule
\multicolumn{3}{l}{\textit{HViTs with padded downsampling}} \\
PVTv2 & 7.34 & 100.0 \\
TransNeXt & 3.09 & 100.0 \\
CSWin & 2.39 & 100.0 \\
VSSD & 16.06 & 100.0 \\
FastVLM & 7.00 & 100.0 \\
DeepSeek-OCR-2 & 15.04 & 100.0 \\
\bottomrule
\end{tabular}
\caption{
\textbf{Cross-architecture prevalence of the Corner Sink.}
$R_{\mathrm{TL}}$ measures how strongly the top-left (TL) token norm exceeds the strongest non-TL token, while $P_{\mathrm{TL}}$ measures how frequently TL is the maximum-norm token across images (Eq.~\ref{eq:corner_metrics}). Larger $R_{\mathrm{TL}}$ indicates stronger TL norm dominance, and $P_{\mathrm{TL}}=100\%$ means TL has the largest norm in every evaluated image. All examined HViTs with padded downsampling exhibit a strong and spatially consistent TL signature of the Corner Sink.
}
\label{tab:cross_arch_statistics}
\end{table}

\section{Characterizing Corner Sink}
\label{sec:characterization}

We examine three groups of visual encoders to characterize the spatial behavior of high-norm tokens across architectures: plain ViTs (DINOv2~\cite{oquab2024dinov2} and CLIP~\cite{radford2021learning}), hierarchical encoders without padded downsampling (SwinV2~\cite{liu2022swin} and PVTv1~\cite{wang2021pyramid}), and encoders with padded downsampling (PVTv2~\cite{wang2022pvt}, TransNeXt~\cite{shi2024transnext}, CSWin~\cite{dong2022cswin}, VSSD~\cite{shi2025vssd}, and the visual encoders of FastVLM~\cite{vasu2025fastvlm} and DeepSeek-OCR-2~\cite{wei2026deepseek}). Following prior studies of high-norm outliers~\cite{darcet2024registers,jiang2026vision}, we visualize spatial maps of token $\ell_2$ norms. Unless otherwise specified, features are extracted from the final block before final normalization.

\textbf{Spatial Observations.}
As shown in \cref{fig:crossarch}, the three groups exhibit distinct spatial patterns. Plain ViTs show scattered high-norm tokens at image-dependent locations, while hierarchical encoders without padded downsampling exhibit elevated norms over contiguous background regions. In contrast, encoders with padded downsampling consistently show pronounced top-left (TL) peaks across inputs.

\textbf{Quantifying Corner Outliers.}
Motivated by this persistent TL pattern, we quantify both its relative norm strength and spatial consistency. Let $x_p^{(i)}$ denote the token feature at position $p$ in image $i$, and define the per-image norm ratio
\begin{equation}
r_i=
\frac{|x_{\mathrm{TL}}^{(i)}|_2}
{\max_{p\neq\mathrm{TL}}|x_p^{(i)}|_2}.
\end{equation}
Over $N$ images, we compute
\begin{equation}
R_{\mathrm{TL}}=\frac{1}{N}\sum_{i=1}^{N}r_i,\quad
P_{\mathrm{TL}}=\frac{1}{N}\sum_{i=1}^{N}\mathbb{I}[r_i>1].
\label{eq:corner_metrics}
\end{equation}
Here, $\mathbb{I}$ denotes the indicator function. $R_{\mathrm{TL}}$ measures the TL norm relative to the strongest non-TL token, while $P_{\mathrm{TL}}$ measures the fraction of images for which TL has the largest token norm.

\textbf{Cross-Architecture Statistics.}
We compute these metrics on 1,000 ImageNet-1K validation images per model~\cite{russakovsky2015imagenet}, except for DeepSeek-OCR-2, which is evaluated on 1,000 document images from OmniDocBench~\cite{ouyang2412omnidocbench}. As summarized in Tab.~\ref{tab:cross_arch_statistics}, all examined encoders with padded downsampling exhibit $R_{\mathrm{TL}}>2$ and $P_{\mathrm{TL}}=100\%$, indicating strong and consistently localized TL norm dominance. In contrast, plain ViTs and HViTs without padded downsampling show $R_{\mathrm{TL}}<1$ and $P_{\mathrm{TL}}\leq2\%$. Together, these results reveal a strong empirical association between padded downsampling and the TL signature of the Corner Sink across architectures.

\section{Understanding Corner Sink}
\label{sec:understanding}
\begin{figure}[!t]
    \centering
    \includegraphics[width=\linewidth]{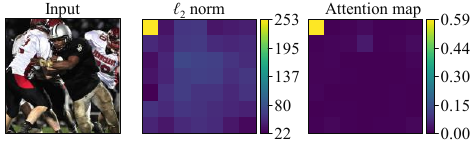}
    \caption{
    \textbf{Corner Sink in PVTv2-B2-NoSN.}
    A representative input shows the characteristic pattern: a high-norm top-left (TL) token in the spatial feature map accompanied by concentrated attention at the same location.
    }
    \label{fig:nosn_example}
\end{figure}

\begin{figure*}[t]
    \centering
    \begin{minipage}[t]{0.49\textwidth}
        \centering
        \begin{minipage}[c][36mm][c]{\linewidth}
            \centering
            \includegraphics[width=\linewidth,height=35mm,keepaspectratio]{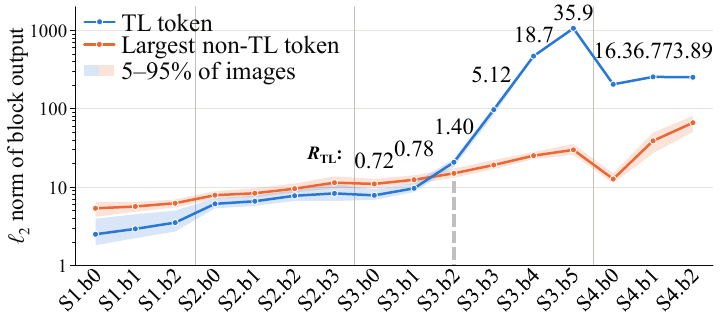}
        \end{minipage}
        \par{\small (a) Block-wise norm dynamics}
    \end{minipage}
    \hfill
    \begin{minipage}[t]{0.49\textwidth}
        \centering
        \begin{minipage}[c][36mm][c]{\linewidth}
            \centering
            \includegraphics[width=\linewidth,height=35mm,keepaspectratio]{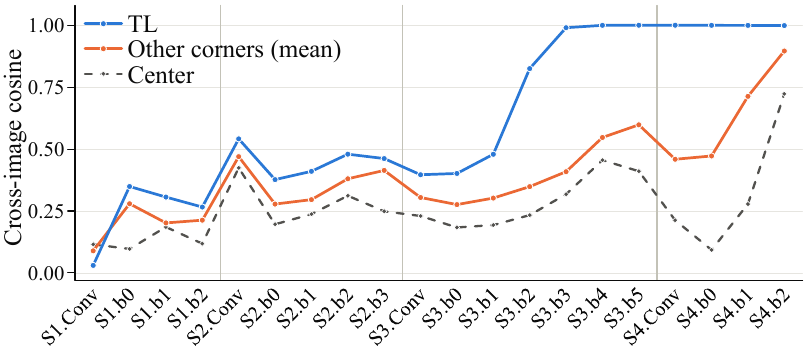}
        \end{minipage}
        \par{\small (b) Cross-image consistency}
    \end{minipage}
    \par\vspace{3mm}
    \begin{minipage}[t]{0.32\textwidth}
        \centering
        \begin{minipage}[c][36mm][c]{\linewidth}
            \centering
            \includegraphics[width=\linewidth,height=35mm,keepaspectratio]{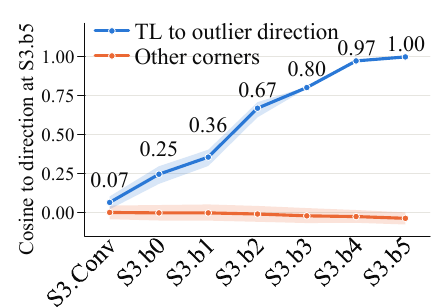}
        \end{minipage}
        \par{\small (c) Outlier direction alignment}
    \end{minipage}
    \hfill
    \begin{minipage}[t]{0.32\textwidth}
        \centering
        \begin{minipage}[c][36mm][c]{\linewidth}
            \centering
            \includegraphics[width=\linewidth,height=35mm,keepaspectratio]{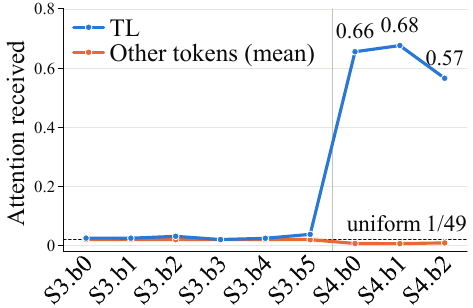}
        \end{minipage}
        \par{\small (d) Attention received per key}
    \end{minipage}
    \hfill
    \begin{minipage}[t]{0.32\textwidth}
        \centering
        \begin{minipage}[c][36mm][c]{\linewidth}
            \def\CornerInfoInline{1}
            \ifdefined\CornerInfoInline\else
\begin{table}[t]
\fi
\centering
\small
\setlength{\tabcolsep}{8pt}
\begin{tabular*}{\linewidth}{@{\extracolsep{\fill}}lc@{}}
\toprule
Token & Cls. top-1 (\%) $\uparrow$ \\
\midrule
TL (outlier) & \textbf{77.0} \\
TR & 61.9 \\
BL & 64.3 \\
BR & 65.6 \\
Normal & 65.5 \\
\midrule
GAP & 79.4 \\
\bottomrule
\end{tabular*}
\ifdefined\CornerInfoInline\else
\caption{\textbf{Global information in individual tokens.} Post-LN linear classification accuracy. Normal averages non-corner spatial positions.}
    \label{tab:corner_info}
\end{table}
\fi

        \end{minipage}
        \par{\small (e) Global information (Post-LN)}
    \end{minipage}
    \caption{
    \textbf{Lifecycle of the Corner Sink.}
    (a) Block-wise growth of the top-left (TL) token norm. (b) Cross-image cosine similarity of different tokens. (c) Progressive alignment with the final Stage-3 TL direction (S3.b5). (d) Attention received per key, showing the transition of TL into an attention sink in Stage 4. (e) Post-LN linear-probe accuracy, showing that the TL token retains global image information. Statistics in (a--d) use 1,000 ImageNet validation images; Normal in (e) averages non-corner spatial tokens.
    }
    \label{fig:corner_dynamics}
\end{figure*}

For controlled analysis, we use \textbf{PVTv2-B2-NoSN}, which removes the Stage-1--3 output LayerNorms while retaining all other normalization layers, bringing its normalization closer to plain pre-norm ViTs~\cite{oquab2024dinov2,touvron2022deit}. Retrained with the original recipe, it preserves the characteristic corner outlier and attention-sink behavior (Fig.~\ref{fig:nosn_example}) while achieving accuracy comparable to the retrained baseline.

\begin{figure*}[!t]
    \centering
    \includegraphics[width=0.85\linewidth]{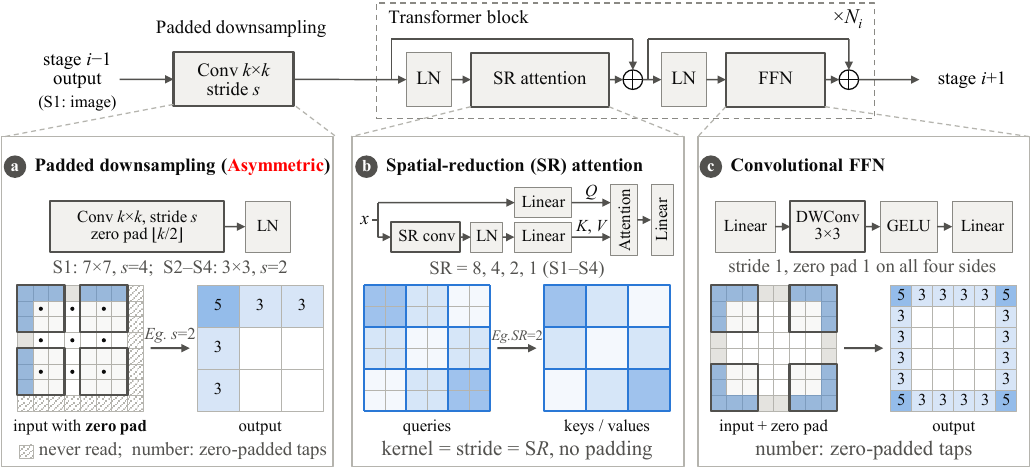}
    \caption{
    \textbf{PVTv2 as a representative HViT with Corner Sink mechanisms.}
    It combines padded hierarchical downsampling and convolutional spatial operators. (a) Strided downsampling accesses zero padding asymmetrically. (b) Spatial-reduction (SR) attention downsamples keys and values without padding. (c) Stride-one depthwise convolution accesses padding symmetrically. Grid numbers count zero-padded entries within each convolution window.
    }
    \label{fig:structure}
\end{figure*}

\Cref{fig:structure} summarizes the key architectural components relevant to our analysis: padded downsampling, spatial-reduction (SR) attention, and convolutional FFNs. Unless otherwise specified, all subsequent analyses use PVTv2-B2-NoSN on 1,000 ImageNet validation images; training details and baseline comparisons are provided in the appendix.

\subsection{Lifecycle of Corner Sink}
\label{sec:corner_evolution}

We trace the evolution of the Corner Sink from its initial emergence as a high-norm corner representation to its eventual role as an attention sink, as summarized in Fig.~\ref{fig:corner_dynamics}. We denote block $j$ in Stage $s$ as S$s$.b$j$, with stage indices starting at 1 and block indices at 0.

\textbf{Corner Outliers emerge in intermediate layers and persist into later stages.}
As shown in \cref{fig:corner_dynamics}(a), the TL token exhibits no norm dominance in Stages 1--2 ($R_{\mathrm{TL}}<1$), but rises sharply in Stage 3, reaching $R_{\mathrm{TL}}=35.9$ at S3.b5. Non-TL norms increase more gradually, indicating spatially selective rather than uniform amplification. After Stage-4 downsampling, $R_{\mathrm{TL}}$ decreases to 21.9 and further to 3.89 by S4.b2, while TL remains the dominant token.

\textbf{TL features become increasingly consistent across images.}
As shown in \cref{fig:corner_dynamics}(b), the cross-image cosine similarity of TL features increases markedly during Stage 3, unlike other corners and the center. Meanwhile, in \cref{fig:corner_dynamics}(c), alignment with the final S3.b5 TL direction rises from 0.07 to 0.67 by S3.b2, when $R_{\mathrm{TL}}$ is only 1.40. The alignment subsequently approaches one as $R_{\mathrm{TL}}$ grows to 35.9 (\cref{fig:corner_dynamics}(a)), indicating that a shared TL direction forms before its magnitude is strongly amplified.

\textbf{Corner Outliers are subsequently selected as attention sinks.}
As shown in \cref{fig:corner_dynamics}(d), TL receives 66\% of attention at S4.b0, over 32 times the uniform share of $1/49$ over the $7\times7$ spatial feature map. This sharp concentration emerges only after the Stage-3 norm growth. We hypothesize that Stage-3 spatial reduction (SR=2) delays sink formation by mixing TL with neighboring tokens into a shared key. Once SR is removed in Stage 4 (SR=1), TL becomes an individual key and is strongly selected by attention.

\textbf{Corner Outliers retain global image information.}
Despite their strong positional consistency, Corner Outliers remain informative about image content. As shown in \cref{fig:corner_dynamics}(e), a linear probe on Post-LN TL features achieves 77.0\% top-1 accuracy, outperforming normal spatial tokens by 11.5 percentage points. This suggests that the TL token carries globally useful image information rather than serving solely as a positional artifact.

\subsection{Padding-Induced Corner Formation}
\label{sec:padding_formation}

We next investigate how the architectural operations in Fig.~\ref{fig:structure} give rise to the corner representation observed above, focusing on its formation and amplification.

\textbf{Padded downsampling creates asymmetric padding exposure.}
As illustrated in \cref{fig:structure}(a), PVTv2 uses a $7\times7$ convolution with stride 4 and padding 3 in Stage 1, followed by $3\times3$ convolutions with stride 2 and padding 1 in Stages 2--4. For the even-sized feature maps considered here, these operations sample zero padding \textbf{asymmetrically} despite using symmetric padding. Specifically, the top and left padding are accessed, while the bottom and right padding remain unused. \emph{In the $3\times3$ example, the TL output accesses \textbf{five padded} entries, compared with \textbf{three} along the top or left edge and \textbf{none} at the bottom-right}.

More generally, for kernel size $k_\ell$, stride $s_\ell$, padding $p_\ell$, and input resolution $H_\ell\times W_\ell$, this asymmetry occurs when
\begin{equation*}
k_\ell = 2s_\ell-1, p_\ell=s_\ell-1,
H_\ell \bmod s_\ell = 0,
W_\ell \bmod s_\ell = 0.
\label{eq:padded_downsampling_relation}
\end{equation*}
Under these conditions, the TL output accesses $k_\ell^2-s_\ell^2$ padded entries, whereas the bottom-right accesses none.

\begin{wrapfigure}{r}{0.32\columnwidth}
    \vspace{-16pt}
    \centering
    \includegraphics[width=\linewidth]{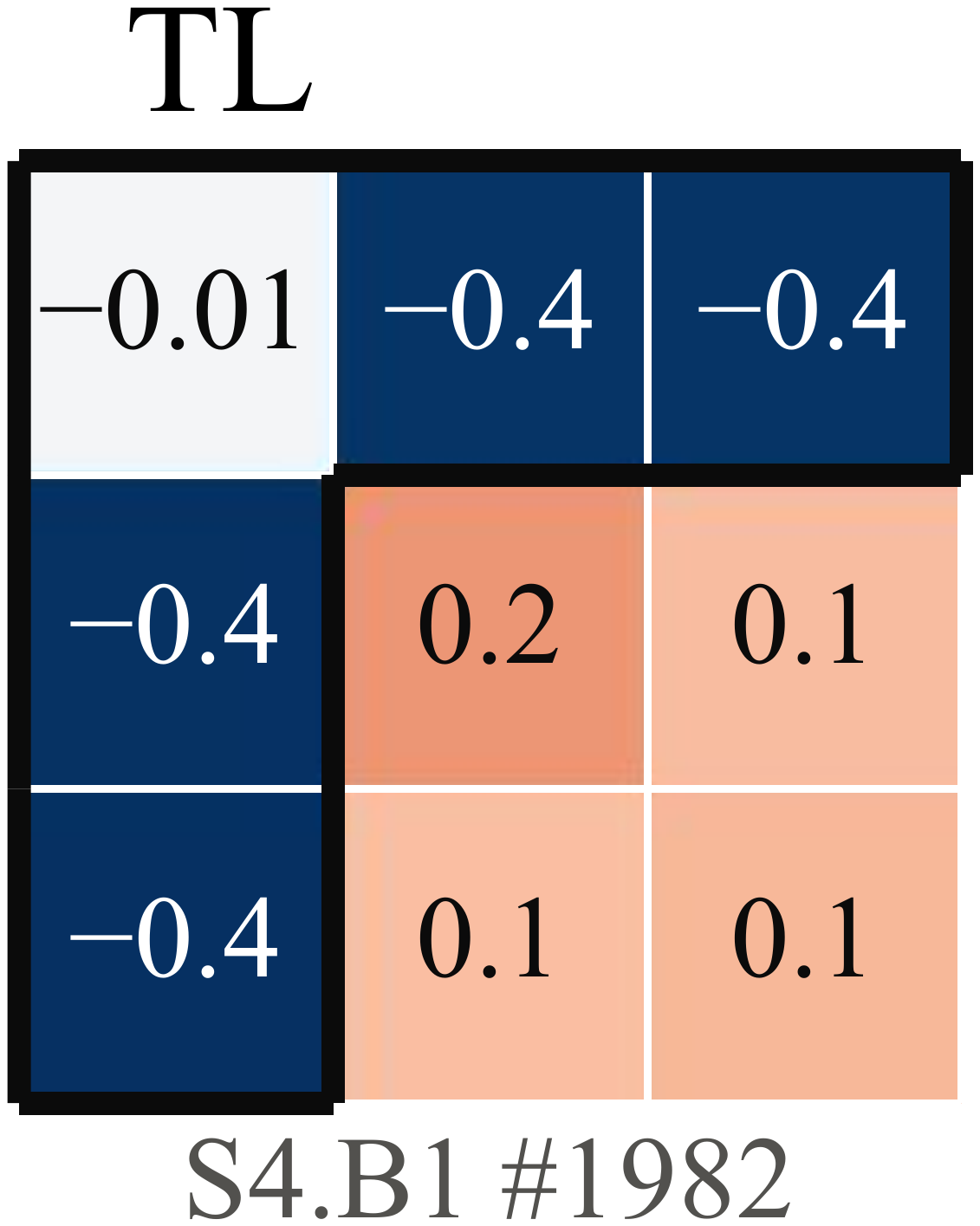}
    \vspace{-6pt}
    \caption{
    \textbf{TL-selective kernels.}
    Inverse-L negative weights aligned with TL padding.
    }
    \label{fig:tl_kernels}
    \vspace{-14pt}
\end{wrapfigure}

\begin{figure*}[t]
    \centering
    \def\PaddingFiguresInline{1}
    \begin{minipage}[t]{0.48\textwidth}
        \vspace{0pt}
        \input{figures/tex/fig_pad_distribution_shift}
    \end{minipage}
    \hfill
    \begin{minipage}[t]{0.48\textwidth}
        \vspace{0pt}
        \input{figures/tex/fig_pad_replicate_norm_shift}
    \end{minipage}
\end{figure*}

\textbf{Learned DWConvs selectively respond to TL padding patterns.}
Unlike padded downsampling, the $3\times3$ DWConvs in FFNs use stride 1 with symmetric padding, exposing all four corners to five padded entries in different spatial arrangements (\cref{fig:structure}(c)). To identify padding-sensitive channels, we compare zero and replicate padding with identical inputs and fixed weights. We select channels whose corner activation exceeds the 99.9th percentile of interior GELU activations in at least 50\% of images under zero padding, but in at most 10\% under replicate padding. After excluding edge-wide and multi-corner responses, we identify 17 TL-specific channels across all DWConv layers, versus only 1--3 at each other corner.
Representative TL-selective kernels exhibit L-shaped negative weights aligned with the padded positions (Fig.~\ref{fig:tl_kernels}). Zero padding removes these inhibitory contributions and amplifies the TL response. Thus, the learned kernels are sensitive to padding orientation, not merely the number of padded entries. Detailed selection criteria and more kernels are provided in the supplementary material.

\textbf{Zero-padding responses accumulate into a corner-specific component.}
We measure whether the feature at position $p$ is dominated by a stable positional component or by image-dependent variation. Specifically, we decompose its variation across images into a mean shift from interior features, with magnitude $d_p$, and the remaining image-dependent variation, measured by $s_p^2$. We define
\begin{equation}
K_p=\frac{d_p^2}{d_p^2+s_p^2},
\label{eq:corner_consistency_energy}
\end{equation}
where larger $K_p$ indicates stronger dominance of the shared position-dependent component.

As shown in \cref{fig:pad_distribution_shift}, zero padding shifts the Stage-3 TL features further from the interior distribution while reducing their image-dependent variation. Relative to replicate padding, this increases $K_{\mathrm{TL}}$ from 0.31 to 0.57, showing that a single padding-sensitive DWConv can strengthen the TL-specific component.

\cref{fig:pad_replicate_norm_shift} further shows how this component accumulates across Stage 3. $K_{\mathrm{TL}}$ rises from 0.26 at the stage entrance to nearly one, with the largest increases occurring after successive FFN updates, while the other corners remain below 0.3. Replacing zero padding with replicate padding in all six Stage-3 DWConvs suppresses this growth, leaving $K_{\mathrm{TL}}=0.31$ at S3.b5. Together, these results connect local padding-sensitive DWConv responses to the progressive formation of the shared TL component.

\subsection{From Corner Sink to Attention Sinks}
\label{sec:corner_sink_mechanism}

Having examined how the corner representation forms, we next ask why it attracts attention from many spatial queries.

\textbf{Query bias creates a shared preference for the TL key.}
In Stage 4, spatial reduction is disabled (SR=1), so the TL token becomes an individual key (\cref{fig:structure}(b)). We find that the learned query bias $b_q$ is strongly aligned with the TL key, with cosine similarity of 0.84--0.86 across Stage-4.

For a query $q_i=W_q\hat{x}_i+b_q$, the attention logit to key $k_j$ contains the bias term $b_q^\top k_j$ in addition to the content-dependent term. Because the same $b_q$ is added to every query, a larger $b_q^\top k_{\mathrm{TL}}$ gives the TL key a common logit advantage across all query positions. We quantify this advantage relative to the mean non-TL key as
\begin{equation}
M_b=\frac{b_q^\top(k_{\mathrm{TL}}-\bar{k})}{\sqrt{d_h}},
\label{eq:query_bias_tl_preference}
\end{equation}
where $\bar{k}$ denotes the mean non-TL key and $d_h$ is the attention-head dimension. Thus, once the distinctive TL representation has formed, the learned query bias consistently favors it across spatial queries, causing the Corner Outlier to act as an attention sink.

\begin{table}[t]
\centering
\small
\setlength{\tabcolsep}{6pt}
\begin{tabular}{@{}lccc@{}}
\toprule
& \multicolumn{3}{c}{TL attention share (\%)} \\
\cmidrule(lr){2-4}
Block & Original & $b_q$ only & w/o $M_b$ \\
\midrule
S4.b0 & 65.6 & 64.3 & 4.9 \\
S4.b1 & 67.6 & 67.6 & 5.7 \\
S4.b2 & 56.7 & 60.4 & 4.9 \\
\bottomrule
\end{tabular}
\caption{
\textbf{Query bias drives TL sink selection.}
Mean top-left (TL) attention share over 1,000 images and eight heads, excluding TL queries. Using $b_q$ alone nearly reproduces the original TL attention, while removing its bias-induced advantage $M_b$ reduces the share to about 5\%.
}
\label{tab:query_bias_sink}
\end{table}

The ablations in \cref{tab:query_bias_sink} show that using $b_q$ alone nearly reproduces the original TL attention share, whereas removing $M_b$ reduces it to 4.9--5.7\%.
This suggests that the attention sink is largely driven by a shared query-bias preference for the distinctive TL key, rather than requiring each query's content-dependent component to independently select TL.

\textbf{Attention-sink selection is separable from high-norm dominance.}
Removing the TL preference throughout Stage 4 reduces ImageNet top-1 accuracy by 4.42 percentage points, while the TL norm remains nearly unchanged (252 versus 260).
Thus, suppressing the learned attention preference substantially affects model performance without eliminating the high-norm Corner Outlier.
These findings indicate that corner-specific feature formation and attention-sink selection are distinct but connected mechanisms, motivating interventions that suppress spatial artifacts while preserving the learned sink functionality.

\section{Mechanism-Guided Interventions}
\label{sec:intervention}

The above analysis reveals two separable mechanisms: padding-driven corner formation and attention-based sink selection. This motivates \emph{Dual-Padding Register} (DPR) and \emph{Informative Value Readout} (IVR), which target these two mechanisms. DPR removes the spatial artifact, while IVR makes the preserved sink more informative.

\subsection{Dual-Padding Register (DPR)}
\label{sec:dpr}

\begin{figure}[t]
  \centering
  \includegraphics[width=0.90\linewidth]{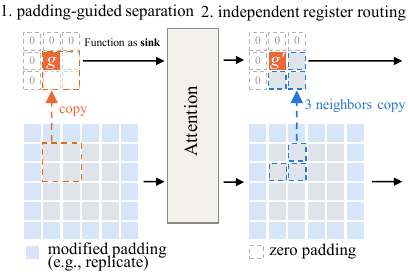}
  \caption{
  \textbf{Dual-Padding Register (DPR).}
    (1) Modified spatial padding suppresses the corner component, while a copied register retains zero-padding behavior and the learned sink role. (2) The register is then routed independently using its own state and three neighboring spatial features.
  }
    \label{fig:dpr}
\end{figure}

\textbf{DPR separates the corner artifact from the learned sink.}
Test-Time Registers (TTR)~\cite{jiang2026vision} redirect selected FFN activations but leave the padding that generates the corner component unchanged. DPR instead copies the TL representation into an auxiliary register $g$ and separates the two paths (\cref{fig:dpr}). The spatial branch uses modified padding to suppress padding-induced corner responses, while the register branch retains zero padding and preserves the representation learned as an attention sink.

\textbf{Independent routing preserves sink functionality.}
The register is propagated through subsequent blocks and stage transitions using pretrained weights. For neighborhood-dependent operations, it combines its own state with the three spatial neighbors of TL (\cref{fig:dpr}). It participates in attention as an additional token but is excluded from spatial pooling and dense-prediction outputs.

\begin{figure}[t]
  \centering
  \includegraphics[width=0.94\columnwidth]{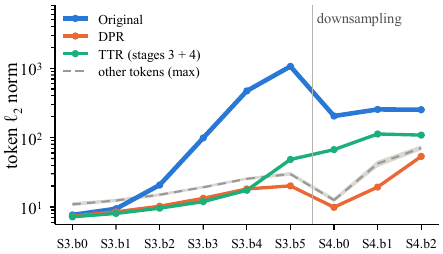}
    \caption{
    \textbf{DPR prevents corner-norm resurgence after downsampling.}
    Median top-left (TL) token norms over 200 ImageNet images. Gray shows the median and interquartile range of the per-image maximum non-TL norm. Unlike TTR, DPR keeps the TL norm within the range of other spatial tokens after downsampling.
    }
    \label{fig:dpr_norm}
\end{figure}

\begin{figure}[t]
    \centering
    \includegraphics[width=0.8\linewidth]{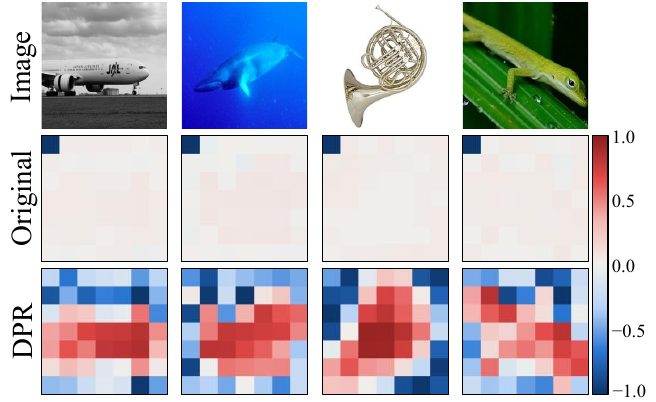}
    \caption{
    \textbf{DPR restores spatial structure obscured by the corner outlier.}
    First-principal-component (PC1) feature maps of PVTv2-B2-NoSN before and after DPR across four inputs. Colors indicate PC1 values on the $[-1,1]$ scale.
    }
    \label{fig:nosn_pc1}
\end{figure}

DPR suppresses spatial corner dominance without discarding the learned sink. As shown in \cref{fig:dpr_norm}, unlike TTR, whose TL norm re-emerges after downsampling, DPR keeps the spatial TL norm within the range of other tokens. This also restores substantially richer spatial variation in the PC1 feature maps (\cref{fig:nosn_pc1}). Meanwhile, the register retains the original high-norm trajectory and receives 57--66\% of Stage-4 attention, close to the original TL share of 57--68\%, while spatial TL receives less than 1\%.

\subsection{Informative Value Readout (IVR)}
\label{sec:ivr}

\textbf{IVR turns sink attention into informative global readout.}
DPR preserves the learned sink allocation, but the register value itself need not carry useful image content. IVR keeps this attention pattern unchanged and instead uses the sink to read out pooled spatial information.

Let $v_j$ denote the value of spatial token $j$, and let
$\bar v=\frac{1}{N}\sum_{j=1}^{N}v_j$
be the mean spatial value within each attention head. IVR replaces the register value with $\bar v$, giving
\begin{equation}
o_i^{\mathrm{IVR}}
=\sum_{j=1}^{N}a_{ij}v_j+a_{ig}\bar v
=\sum_{j=1}^{N}
\left(a_{ij}+\frac{a_{ig}}{N}\right)v_j,
\label{eq:ivr}
\end{equation}
where $a_{ij}$ and $a_{ig}$ are the attention weights assigned to spatial token $j$ and register $g$, respectively.

Equivalently, IVR redistributes the sink attention $a_{ig}$ uniformly over spatial values while leaving queries, keys, and attention weights unchanged. We apply IVR only in the final Stage-4 attention block, either to the DPR register or directly to the original TL sink.

\subsection{Evaluation and Generalization}
\label{sec:intervention_eval}

We evaluate frozen-backbone transfer on ADE20K semantic segmentation and NYUv2 monocular depth estimation, following the linear-probe protocol of TTR~\cite{jiang2026vision}. We report mIoU for segmentation and RMSE for depth, while ImageNet-1K top-1 is measured with the original pretrained classifier.

We compare against TL-targeted TTR (TTR-TL), using joint $k=14,64,80,64$ for PVTv2-B2-NoSN, B3, B4, and B5, respectively. Classification changes are measured relative to the Original models in \cref{tab:intervention_results}. Full evaluation details are provided in the supplementary material.

\begin{table}[t]
\centering
\small
\setlength{\tabcolsep}{5pt}
\begin{tabular}{@{}llrrr@{}}
\toprule
Model & Method & ADE20K & NYUv2 & IN-1K \\
      &        & mIoU$\uparrow$ & RMSE$\downarrow$ & Top-1$\uparrow$ \\
\midrule
\multirow{4}{*}{B2-NoSN}
  & Original & 27.23 & 0.7817 & 81.85 \\
  & TTR-TL   & 28.46 & 0.7440 & 79.35 \\
  & DPR      & 27.30 & 0.7819 & 81.88 \\
  & DPR+IVR  & \textbf{28.72} & \textbf{0.7372} & 81.51 \\
\midrule
\multirow{4}{*}{B3}
  & Original & 28.01 & 0.7181 & 83.13 \\
  & TTR-TL   & \textbf{28.68} & \textbf{0.6940} & 82.71 \\
  & DPR      & 28.29 & 0.7121 & 83.13 \\
  & DPR+IVR  & \textbf{28.68} & 0.6981 & 83.09 \\
\midrule
\multirow{4}{*}{B4}
  & Original & 28.04 & 0.7129 & 83.72 \\
  & TTR-TL   & \textbf{28.72} & \textbf{0.7000} & 83.44 \\
  & DPR      & 28.32 & 0.7133 & 83.61 \\
  & DPR+IVR  & 28.59 & 0.7047 & 83.64 \\
\midrule
\multirow{4}{*}{B5}
  & Original & 27.86 & 0.7146 & 83.76 \\
  & TTR-TL   & \textbf{28.27} & 0.7010 & 83.68 \\
  & DPR      & 28.19 & 0.6979 & 83.75 \\
  & DPR+IVR  & \textbf{28.27} & \textbf{0.6921} & 83.74 \\
\bottomrule
\end{tabular}
\caption{
\textbf{Frozen-backbone evaluation of training-free interventions.}
ADE20K and NYUv2 use linear probes on frozen features, while ImageNet-1K uses the original classifier. DPR largely preserves classification accuracy, while DPR+IVR improves dense prediction with a smaller accuracy drop than TTR-TL.
}
\label{tab:intervention_results}
\end{table}

\textbf{DPR and IVR provide complementary gains.}
As shown in \cref{tab:intervention_results}, DPR alone improves mIoU by 0.07--0.33 points across all four models, with mixed effects on depth. Adding IVR consistently improves both dense-prediction tasks. Relative to Original, DPR+IVR gains 0.41--1.49 mIoU and reduces RMSE by 0.0082--0.0445, with only a 0.02--0.34 point drop in ImageNet top-1.

\textbf{Comparison with test-time registers (TTR-TL).}
DPR+IVR and TTR-TL show mixed results on dense prediction (\cref{tab:intervention_results}). For segmentation, DPR+IVR performs better on B2-NoSN, ties on B3 and B5, and trails by 0.13 points on B4. For depth, DPR+IVR yields lower RMSE on B2-NoSN and B5, while TTR-TL performs better on B3 and B4. Thus, neither method consistently dominates on dense tasks. However, DPR+IVR preserves higher classification accuracy across all four models, whereas TTR-TL incurs drops of 0.08--2.50 points relative to Original.

\begin{figure}[!t]
    \centering
    \includegraphics[width=\linewidth]{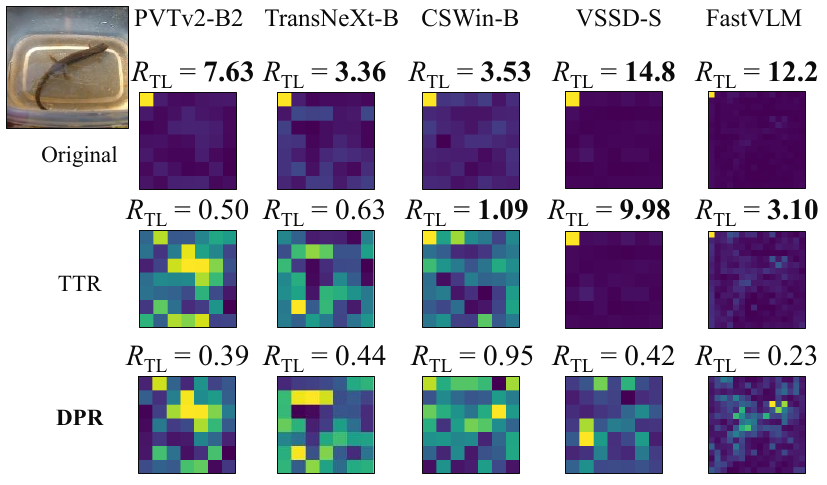}
    \caption{
    \textbf{DPR suppresses corner dominance across architectures.}
    Token-norm maps for a shared input. $R_{\mathrm{TL}}$ compares the top-left (TL) norm with the strongest non-TL spatial token; DPR reduces it below one in all five models.
    }
    \label{fig:dpr_cross_arch}
\end{figure}

\begin{figure}[!t]
    \centering
    \includegraphics[width=\linewidth]{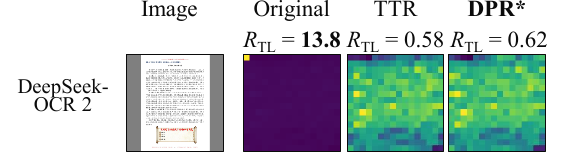}
    \caption{
   \textbf{DPR adaptation to DeepSeek-OCR-2.}
    Token-norm maps for one document. DPR$^\ast$ additionally places the register at sequence position zero; both DPR$^\ast$ and TTR remove TL norm dominance.
    }
    \label{fig:dpr_ocr_adaptation}
\end{figure}

\textbf{DPR suppresses corner dominance across architectures.}
As shown in \cref{fig:dpr_cross_arch}, DPR reduces $R_{\mathrm{TL}}$ below one for all five architectures on the displayed input, eliminating the dominant TL peak. TTR, in contrast, leaves substantial corner dominance in VSSD-S and FastVLM, where padding-sensitive convolutions outside the targeted FFNs can regenerate the corner component. By directly modifying these operators, DPR prevents such resurgence.

\textbf{DPR adapts to alternative positional injection.}
DeepSeek-OCR-2 introduces positional information outside the padded-downsampling pathway. We therefore use DPR$^\ast$, which additionally places the register at sequence position zero before the spatial tokens. As shown in \cref{fig:dpr_ocr_adaptation}, DPR$^\ast$ reduces $R_{\mathrm{TL}}$ from 13.8 to 0.62, comparable to TTR at 0.58. This demonstrates that the DPR separation principle can be adapted beyond the standard padded-downsampling setting.

\section{Conclusion}
\label{sec:conclusion}

We identify the \emph{Corner Sink}, a spatially fixed high-norm phenomenon in hierarchical ViTs associated with padded downsampling. Through analysis of PVTv2, we trace its formation to padding-sensitive responses and its sink behavior to a shared query-bias preference. Guided by these mechanisms, DPR and IVR suppress the spatial artifact while preserving and repurposing the learned sink, improving dense prediction with minimal classification impact.

\par\penalty-10000

\clearpage
\section*{LLM Usage Statement}
We used ChatGPT (OpenAI) and Claude (Anthropic) to assist with manuscript drafting, language refinement, and discussions of experimental analyses. All research hypotheses, methodological decisions, experimental results, and scientific conclusions were independently evaluated and verified by the authors. The authors take full responsibility for the content of this paper.

{
    \small
    \bibliographystyle{ieeenat_fullname}
    \bibliography{main}
}

\raggedbottom
\setlength{\textfloatsep}{20pt plus 2pt minus 4pt}%

\clearpage
\appendix

\setcounter{figure}{0}
\setcounter{table}{0}
\setcounter{equation}{0}

\numberwithin{figure}{section}
\numberwithin{table}{section}
\numberwithin{equation}{section}

\newpage
\twocolumn[{%
  \centering
  {\Large
  \textbf{\thetitle}\\
  \vspace{0.5em}Supplementary Material \\
  \vspace{1.0em}}
  \begin{minipage}{\textwidth}
\captionsetup{type=table}
\renewcommand{\thetable}{A.\arabic{table}}%
\renewcommand{\theHtable}{A.\arabic{table}}%
\centering
\scriptsize
\setlength{\tabcolsep}{3pt}
\renewcommand{\arraystretch}{1.12}
\begin{tabularx}{\textwidth}{@{}
>{\raggedright\arraybackslash}p{.11\textwidth}
>{\raggedright\arraybackslash}p{.16\textwidth}
>{\raggedright\arraybackslash}X
>{\raggedright\arraybackslash}p{.15\textwidth}
>{\raggedright\arraybackslash}p{.19\textwidth}
cc@{}}
\toprule
Model & Attention & Downsampling ($k$/$s$/$p$) & Positional information & Stride-1 padded conv.\ (location) & Stage norm & Norm after down. \\
\midrule
SwinV2 & shifted window (S1--S3), global (S4) & 4/4/0, then 2/2/0 merging & relative (continuous bias) & none & No & LN \\
PVTv1 & SR attention (S1--S3), global (S4) & 4/4/0, then 2/2/0 conv.\ & absolute & none & No & LN \\
\midrule
PVTv2 & SR attention (S1--S3), global (S4) & 7/4/3, then 3/2/1 & implicit (FFN DWConv) & $3\times3$ DWConv in FFN & Yes & LN \\
TransNeXt & aggregated (S1--S3), global (S4) & 7/4/3, then 3/2/1 & relative bias + ConvGLU DWConv & $3\times3$ DWConv in ConvGLU & Yes & LN \\
CSWin & cross-shaped window (S1--S3), global (S4) & 7/4/2, then 3/2/1 & LePE & $3\times3$ DWConv on $V$ & No & LN \\
VSSD & NC-SSD (S1--S3), global (S4) & conv.\ stem; DW 3/2/1 & conditional PE & $3\times3$ CPE; DWConv in SSD & No & BN \\
FastVLM & RepMixer (S1--S3), global (S4--S5) & conv.\ stem; DW 7/2/3 & RepCPE ($7\times7$ DWConv) & RepMixer, ConvFFN, RepCPE DWConvs & No & BN \\
DeepSeek-OCR-2 & SAM ViT + Qwen2 & 16/16/0; two 3/2/1 convs & absolute (SAM) + 1D RoPE (Qwen2) & $3\times3$ conv.\ in SAM neck & No & none \\
\bottomrule
\end{tabularx}
\caption{
\textbf{Architectural comparison of the hierarchical encoders.}
Global denotes multi-head self-attention over all tokens of the stage. $k$/$s$/$p$ denote kernel size, stride, and padding; non-overlapping operators have $k=s$ and $p=0$. Merging concatenates each $2\times2$ group of tokens and applies a linear layer, which is equivalent to a $2\times2$ convolution with stride 2. ``Stage norm'' denotes a standalone normalization layer at the end of each stage, and ``Norm after down.''\ the normalization applied immediately after the downsampling operator. DWConv denotes depthwise convolution, ConvGLU convolutional gated linear unit, (Rep)CPE (reparameterized) conditional positional encoding, LePE locally enhanced positional encoding, and RoPE rotary positional embedding.
}
\label{tab:supp_arch_compare}
\end{minipage}

  \vspace{1.2em}
}]

\etocdepthtag.toc{supplement}

\begingroup
\etocsetnexttocdepth{subsection}
\etocsettagdepth{main}{none}
\etocsettagdepth{supplement}{subsection}
\etocsettocstyle{\section*{Contents}}{}
\tableofcontents
\endgroup

\medskip

\section{Models and Implementation Details}
\label{app:implementation_details}
\setcounter{table}{1}%

We first describe the encoders compared in the main text, including their downsampling, positional encoding, and normalization designs. We then extend the corner statistics to three sizes of each encoder and specify the layers visualized in Fig.~1. Finally, we describe PVTv2-B2-NoSN, its training protocol, and its comparison with the official PVTv2-B2.

\subsection{Evaluated Encoders}
\label{app:model_configurations}
\label{app:positional_encoding}

\begin{figure*}[!t]
    \centering
    \includegraphics[width=\textwidth]{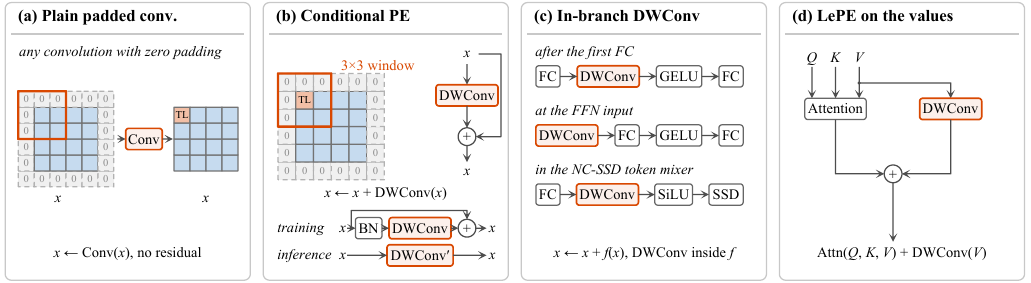}
    \caption{
    \textbf{Zero-padded convolutions that provide positional information.} (a) Any zero-padded convolution, even without a residual path. (b) Conditional PE on the residual stream; FastViTHD folds the identity (and BN) into a single $\mathrm{DWConv}'$ for inference. (c) DWConv inside a block branch. (d) LePE on the attention values.
    }
    \label{fig:supp_pe_types}
\end{figure*}

\begin{figure*}[!t]
    \centering
    \includegraphics[width=\textwidth]{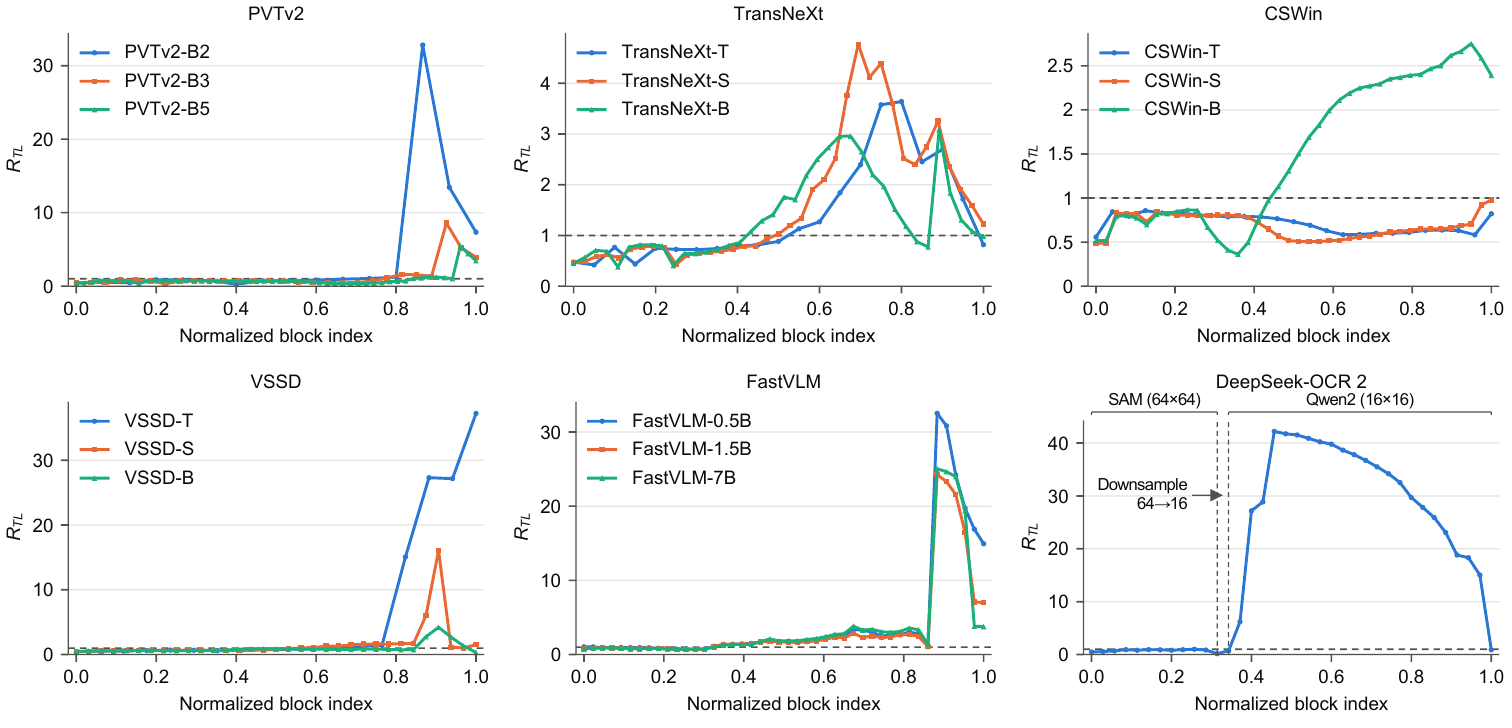}
    \caption{
    \textbf{Corner strength across model sizes.}
    $R_{\mathrm{TL}}$ (Eq.~(2)) after every block of three sizes of each encoder family, plotted against the block index normalized to $[0,1]$. The dashed line marks $R_{\mathrm{TL}}=1$, above which TL exceeds the strongest non-TL token on average. DeepSeek-OCR-2 is released in a single size, so its SAM encoder ($64\times64$ tokens) and Qwen2 encoder ($16\times16$ tokens) are shown on one axis, separated by the $16\times$ compression.
    }
    \label{fig:supp_rtl_sizes}
\end{figure*}

\noindent\textbf{Architectures and checkpoints.}
\Cref{tab:supp_arch_compare} compares the architectural designs of the evaluated encoders, and \cref{tab:supp_models} lists the checkpoints of the models used in Fig.~1 and Tab.~1, together with their visualized blocks. We use the official released checkpoints without modification. HViTs with padded downsampling use zero-padded strided convolutions, commonly with $k=2s-1$ and $p=s-1$, which consume the top and left padding of an even-sized input but never the bottom and right padding (Fig.~4(a)).

\begin{table}[!tb]
\centering
\scriptsize
\setlength{\tabcolsep}{2.5pt}
\begin{tabularx}{\columnwidth}{@{}ll>{\raggedright\arraybackslash}Xl@{}}
\toprule
Model & Variant & Checkpoint & Block \\
\midrule
DINOv2 & ViT-g/14 & dinov2\_\allowbreak{}vitg14\_\allowbreak{}pretrain.pth & 40 / 40 \\
CLIP & ViT-L/14 & vit\_\allowbreak{}large\_\allowbreak{}patch14\_\allowbreak{}clip\_\allowbreak{}quickgelu\_\allowbreak{}224.openai (timm) & 24 / 24 \\
\midrule
SwinV2 & B, window 8 & swinv2\_\allowbreak{}base\_\allowbreak{}window8\_\allowbreak{}256 (timm) & last \\
PVTv1 & Medium & pvt\_\allowbreak{}medium.pth & last \\
\midrule
PVTv2 & B2 & pvt\_\allowbreak{}v2\_\allowbreak{}b2.in1k (timm) & last \\
TransNeXt & Base & transnext\_\allowbreak{}base\_\allowbreak{}224\_\allowbreak{}1k & S4.b0 \\
CSWin & B & cswin\_\allowbreak{}base\_\allowbreak{}224 (EMA) & last \\
VSSD & S & vssd\_\allowbreak{}small (EMA) & S4.b1 \\
FastVLM & FastViTHD & llava-fastvithd\_\allowbreak{}1.5b\_\allowbreak{}stage3 & last \\
DeepSeek-OCR-2 & DeepEncoder-v2 & deepseek-ai/\allowbreak{}DeepSeek-OCR-2 & Qwen2 L23 \\
\bottomrule
\end{tabularx}
\caption{
\textbf{Checkpoints and visualized blocks of the models in Fig.~1 and Tab.~1.} Block: selected visualized block index
}
\label{tab:supp_models}
\end{table}

\noindent\textbf{Positional encoding.}
We group the positional information listed in \cref{tab:supp_arch_compare} by its use of zero padding (\cref{fig:supp_pe_types}). Absolute and relative positional encodings, as in DINOv2, CLIP, PVTv1, SwinV2, the relative bias of TransNeXt, and the SAM and Qwen2 encoders of DeepSeek-OCR-2, do not involve padding. Every encoder with padded downsampling, however, also contains zero-padded convolutions that provide implicit positional information. Form (a) is the general case: any zero-padded convolution, including the padded downsampling convolutions of these encoders and the plain convolutions in the connector of DeepSeek-OCR-2. Forms (b)--(d) are dedicated positional encodings, all built on depthwise convolutions (DWConv). Unlike an ordinary convolution, which mixes all input channels into each output channel, a DWConv applies a separate $k\times k$ spatial filter to each channel, so it aggregates only spatial context, including the zero padding at the border, and adds few parameters. Conditional PE (b) adds a zero-padded DWConv to the residual stream, as in VSSD and in the RepCPE and RepMixer of FastViTHD; folding the identity of FastViTHD into the kernel changes only the center tap, which never reads padding. A DWConv inside a block branch (c) appears in the FFNs of PVTv2, TransNeXt, and FastViTHD and in the NC-SSD mixer of VSSD, and LePE (d) applies the DWConv to the attention values, as in CSWin, where it is computed within each stripe window.

\noindent\textbf{Model sizes and visualized blocks.}
\label{app:feature_extraction}
We further compute $R_{\mathrm{TL}}$ after every block for three sizes of each encoder family on 1,000 images (\cref{fig:supp_rtl_sizes}), namely 1,000 randomly sampled ImageNet-1K validation images, or 1,000 OmniDocBench pages for DeepSeek-OCR-2. Each image is center-cropped and resized to the native resolution of the model ($224^2$; $256^2$ for SwinV2 and $1024^2$ for FastVLM and DeepSeek-OCR-2), and token norms are taken on the residual stream before the final normalization. In every family, $R_{\mathrm{TL}}$ stays below 1 in the early blocks and rises with depth until TL dominates, so a Corner Sink appears in all encoder families; the only exceptions are the smaller CSWin-T and CSWin-S. Where it appears depends on the architecture: within Stage~3 in TransNeXt and CSWin, in the last stage after the final padded downsampling in PVTv2, VSSD, and FastVLM, and right after the strided connector in DeepSeek-OCR-2. The sizes of a family follow the same trend and differ mainly in strength. In some models the Corner Sink persists up to the last block (PVTv2, CSWin-B, and FastVLM), whereas in others $R_{\mathrm{TL}}$ decays again in the last blocks (TransNeXt, VSSD-S and VSSD-B, and DeepSeek-OCR-2). We therefore use the last block where the Corner Sink persists and the block with the largest $R_{\mathrm{TL}}$ otherwise (S4.b0 of TransNeXt-B, S4.b1 of VSSD-S, and layer 23 of DeepSeek-OCR-2); \cref{tab:supp_models} lists the resulting blocks used in Fig.~1 and Tab.~1. More feature norm and attention maps for each encoder family are given in \cref{app:feature_norm_maps}.

\subsection{PVTv2-B2-NoSN: Architecture and Training}
\label{app:nosn_training}

Official PVTv2 applies a standalone LayerNorm (LN) at the output of each stage, in addition to the normalization layers inside its blocks. To stay as close as possible to the ViT architecture, which normalizes tokens only inside its blocks and after the last block, PVTv2-B2-NoSN removes the stage-output LNs of Stages~1--3 and keeps all other normalization layers, including the LN after each downsampling operation and the final LN. All other architectural settings match PVTv2-B2.

We trained PVTv2-B2-NoSN from scratch on ImageNet-1K with the official PVTv2 recipe, which we summarize in \cref{tab:supp_recipe}. We train on four NVIDIA RTX 4080 GPUs with 256 images per GPU, which keeps the official total batch size of 1024, so the linearly scaled learning rate is unchanged. We use the final checkpoint at epoch 300 and do not select the best validation epoch.

\begin{table}[!tb]
\centering
\footnotesize
\setlength{\tabcolsep}{4pt}
\begin{tabularx}{\columnwidth}{@{}lX@{}}
\toprule
Item & Setting \\
\midrule
Data & ImageNet-1K train (1.28M) / val (50K) \\
Resolution & $224\times224$, RandomResizedCrop (bicubic) + flip \\
Initialization & from scratch; trunc.\ normal (0.02) for linear layers \\
Optimizer & AdamW, $\beta=(0.9,0.999)$, weight decay 0.05 \\
Learning rate & $1\times10^{-3}$ ($5\times10^{-4}\times1024/512$), cosine \\
Warmup & 5 epochs from $1\times10^{-6}$; min.\ LR $1\times10^{-5}$ \\
Epochs / batch & 300 / 1,024 (4 RTX 4080 GPUs $\times$ 256) \\
Augmentation & RandAugment (m9, mstd 0.5), Mixup 0.8, CutMix 1.0, random erasing 0.25, repeated augmentation (3) \\
Regularization & stochastic depth 0.1, label smoothing 0.1, no EMA, no gradient clipping \\
Precision / seed & mixed precision (AMP) / seed 0 \\
Checkpoint & final epoch (300) \\
\bottomrule
\end{tabularx}
\caption{
\textbf{Training recipe of PVTv2-B2-NoSN.} All settings follow the official PVTv2-B2 recipe.
}
\label{tab:supp_recipe}
\end{table}

\begin{table}[!tb]
\centering
\footnotesize
\setlength{\tabcolsep}{6pt}
\begin{tabular}{@{}lcc@{}}
\toprule
& Official B2 & NoSN \\
\midrule
Top-1 (\%) & 82.10 & 81.85 \\
Top-5 (\%) & 95.96 & 95.89 \\
\bottomrule
\end{tabular}
\caption{
\textbf{ImageNet-1K accuracy of the official PVTv2-B2 and PVTv2-B2-NoSN}, evaluated with the official transform (bicubic resize to 248, center crop 224) in FP32.
}
\label{tab:supp_nosn_baseline}
\end{table}

We compare PVTv2-B2-NoSN with the official PVTv2-B2 in \cref{tab:supp_nosn_baseline}. NoSN reaches 81.85\% top-1 and 95.89\% top-5 accuracy, within 0.25 and 0.07 points of the official model, so removing the stage-output LNs does not impair training. NoSN still develops the Corner Sink, with TL as the largest-norm output token in every image, and serves as the main model of our analysis.

\section{Probing Global, Local, and Positional Information}
\label{app:information_probes}

In this section, we detail the linear probes summarized in Fig.~3(e). We first reproduce on PVTv2-B2-NoSN the probing protocol of Darcet~\etal, as extended to hierarchical ViTs by Baxevanakis~\etal, which ranks outlier tokens below ordinary tokens. We then evaluate each token with its own probe, which shows that the TL token carries more global information than ordinary tokens, and finally test whether the network uses this information.

\subsection{Shared Probing Protocol}
\label{app:probe_protocol}

\noindent\textbf{Probing protocol.}
The probes were introduced by Darcet~\etal to characterize the high-norm tokens of DINOv2, defined as tokens with a norm above 150. \emph{Local} information is measured by linear probes that predict the grid position of a token, scored by top-1 accuracy, and regress the pixels of its image patch, scored by the squared reconstruction error. \emph{Global} information is measured by a classifier that predicts the image class from a single token per image, namely the class token, a random normal token, or a random outlier token. They found that outlier tokens are worse than normal tokens at position prediction and reconstruction but better at classification, \ie, they hold global rather than local information, which motivated registers. Baxevanakis~\etal reproduce these probes across plain and hierarchical ViTs. They define outlier tokens as tokens whose norm exceeds the 98th percentile of all token norms, use GAP as the class token of hierarchical models, report the mean distance to the true position in addition to top-1 accuracy, and train the probes with early stopping, the classifier on ImageNet-1K. In their released code, the classification probe is a single linear head trained on a mixture of token types. On PVTv2-B2, outliers score below normal tokens in classification (63.5\% \vs 69.3\%, with 80.9\% for GAP) and reconstruction (error 5132 \vs 3826) but are always localized correctly (100\% \vs 37.8\%). From these results, they suggest that, unlike in DINOv2, the outliers of PVTv2 carry less image information than normal tokens and may mainly preserve coarse spatial structure.

\noindent\textbf{Reproduction on PVTv2-B2-NoSN.}
In PVTv2-B2-NoSN, the TL token has the largest norm in every image, and the 98th-percentile threshold selects about one token per image, which is almost always TL. We therefore use TL as the outlier token and follow their protocol on the last Stage-4 block. For each training image, the shared classification probe receives one input, drawn with equal probability from the 49 tokens and GAP, so only 1 in 50 of its training inputs, about 2\%, is a TL token. The shared reconstruction probe is trained on all 49 tokens of each image, so TL is 1 in 49 of its training inputs, and predicts the $32\times32$ pixels under each token. As in their paper, we report the sum of squared pixel errors per patch (SSE). We additionally report $R^2$, because SSE alone is hard to interpret: its scale depends on how much the pixels at a position vary across images, so SSE values of different positions are not comparable, and a single SSE value does not show whether the probe uses the token at all. $R^2$ compares the probe with a trivial predictor that ignores the token and always outputs the average training patch of the same position, whose error we denote $\mathrm{SSE}^{\mathrm{mean}}$. The score $R^2=1-\mathrm{SSE}/\mathrm{SSE}^{\mathrm{mean}}$ is the fraction of this error that the probe removes: $R^2=1$ means perfect reconstruction, and $R^2=0$ means that the token adds nothing beyond the average patch. As shown in \cref{tab:supp_probe_protocol}, this protocol reproduces their results on our model. The shared classification probe ranks TL (63.9\%) below Normal (70.2\%), and stopping early on the validation accuracy, as in their code, lowers TL further to $52.0\pm9.9$\% (mean $\pm$ standard deviation over three seeds). The deviation is large because training stops between epochs 8 and 26, depending on the seed, while the accuracy of TL is still rising. The shared reconstruction error of TL (5172) is close to that reported (5132). The position probe also reproduces their results: it localizes TL correctly in every image, and Normal tokens with 38.1\% top-1 accuracy (\cref{tab:supp_probe_protocol}) and a mean distance of 1.21 grid cells between the predicted and true positions, compared with the reported 37.8\% and 1.21.

\begin{table}[!tb]
\centering
\footnotesize
\setlength{\tabcolsep}{3pt}
\begin{tabularx}{\columnwidth}{@{}>{\raggedright\arraybackslash}Xcccc@{}}
\toprule
Protocol
& \shortstack{Cls.\ top-1\\(\%) $\uparrow$}
& \shortstack{Recon.\\SSE $\downarrow$}
& \shortstack{Recon.\\$R^2$ $\uparrow$}
& \shortstack{Pos.\ top-1\\(\%) $\uparrow$} \\
\midrule
Reported$^\ast$ & 63.5 / \textbf{69.3} & 5132 / \textbf{3826} & -- & \textbf{100} / 37.8 \\
Reproduced & 63.9 / \textbf{70.2} & 5172 / \textbf{3781} & $-0.004$ / \textbf{0.144} & \textbf{100} / 38.1 \\
Separate & \textbf{77.0} / 65.5 & \textbf{3352} / 3785 & \textbf{0.350} / 0.148 & \textbf{100}$^\dagger$ / 38.2 \\
\bottomrule
\end{tabularx}
\caption{
\textbf{Reproduced protocol and separate probes on PVTv2-B2-NoSN.} Pairs denote TL / Normal. Reproduced: the protocol of Baxevanakis~\etal on our model, with shared classification and reconstruction probes. SSE: sum of squared pixel errors per patch. $R^2$: fraction of the error of an average-patch predictor that the probe removes (1: perfect; 0: no better than the average patch). Pos.: position probe; $^\dagger$the separate feature probe excludes TL, so this entry comes from a probe that reads only the token norm (\cref{tab:supp_position}). $^\ast$Reported by Baxevanakis~\etal for the official PVTv2-B2.
}
\label{tab:supp_probe_protocol}
\end{table}

\begin{figure}[!tb]
    \centering
    \includegraphics[width=\linewidth]{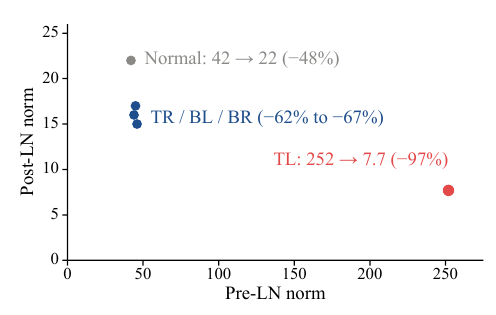}
    \caption{
        \textbf{The final LayerNorm shrinks TL the most.} Mean token norm of each readout of PVTv2-B2-NoSN before (Pre-LN) and after (Post-LN) the final LayerNorm, averaged over the 200,000 training images of the probes. Labels give the change and the relative drop.
    }
    \label{fig:supp_ln_norm}
\end{figure}

\noindent\textbf{Why might a shared probe underrate TL?}
We hypothesize that these scores reflect how the shared probes are trained rather than how much information TL contains. Two factors could make TL hard to learn for a shared probe. First, TL tokens make up only about 2\% of the inputs on which the shared probes are trained, even though every training image contains a TL token. Second, the final LayerNorm shrinks TL far more than the other tokens (\cref{fig:supp_ln_norm}). Before it, TL has by far the largest norm (252, compared with 42--46 for the other readouts), but after it, TL has the smallest norm (7.7, compared with 15--22), a drop of 97\% compared with 48--67\%. LayerNorm divides each token by its own standard deviation, and a single dominant channel makes this standard deviation much larger for TL than for the other tokens, so the normalization scales down the whole TL feature, and the learned channel-wise weights in final LayerNorm further assign an almost zero gain to the dominant channel, which leaves TL with the smallest norm. If the class information of TL is preserved but expressed on a much smaller scale, a linear probe, whose updates scale with the size of its input, would learn TL slowly while its training is dominated by the other tokens. The same factors may affect reconstruction: the shared probe reconstructs TL no better than always predicting the average TL patch ($R^2\approx0$), which could mean either that TL lacks local content or that the probe has not learned to read it. Likewise, TL never changes position, so its perfect localization may reflect its fixed corner position rather than its role as an outlier. To verify these hypotheses, we evaluate each token with its own probe in the separate probing protocol.

\subsection{Separate Probing Protocol}
\label{app:separate_probes}
\label{app:global_classification}
\label{app:local_reconstruction}
\label{app:position_prediction}

\noindent\textbf{Protocol.}
To measure what each token contains, we train a separate linear probe for each readout, so that every probe adapts to the scale of its input. We use the $7\times7\times512$ output tokens of the frozen PVTv2-B2-NoSN. The readouts are the four corners TL, TR, BL, and BR, a Normal token sampled uniformly from the 48 non-TL positions of each image, and GAP. We train on class-balanced ImageNet-1K training set: 200 images per class (200,000 images) and evaluate on all 50,000 validation images, with the official evaluation transform. The classification and reconstruction probes use the hyperparameters of the shared probing protocol (learning rate $10^{-3}$, batch size 128, cosine schedule). All probes are trained for 30 epochs without early stopping, so no validation data are used for model selection, and we report the mean over three seeds. For reconstruction, token $(i,j)$ predicts the $32\times32$ input cell at rows $32i$ to $32i+31$ and columns $32j$ to $32j+31$, and we report $R^2$ as defined in \cref{app:probe_protocol}. For position, a probe classifies every token of an image into its grid position in raster order, using standardized inputs. Since TL is the only outlier token and never moves, we train two position probes. The \emph{feature probe} uses the 512-dimensional tokens of the 48 non-TL positions, so it never sees TL. The \emph{norm-only probe} uses only the logarithm of the token norm and predicts all 49 positions.

\begin{table}[!tb]
\centering
\footnotesize
\setlength{\tabcolsep}{4pt}
\begin{tabular}{@{}lcc@{}}
\toprule
Readout & Cls.\ top-1 (\%) $\uparrow$ & Recon.\ $R^2$ $\uparrow$ \\
\midrule
TL & \textbf{76.99} & 0.350 \\
TR & 61.86 & \textbf{0.370} \\
BL & 64.27 & 0.300 \\
BR & 65.59 & 0.285 \\
Normal & 65.49 & 0.148 \\
\midrule
GAP & 79.39 & -- \\
\bottomrule
\end{tabular}
\caption{
\textbf{Separate linear probes on individual tokens of PVTv2-B2-NoSN.} Each readout uses its own probe. Standard deviations over three seeds are at most 0.24 for classification and 0.001 for reconstruction.
}
\label{tab:supp_corner_info}
\end{table}

\begin{table}[!tb]
\centering
\footnotesize
\setlength{\tabcolsep}{4pt}
\begin{tabular}{@{}lcc@{}}
\toprule
Position & Features, w/o TL $\uparrow$ & Norm only $\uparrow$ \\
\midrule
TL & -- & \textbf{100} \\
TR & \textbf{94.3} & 2.5 \\
BL & 93.5 & 3.1 \\
BR & 91.7 & 4.3 \\
Edges (20 cells) & 48.6 & 3.9 \\
Interior (25 cells) & 23.3 & 3.3 \\
Normal (48 cells) & 38.2 & 3.5 \\
\bottomrule
\end{tabular}
\caption{
\textbf{Position probes on PVTv2-B2-NoSN.} Top-1 accuracy (\%). The feature probe is 48-way and excludes TL, and the norm-only probe is 49-way. Edges, Interior, and Normal average the non-corner border cells, the inner $5\times5$ cells, and all non-TL cells. Standard deviations over three seeds are at most 0.05 for the feature probe and 1.1 for the norm-only probe.
}
\label{tab:supp_position}
\end{table}

\begin{figure}[!tb]
    \centering
    \includegraphics[width=\linewidth]{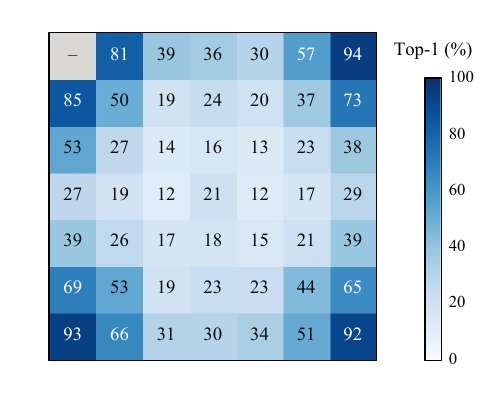}
    \caption{
        \textbf{Position accuracy grows toward the corners.} Top-1 accuracy of the feature probe at each position of PVTv2-B2-NoSN. TL (gray) is excluded from training and evaluation.
    }
    \label{fig:supp_position_map}
\end{figure}

\noindent\textbf{Global semantics.}
\Cref{tab:supp_corner_info} reports classification and reconstruction. TL is the most informative single token for classification. It outperforms the other three corners by 11.4--15.1 points and Normal by 11.5 points, while TR, BL, and BR perform comparably to or below Normal, so the advantage is specific to TL. TL remains only 2.4 points below GAP, which aggregates all 49 tokens. Its low accuracy under the shared protocol thus comes from how the probe is trained rather than from missing information. The scale of TL plays a role: for a probe trained only on TL with a smaller learning rate ($10^{-4}$), multiplying the TL features by a constant factor of 13, which adds no information, raises the accuracy from 66.7\% to 75.5\%.

\noindent\textbf{Local content.}
TL reaches $R^2=0.35$, comparable to the other corners (0.29--0.37) and well above Normal (0.15), whereas the shared probe reaches $R^2\approx0$. TL thus retains the local content of its image cell.

\noindent\textbf{Spatial position.}
\Cref{tab:supp_position} reports the position probes, and \cref{fig:supp_position_map} shows the accuracy of the feature probe at each position. The feature probe identifies TR, BL, and BR with 91.7--94.3\% accuracy, although these corners do not have large norms, so their positional identity is encoded in the feature direction. Averaged over positions at the same distance to the nearest corner, accuracy decreases from 93\% at the corners to 68\% and 41\% one and two steps away, and to 15--25\% further inside. Positions closer to a corner are thus easier to identify, consistent with the zero padding that marks the border of each feature map. In contrast, the norm-only probe identifies TL in 100\% of the images but stays near chance at all other positions, so the norm of TL is an additional cue to its position. A large norm is not necessary, however: the other corners show that a corner position is identifiable from its features alone. The perfect localization of TL thus reflects its fixed corner position rather than its role as an outlier.

Overall, TL combines a position-specific high-norm component with substantial global and local image information, which the shared protocol of \cref{app:probe_protocol} does not reveal (\cref{tab:supp_probe_protocol}).

\subsection{Does the Network Use the TL Content?}
\label{app:tl_use}

\begin{table}[!tb]
\centering
\small
\setlength{\tabcolsep}{6pt}
\begin{tabular}{@{}lc@{}}
\toprule
Intervention (all Stage-4 blocks) & $\Delta$top-1 \\
\midrule
TL token $\to$ dataset mean & $-0.02$ \\
TL value $\to$ dataset mean & $-0.04$ \\
TL value $\to$ another image's & $-0.08$ \\
TL value $\to$ zero & $-0.35$ \\
TL masked as key (no sink) & $\mathbf{-6.11}$ \\
\bottomrule
\end{tabular}
\caption{
\textbf{Stage~4 uses TL as a sink rather than as a content carrier.} Changes in ImageNet-1K top-1 accuracy of PVTv2-B2-NoSN (81.85\% without intervention). The token replacement is applied at the Stage-4 entrance, and dataset means are computed on 10,000 training images.
}
\label{tab:supp_tl_use}
\end{table}

A separate probe shows that TL is linearly informative, but not that the network reads this information. We test this inside Stage~4, where TL receives most of the attention, on the 50,000 validation images (\cref{tab:supp_tl_use}). In attention, TL can play two roles. As a content carrier, its value passes image-specific information to the other tokens. As a sink, its key absorbs attention, whatever its value contains. The first three interventions remove the image-specific content of TL but keep it as a sink: we replace the TL token at the stage entrance, or its value in all three attention blocks, with an image-independent dataset mean, or replace its value with that of another image. They change top-1 accuracy by at most 0.08 points. In contrast, masking TL as an attention key removes the sink and reduces accuracy by 6.11 points. Setting the value of TL to zero costs 0.35 points, so the near-constant value returned by the sink has a small effect, similar to a bias, but this value does not depend on the image. The network therefore relies on TL for its attention allocation, while the value that this attention returns carries little image-dependent information. This motivates IVR (Sec.~5.2): since the allocation must be kept but the sink value can be replaced without harm, IVR keeps the learned sink allocation and replaces the sink value with the mean spatial value, so that the attention assigned to the sink reads out pooled image content.

\section{Padding-Aware Kernels and Corner Sink Placement}
\label{app:padding_mechanism}

\newcounter{suppalgo}[section]
\renewcommand{\thesuppalgo}{\thesection.\arabic{suppalgo}}

In this section, we describe how to identify padding-sensitive kernels such as those in Fig.~5, classify the corner outliers of mainstream HViTs into kernel-oriented and geometry-anchored corner selection, control the Corner Sink through the padding these kernels read, and retrain PVTv2-B2-NoSN with symmetric padding or absolute positional encodings.

\subsection{Locating Padding-Aware Kernels}
\label{app:padding_selective_kernels}
\begin{figure}[!t]
\refstepcounter{suppalgo}\label{alg:supp_pad_search}
\normalsize
\hrule height 0.8pt\vspace{2pt}
\noindent\textbf{Algorithm~\thesuppalgo} Locating padding-aware kernels\par
\vspace{2pt}\hrule height 0.4pt\vspace{3pt}
\noindent\textbf{Input:} modules $\mathcal{M}$ with zero-padded convolutions; border locations $\mathcal{B}$.\par
\noindent\textbf{Notation:} $R^{\mathrm{r}}_{\mathrm{TL}}(M)$: $R_{\mathrm{TL}}$ at the peak block with $M$ replicate-padded; $F^{0}_{j}(b)$, $F^{\mathrm{r}}_{j}(b)$: fraction of cases in which channel $j$ is active at $b$ with zero / replicate padding; $\tau_{0}=0.5$, $\tau_{\mathrm{r}}=0.1$: thresholds on $F^{0}_{j}$ and $F^{\mathrm{r}}_{j}$; $s_j$: padding-induced residual write of $j$.\par
\vspace{2pt}
\noindent\begin{tabular}{@{}r@{\hspace{5pt}}>{\raggedright\arraybackslash}p{0.9\columnwidth}@{}}
1: & $\mathcal{K}\gets\emptyset$ \\
2: & \textbf{for} $M\in\mathcal{M}$ \textbf{do} \hfill$\triangleright$ Step 1 \\
3: & \quad \textbf{if} $R^{\mathrm{r}}_{\mathrm{TL}}(M)<1$ \textbf{then} $\mathcal{K}\gets\mathcal{K}\cup\{M\}$ \\
4: & \textbf{for} each output channel $j$ in $\mathcal{K}$ \textbf{do} \hfill$\triangleright$ Step 2 \\
5: & \quad $\mathcal{R}_j\gets\{b\in\mathcal{B}:F^{0}_{j}(b)\geq\tau_{0},\ F^{\mathrm{r}}_{j}(b)\leq\tau_{\mathrm{r}}\}$ \\
6: & \quad $g_j\gets$ padding pattern of $\mathcal{R}_j$; compute $s_j$ \\
& \textbf{Output:} $(g_j,s_j)$ of all channels with $\mathcal{R}_j\neq\emptyset$ \\
\end{tabular}\par
\vspace{2pt}\hrule height 0.4pt
\end{figure}

We locate padding-aware kernels with Algorithm~\ref{alg:supp_pad_search}, using 1,000 ImageNet-1K validation images for Step~1, while Step~2 computes its activation thresholds and its statistics on two disjoint sets of 1,000 images. Each step compares zero padding with replicate padding, which fills the border with the nearest input values. A border window then reads content similar to that of an interior window, so the comparison removes only the signal that zero padding adds at the border, while the weights, the sampling phase, the output size, and the image content stay unchanged.

\noindent\textbf{Step 1: locating the convolutions.}
We first find the convolutions that the Corner Sink depends on. For each module with zero-padded convolutions, we replace its zero padding with replicate padding and keep the module if this removes the Corner Sink, \ie, if $R_{\mathrm{TL}}$ (Eq.~(2)) at the block where it peaks falls below 1.

\noindent\textbf{Step 2: kernel identification.}
Step~1 shows which module the Corner Sink depends on, but not which kernels in it respond to the padding: once a module is replicate-padded, every later convolution receives a changed input, so the output change of a kernel mixes its own padding response with changes from upstream layers. We therefore compare zero and replicate padding again, now for each output channel and its kernel separately. We keep the network zero-padded and compute, from the same input $h$, the zero-padded output $z^{0}=\mathrm{conv}(\mathrm{pad}_{0}(h))$ and a replicate-padded output $z^{\mathrm{r}}=\mathrm{conv}(\mathrm{pad}_{\mathrm{rep}}(h))$ that is not propagated, so that $z^{0}-z^{\mathrm{r}}$ is the effect of zero padding in this layer alone. For each output channel of the convolutions in the kept modules, we call a location active if the activation of the channel there, \ie, its output after the following nonlinearity, if any, exceeds the 99.9th percentile of its interior activations. The channel responds to padding at a location if the location is active in at least half of the cases with zero padding and in at most 10\% with replicate padding. We then classify each responsive channel by the padding pattern it detects, \ie, by where on the border its response appears, and measure its write into the residual stream.

\subsection{Padding-Aware Kernels across Encoders}
\label{app:nosn_pad_kernels}

\setcounter{topnumber}{1}
\begin{figure}[!t]
    \centering
    \includegraphics[width=0.82\linewidth]{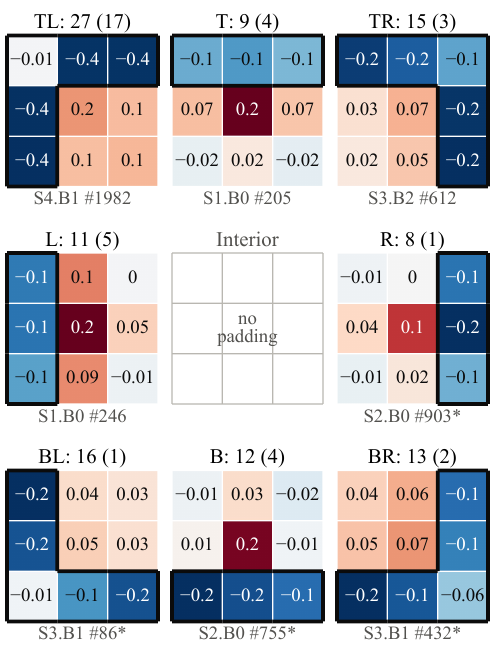}
    \caption{
        \textbf{Representative padding-aware kernels of PVTv2-B2-NoSN}, one for each padding pattern, arranged by the location they detect (four corners, four edges; the interior reads no padding). Heading, \eg, TL: 27 (17): number of channels that respond to zero padding at this location, and in parentheses the number that respond only there (exclusive channels). Below each kernel: the source of the shown channel as stage, block, and channel index, \eg, S4.B1 \#1982 is channel 1982 of the FFN DWConv in block 1 of Stage~4. Each $3\times3$ cell shows the effective weight $w\operatorname{sign}(\mu)$ normalized by $\max|w|$; outlined taps fall into padding at that location, and $^\ast$marks channels with $\mu<0$.
    }
    \label{fig:supp_pad_kernels}
\end{figure}

\begin{table}[t]
\centering
\scriptsize
\setlength{\tabcolsep}{2.4pt}
\begin{tabular}{@{}llccccc@{}}
\toprule
& & Original & \multicolumn{2}{c}{Replicate padding} & Flip & Phase \\
\cmidrule(lr){4-5}
Model & Block & $R_{\mathrm{TL}}$ & In stages & Downs. & $R_{\mathrm{TL}}$ / $R_{\mathrm{TR}}$ & $R_{\mathrm{TL}}$ / $R_{\mathrm{BR}}$ \\
\midrule
\multicolumn{7}{@{}l}{\textit{Kernel-oriented corner selection}} \\
NoSN & S3.b5 & 35.7 & \textbf{0.68} & 35.5 & 0.02 / \textbf{40.6} & 35.4 / 0.02 \\
TransNeXt-B & S3.b14 & 2.97 & \textbf{0.73} & 2.72 & 0.28 / \textbf{2.98} & 2.04 / 0.28 \\
\midrule
\multicolumn{7}{@{}l}{\textit{Geometry-anchored corner selection}} \\
CSWin-B & S3.b31 & 2.75 & 0.22 & \textbf{0.24} & 2.69 / 0.10 & \textbf{0.26} / 0.25 \\
VSSD-S & S4.b1 & 16.3 & 13.9 & \textbf{0.99} & 2.69 / 0.05 & \textbf{0.52} / 0.79 \\
FastVLM & S4.b0 & 24.9 & 10.8 & \textbf{0.65} & 3.88 / 0.04 & \textbf{0.03} / \textbf{1.25} \\
\bottomrule
\end{tabular}
\caption{
\textbf{Where the Corner Sink comes from and what selects its corner.} Each entry is $R_c$ of a corner $c$, defined as $R_{\mathrm{TL}}$ (Eq.~(2)) with TL replaced by $c$, at the block where $R_{\mathrm{TL}}$ of the unmodified model peaks (Block); $R_c>1$ means that $c$ is the largest-norm token. Original: $R_{\mathrm{TL}}$ of the unmodified model. Replicate padding tests which convolutions sustain the Corner Sink: $R_{\mathrm{TL}}$ after the zero padding of all convolutions inside the stages, or of all downsampling convolutions including the stem, is replaced with replicate padding. Flip tests whether the learned kernel orientation selects the corner: $R_{\mathrm{TL}}$ / $R_{\mathrm{TR}}$ after the kernels inside the stages are flipped horizontally. Phase tests whether the sampling geometry selects it: $R_{\mathrm{TL}}$ / $R_{\mathrm{BR}}$ after the sampling phase of all downsampling convolutions, including the stem, is shifted, \ie, their padding is moved from the top and left to the bottom and right. Bold: entries where the edit removes the Corner Sink at TL or moves it to another corner.
}
\label{tab:supp_pad_modules}
\end{table}

Based on Algorithm~\ref{alg:supp_pad_search}, we analyze PVTv2-B2-NoSN and TransNeXt-B. In both models, Step~1 keeps the convolutions inside the stages, namely the $3\times3$ DWConvs of the FFNs in Stage~3, which are ConvGLUs in TransNeXt-B.

\noindent\textbf{Padding-aware kernels of PVTv2-B2-NoSN.}
\Cref{fig:supp_pad_kernels} shows the padding-aware kernels identified in PVTv2-B2-NoSN, one representative for each padding pattern: the four corners and the four edges. Let $\mathcal{M}_b$ denote the taps that fall outside the image at location $b$, \ie, the five taps of the top row and left column for TL and three taps for an edge. At $b$, zero and replicate padding differ only on these taps: zero padding reads 0 there, whereas replicate padding reads nearby input values. These values are close to the mean interior input $\mu_j$ of channel $j$, which varies little across images, so the padding contribution is approximately
\begin{equation}
z^{0}_{b,j}-z^{\mathrm{r}}_{b,j}\approx-\mu_j\sum_{t\in\mathcal{M}_b}w_{j,t},
\label{eq:supp_pad_contrib}
\end{equation}
where $w_j$ is the $3\times3$ kernel. The response to padding thus depends only on the kernel weights on the padded taps, scaled by $\mu_j$. We therefore visualize the effective kernel $w_j\operatorname{sign}(\mu_j)$. A kernel that detects location $b$ has negative effective weights on $\mathcal{M}_b$: zero padding removes these inhibitory contributions, so the activation rises above the threshold only at $b$. Consistent with the asymmetric padding exposure of the padded downsampling (Fig.~4(a)), TL detectors are by far the most numerous among the corners. They appear only in Stages~3 and~4 and write far more strongly into the residual stream than the detectors at any other location. Their kernels show the inverse-L pattern of Fig.~5 and weigh the padded taps of TL more than the mirrored taps of TR, although a stride-1 DWConv reads five padded taps at every corner. The two strongest TL channels, both in the last block of Stage~3, read an input that already contains the corner component, so their response likely reflects both the zero padding and the inherited component (Fig.~7). The 17 exclusive TL detectors, \ie, the channels that respond to zero padding only at TL (TL: 27 (17) in \cref{fig:supp_pad_kernels}), are the channels edited in \cref{app:prescribed_outliers}.

\begin{figure*}[!t]
    \centering
    \includegraphics[width=\textwidth]{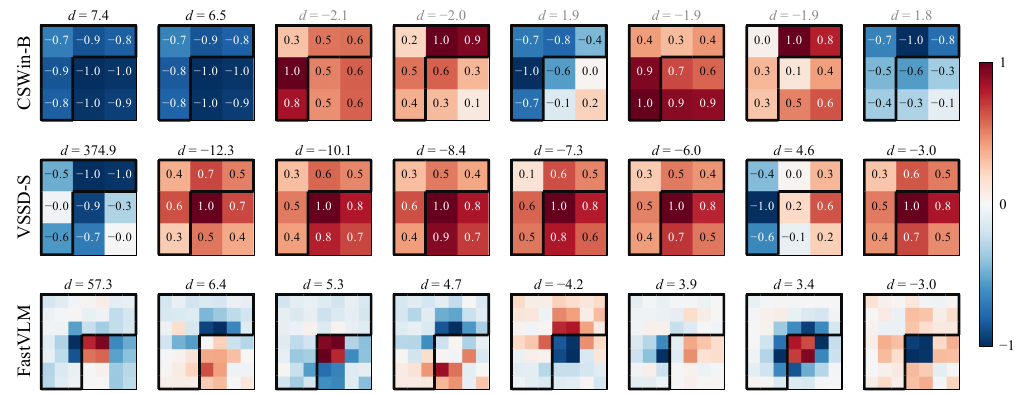}
    \caption{
        \textbf{Downsampling kernels that respond to TL padding need not be oriented toward TL.} Each row shows eight output channels of the stride-2 downsampling convolution that enters the Corner Sink stage. Each panel shows the kernel of one channel weighted by the mean activation of its input channels (red positive, blue negative); outlined taps read padding at the TL output. Above each panel, $d$ is the change of the TL output when zero padding replaces replicate padding, in units of the interior standard deviation; larger $|d|$ means a stronger response. We show channels with $|d|>3$, except for CSWin-B, which has only two (gray: $|d|\leq3$).
    }
    \label{fig:supp_classB_kernels}
\end{figure*}

\noindent\textbf{Kernel-oriented corner selection.}
We further test the role of these kernels in PVTv2-B2-NoSN and TransNeXt-B with three edits (\cref{tab:supp_pad_modules}). Each entry of the table is $R_c$ of a corner $c$, \ie, $R_{\mathrm{TL}}$ with TL replaced by $c$, at the block where the Corner Sink peaks. First, we replace the zero padding of one type of convolution with replicate padding. Doing so for the convolutions inside the stages, which in both models are the DWConvs of the FFNs, removes the Corner Sink, whereas doing so for the downsampling convolutions barely changes it. The TL direction is therefore formed by the padding-aware kernels of these DWConvs, and replicate padding suppresses it. Second, we flip the kernels of these DWConvs horizontally while keeping their padding. Since a stride-1 DWConv reads five padded taps at every corner, flipping turns the inverse-L kernels of TL into those of TR, and the Corner Sink moves from TL to TR. Third, we shift the sampling phase of the downsampling convolutions by moving their padding from the top and left to the bottom and right. This leaves the Corner Sink at TL and creates none at BR, because the inverse-L kernels detect only the TL padding pattern and do not respond at BR. The corner is thus selected by the learned orientation of the padding-aware kernels, and we call this mechanism \emph{kernel-oriented corner selection}. CSWin-B, VSSD-S, and FastVLM behave differently, as we analyze next.
\setcounter{topnumber}{99}%

\subsection{Geometry-Anchored Corner Selection}
\label{app:corner_classes}
\label{app:padding_aware_xarch}

\noindent\textbf{The corner is set by the downsampling.}
For CSWin-B, VSSD-S, and FastVLM, the two selection tests of \cref{tab:supp_pad_modules} point to the downsampling instead of the kernels inside the stages. Flipping all kernels inside the stages tests whether their learned orientation selects the corner; here the Corner Sink stays at TL, although its $R_{\mathrm{TL}}$ decreases in VSSD-S and FastVLM, so these kernels contribute to its strength but not to its position. Shifting the sampling phase of all downsampling convolutions, including the stem, tests whether the sampling geometry selects it; here it removes the TL preference, and in FastVLM the Corner Sink moves to BR. The corner therefore follows the sampling geometry rather than the kernel orientation, and we call this mechanism \emph{geometry-anchored corner selection}. Replacing the padding of the downsampling convolutions with replicate padding also removes the Corner Sink, so their zero padding is needed to form it. In all three models, the Corner Sink stage is preceded by a stride-2 downsampling convolution: a dense $3\times3$ convolution in CSWin-B, and a depthwise convolution in VSSD-S ($3\times3$) and FastVLM ($7\times7$). The padded stride-1 convolutions inside their stages, such as LePE, conditional PEs, and RepMixer, do not decide the corner, although in CSWin-B the zero padding of the LePEs is also needed to form the corner component.

\noindent\textbf{Why TL.}
All five encoders downsample with padded strided convolutions, whose padding exposure is asymmetric (Fig.~4(a)). For a stride-2 convolution with $k=2s-1$ and $p=s-1$, \ie, $k=3$ and $p=1$, on an even-sized input, the outputs in the first row read the top padding and those in the first column read the left padding, whereas the last row and column read no padding. TL is thus the only output that reads padding along both axes. The two mechanisms differ in whether this geometry selects the corner in the trained model. In PVTv2-B2-NoSN and TransNeXt-B, replacing or shifting the downsampling padding leaves the Corner Sink at TL (\cref{tab:supp_pad_modules}); the corner is selected by the TL-oriented kernels inside the stages (\cref{app:nosn_pad_kernels}), whose orientation the asymmetric exposure may have shaped during training. In CSWin-B, VSSD-S, and FastVLM, the Corner Sink depends on the downsampling padding itself, so the geometry selects TL directly, without kernels oriented toward it. This holds for the $3\times3$ convolutions of CSWin-B and VSSD-S, whether dense or depthwise. The $7\times7$ convolution of FastVLM ($p=3$) also reads padding at the bottom and right, so every corner reads padding along both axes, but TL reads the most: three rows and columns at the top and left against two at the bottom and right.

\noindent\textbf{Kernels.}
\Cref{fig:supp_classB_kernels} shows kernels of these downsampling convolutions. Since TL already reads the most padding, we do not need the corner selectivity of Algorithm~\ref{alg:supp_pad_search}. For each output channel $o$, we instead measure $d$, the change that zero padding causes in its TL output, \ie, $z^{0}_{o}-z^{\mathrm{r}}_{o}$ of Step~2 at TL averaged over images, in units of the standard deviation of $o$ over the interior positions; channels with $|d|>3$ respond strongly to the TL padding. The colors in \cref{fig:supp_classB_kernels} show the spatial pattern of each kernel, whereas $d$ measures its response strength. The response at TL comes from the padding exposure together with the kernel weights (\cref{eq:supp_pad_contrib}), so a kernel need not be oriented toward TL to respond most there. Unlike the inverse-L kernels of \cref{fig:supp_pad_kernels}, most strongly responsive kernels of VSSD-S have a single sign. The kernels of FastVLM are mixed and partly oriented toward TL, yet the phase shift moves the Corner Sink to BR. In both models, the kernel orientation is thus not what selects the corner. CSWin-B has only two strongly responsive channels. The kernel weights thus set how strongly each channel responds at TL, whereas the padding exposure of the downsampling decides the corner.

\begin{figure*}[!t]
    \centering
    \includegraphics[width=\textwidth]{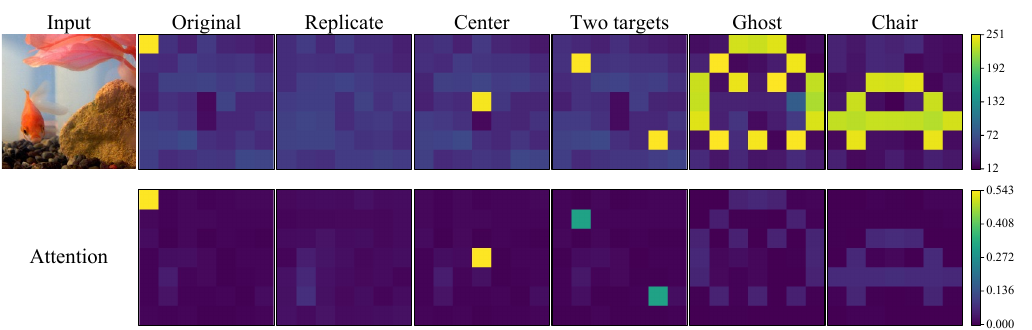}
    \caption{
        \textbf{Moving and multiplying the Corner Sink of PVTv2-B2-NoSN.} One validation image under each edit (columns). Top: token norms after the last block, before the final LayerNorm. Bottom: attention that each token receives in the last Stage-4 block, averaged over heads and queries. Each row uses one linear color scale, given by the color bar on the right. Original: unmodified model. Replicate: the 17 exclusive TL detectors use replicate padding. Center, Two targets, Ghost, and Chair: the TL padding pattern is presented to these detectors at the target positions of the $7\times7$ grid. All weights are unchanged. The attention follows the high-norm tokens in every column, so the edits move and multiply the attention sink, not only the norm outlier, and multiple sinks split the attention among them.
    }
    \label{fig:supp_relocate}
\end{figure*}

\noindent\textbf{A special case: DeepSeek-OCR-2.}
DeepSeek-OCR-2 connects a SAM encoder with absolute positional encodings to a Qwen2 encoder through a convolutional neck and two stride-2 convolutions, and its TL token is also the first token of the Qwen2 sequence. On example documents, SAM shows no TL outlier, a weak one appears after the neck, the Qwen2 encoder amplifies it, and replicate padding in the two stride-2 convolutions removes it. Since we tested only example documents, without the flip and phase tests, and cannot separate the padding from the first sequence position, we do not assign it to either mechanism.

\subsection{Moving and Multiplying the Corner Sink}
\label{app:prescribed_outliers}
\label{app:sink_relocation}

\noindent\textbf{Intervention.}
This experiment tests kernel-oriented corner selection directly (\cref{app:nosn_pad_kernels}). If the TL detectors of PVTv2-B2-NoSN select the corner by responding to the TL padding pattern, presenting this pattern to them at another position $p$ should move the Corner Sink to $p$ without retraining. We edit only the 17 exclusive TL detectors of \cref{fig:supp_pad_kernels}, found by Algorithm~\ref{alg:supp_pad_search} before this experiment, and keep the other 19,439 channels and all weights unchanged. For each TL detector, we use replicate padding, which removes the TL padding pattern at the true corner. At a target $p$, we additionally set the input of the taps in $\mathcal{M}_{\mathrm{TL}}$, \ie, the top row and left column of its $3\times3$ window (\cref{eq:supp_pad_contrib}), to zero, which reproduces the TL padding pattern there. Targets are positions on the $7\times7$ Stage-4 grid; in Stage~3, target $(a,b)$ corresponds to $(2a,2b)$, the position read by the center tap of the Stage-4 downsampling convolution. The same 17 TL detectors are edited for every target. We read the token norms after the last block, before the final LayerNorm, and the Stage-4 attention on 1,000 ImageNet-1K validation images.

\noindent\textbf{Moving the Corner Sink.}
With replicate padding, the 17 TL detectors no longer see the TL padding pattern, and the Corner Sink disappears together with the attention it receives (\cref{fig:supp_relocate}, Replicate); the norm map then follows the image content. The same change in all other channels leaves the Corner Sink unchanged. Presenting the TL padding pattern to the TL detectors at the interior position $(3,3)$ creates a sink there that matches the original Corner Sink in norm and in received attention (Center), whereas the same edit in all other channels creates none. The pattern must match the orientation of the detectors: the BR padding pattern at $(3,3)$ creates no sink. If zero padding is kept at the true corner, the real and the reproduced TL padding patterns coexist and split the sink between them. The edit works at every other position of the grid, so the sink can be placed anywhere.

\noindent\textbf{Multiple sinks.}
Presenting the TL padding pattern at several targets at once creates several sinks (Two targets, Ghost, and Chair). Their norm maps reproduce the prescribed shapes, although only the padding seen by the 17 TL detectors is changed, and each target reaches a norm comparable to that of the original Corner Sink (\cref{fig:supp_relocate}, top row). The sinks share the attention: with one color scale per row, a single sink (Original, Center) receives the largest share, each of the two sinks in Two targets receives about half of it, and each target of Ghost and Chair receives less still (\cref{fig:supp_relocate}, bottom row).

\subsection{Retraining with Symmetric Padded Downsampling and Absolute Positional Encodings}
\label{app:retrain}

\begin{table}[t]
\centering
\footnotesize
\setlength{\tabcolsep}{2.5pt}
\begin{tabular}{@{}lccccc@{}}
\toprule
Variant & $c$ & $R_c$ & $P_c$ (\%) & Sink share & Top-1 \\
\midrule
Original NoSN, $224$ & TL & 3.86 & 100 & 0.56 & 65.8 \\
(1) Symmetric, $225$ & varies & 1.16--1.89 & 98--100 & 0.56--0.63 & 65.5--66.0 \\
(2) Abs.\ PE, $224$ & TL & 3.59 & 100 & 0.34 & 60.7 \\
\bottomrule
\end{tabular}
\caption{
\textbf{Corner Sink of PVTv2-B2-NoSN retrained from scratch.} Both variants still form a Corner Sink, at a corner that varies between seeds with symmetric padding and at TL with absolute positional encodings. $c$: the corner with the largest $R_c$. In (1), the sink share is summed over the two corners that receive the attention. Ranges are over the six seeds in (1). All variants are at epoch 25, and the original NoSN is the final model.
}
\label{tab:supp_retrain}
\end{table}

\begin{figure*}[t]
\centering
\includegraphics[width=\textwidth]{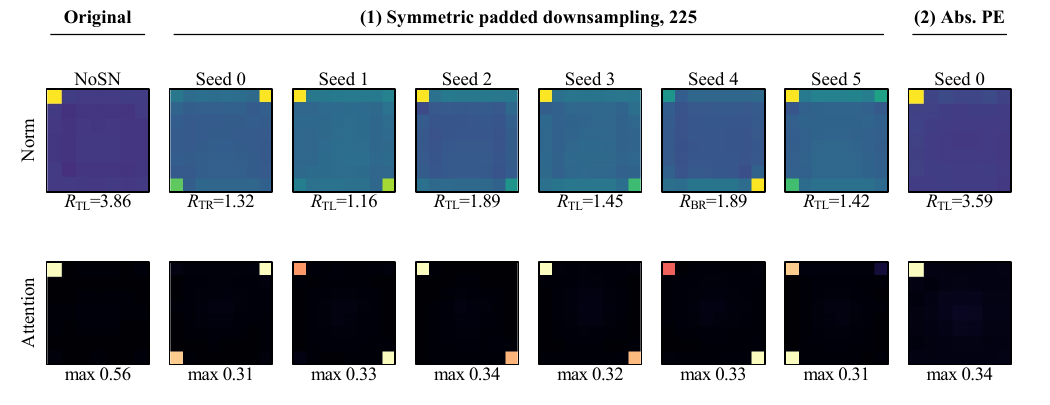}
\caption{
\textbf{Norm and attention maps of the retrained variants at S4.b2.} Top: token norm, with $R_c$ of \cref{tab:supp_retrain} below each map. Bottom: attention share received by each key, with its maximum below each map. With symmetric padding, the Corner Sink forms at corners that vary between seeds; with absolute positional encodings, it forms at TL.
}
\label{fig:supp_retrain_maps}
\end{figure*}

We retrain PVTv2-B2-NoSN from scratch with modifications of how zero padding enters the network: (1) symmetric instead of asymmetric padded downsampling, and (2) absolute positional encodings instead of the zero-padded FFN DWConvs. All variants follow the 300-epoch NoSN recipe, and we analyze them at epoch 25, since in the original NoSN the Corner Sink has already formed at TL by epoch 15, its earliest saved checkpoint. In both cases, the Corner Sink still forms.

\noindent\textbf{Measurement.}
As in Tab.~1, we extract features from the final block, S4.b2, before the final normalization, on 1,000 ImageNet-1K validation images. Since the Corner Sink need not form at TL in (1), we compute $R_c$ and $P_c$ of Eq.~(2) for each corner $c$, with TL replaced by $c$, and report the corner with the largest $R_c$. The sink share is the attention share received by the corner keys at S4.b2; the uniform share is 0.020 per key at $224\times224$ and 0.016 at $225\times225$.

\noindent\textbf{(1) Symmetric padding moves the Corner Sink away from TL.}
A padded downsampling convolution ($k=2s-1$, $p=s-1$) reads padding at the bottom and right only if its input size satisfies $H\equiv1\pmod{s}$. Increasing the input from $224\times224$ to $225\times225$ changes the input sizes of the downsampling convolutions from 224, 56, 28, and 14 to 225, 57, 29, and 15, which all satisfy this condition, so all four corners read the same padding. We resize the Stage-1--3 maps by adaptive average pooling ($57\to56$, $29\to28$, $15\to14$) before the spatial-reduction convolution, so that every token enters the keys and values.

In all six seeds, the Corner Sink still forms, but its corner differs between seeds (\cref{tab:supp_retrain,fig:supp_retrain_maps}). In each seed, one corner has the largest norm in almost every image, and the attention is split between this corner and a second one, which together receive a share comparable to that of TL in the original NoSN. Symmetric padding thus changes where the Corner Sink forms, but does not prevent it from forming. With asymmetric padding, it forms at TL, the only corner that reads padding along both axes; with symmetric padding, it still forms, but at corners that vary between training runs.

\noindent\textbf{(2) With absolute positional encodings, the Corner Sink still forms at TL.}
Our main analysis model obtains its positional information from the zero-padded FFN DWConvs, and its downsampling convolutions are also zero-padded. To test whether the Corner Sink still forms without the padded DWConvs, we replace the DWConvs with learnable absolute positional encodings added at the input of each stage, as in PVTv1, at $224\times224$, so that the downsampling convolutions are the only padded modules. The Corner Sink still forms at TL (\cref{tab:supp_retrain,fig:supp_retrain_maps}).

\noindent\textbf{Summary.}
The Corner Sink forms whenever the downsampling convolutions are zero-padded, with symmetric or asymmetric padding and with DWConvs or absolute positional encodings. Asymmetric padding determines only where it forms, placing it at TL.

\section{Extended Evaluation of DPR and IVR}
\label{app:extended_interventions}

\subsection{Downstream Evaluation Protocol}
\label{app:downstream_protocol}

\begin{table}[!tb]
\centering
\footnotesize
\setlength{\tabcolsep}{3pt}
\begin{tabularx}{\columnwidth}{@{}l>{\raggedright\arraybackslash}X>{\raggedright\arraybackslash}X@{}}
\toprule
 & ADE20K & NYUv2 \\
\midrule
Train / eval images & 20,210 / 2,000 (val) & 24,231 / 654 (Eigen test) \\
Features & last stage, after final LN & last stage, after final LN, + global average \\
Head & BN + $1\times1$ conv & BN + $1\times1$ conv, 256 depth bins \\
Loss & cross-entropy & scale-invariant log loss \\
Train crop (feature map) & $512\times512$ ($16\times16$) & $416\times544$ ($13\times17$) \\
Optimizer & AdamW, lr $10^{-3}$, wd $10^{-4}$ & AdamW, lr $5\times10^{-3}$ \\
Schedule & 1,500-iter warmup, poly, 40k iter. & 12,800-iter warmup, cosine, 38.4k iter. \\
Batch size & 16 & 16 \\
Evaluation & sliding window 512, stride 341 & $480\times640$, Eigen crop, flip \\
Metric & mIoU & RMSE \\
\bottomrule
\end{tabularx}
\caption{
\textbf{Linear-probe protocol for dense prediction}, following DVT. The backbone is frozen, and the result after the last iteration is reported. For NYUv2, we follow the standard split and evaluation crop of Eigen et al., which exclude the invalid image border.
}
\label{tab:supp_dense_protocol}
\end{table}

\begin{table*}[!tb]
\centering
\small
\begin{tabular*}{\textwidth}{@{\extracolsep{\fill}}lccccrr@{}}
\toprule
 & Sink share & Norm & $R$ & \multicolumn{3}{c}{ADE20K} \\
\cmidrule(l){5-7}
Padding & TL / $g$ & TL / $g$ & TL / $g$ & mIoU$\uparrow$ & mAcc$\uparrow$ & aAcc$\uparrow$ \\
\midrule
Zero (Original) & 0.565 / -- & 252.2 / -- & 3.89 / -- & 27.23 & 36.81 & 66.28 \\
\midrule
\multicolumn{7}{@{}l}{\textit{Copy-based}} \\
Replicate (Tab.~3) & 0.007 / 0.601 & 49.8 / 251.1 & 0.74 / 3.76 & \textbf{27.30} & 36.93 & 66.35 \\
Reflect & 0.009 / 0.588 & 49.6 / 250.7 & 0.68 / 3.47 & 27.16 & 36.70 & 66.05 \\
Circular & 0.008 / 0.591 & 44.4 / 249.2 & 0.66 / 3.79 & 26.90 & 36.58 & 65.72 \\
\midrule
\multicolumn{7}{@{}l}{\textit{Statistics-based}} \\
rcmean & 0.007 / 0.598 & 49.1 / 250.1 & 0.70 / 3.59 & \textbf{27.30} & \textbf{36.96} & \textbf{66.48} \\
rowcolmean & 0.009 / 0.589 & 47.3 / 249.9 & 0.68 / 3.65 & 27.11 & 36.78 & 65.87 \\
ringmean & 0.008 / 0.592 & 47.3 / 249.7 & 0.68 / 3.60 & 27.12 & 36.76 & 65.97 \\
globalmean & 0.008 / 0.589 & 49.0 / 249.7 & 0.72 / 3.73 & 27.06 & 36.71 & 65.89 \\
dsmean & 0.007 / 0.587 & 47.5 / 249.6 & 0.72 / 3.81 & 27.09 & 36.75 & 66.13 \\
\bottomrule
\end{tabular*}
\caption{
\textbf{Padding choices of the DPR spatial branch} on PVTv2-B2-NoSN. Every choice moves the sink from TL to the register $g$ and keeps ADE20K accuracy close to Original.
}
\label{tab:supp_padding_ablation}
\end{table*}

Sec.~5.3 reports the results of the interventions on ADE20K semantic segmentation, NYUv2 monocular depth estimation, and ImageNet-1K classification (Tab.~3). Here we give the details of the linear-probe and classification evaluations.

\noindent\textbf{Dense prediction.}
Following TTR and Denoising ViT (DVT), we use the linear-probe protocol of DVT, which follows the linear evaluation of DINOv2. The backbone is frozen and runs with the intervention in its forward pass, and only a linear head is trained on its output features (\cref{tab:supp_dense_protocol}). Since the encoders are hierarchical, we use only the output of the last stage, read after the final LayerNorm, \ie, a feature map downsampled by $32\times$ from the input. For NYUv2, DVT concatenates the class token to every patch token; since HViTs have no class token, we concatenate the global average of the spatial tokens instead. The registers of DPR and TTR enter neither the feature map nor this average. All runs use the total batch size of DVT and seed 0, and we report the result after the last iteration.

\noindent\textbf{Input resolution and padding exposure.}
All input sizes are multiples of 32 (\cref{tab:supp_dense_protocol}): $512\times512$ for ADE20K in both training and the sliding-window evaluation, and $416\times544$ for training and $480\times640$ for testing on NYUv2. Every feature map that enters a padded downsampling convolution is therefore divisible by its stride, so, as at the training resolution of $224\times224$, the downsampling reads only the top and left zero padding (Sec.~4.2). The models are thus evaluated under the same padding exposure as in our analysis.

\noindent\textbf{Classification.}
ImageNet-1K top-1 accuracy is measured with the original pretrained classifier on all 50,000 validation images, using the global average of the spatial tokens after the final LayerNorm, without retraining. Images are resized to 248 pixels with bicubic interpolation and center-cropped to $224\times224$.

\subsection{Ablation on Spatial Padding Choices}
\label{app:padding_ablation}

\begin{figure*}[!tb]
    \centering
    \includegraphics[width=\textwidth]{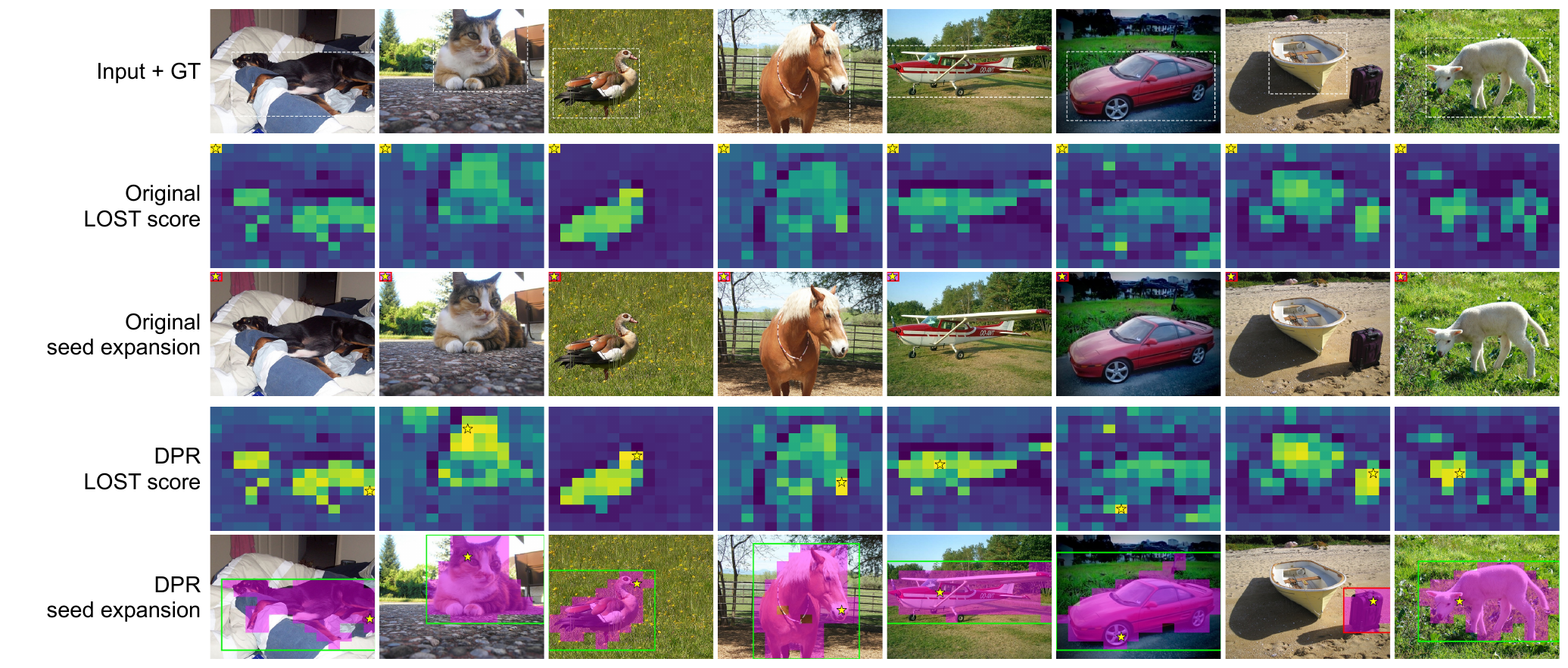}
    \caption{
    \textbf{LOST on PVTv2-B2-NoSN without and with DPR}, with the seed shown as a star. Without DPR, the TL outlier is always the seed and the predicted box collapses to the corner; with DPR, the seed falls on the object. Rows: input with ground-truth boxes (dashed), and the LOST score (negative degree, brighter is lower) and seed expansion of each model. In the seed expansion, solid boxes show the LOST predictions, green if correct and red if wrong. The same eight images, one per class, are used for all encoders (\cref{fig:supp_lost_fastvlm,fig:supp_lost_vssd,fig:supp_lost_cswin,fig:supp_lost_transnext}); both models use the best configuration of DPR.
    }
    \label{fig:supp_lost}
\end{figure*}

\noindent\textbf{Setting.}
The spatial branch of DPR replaces zero padding with a border-insensitive padding, and therefore Tab.~3 uses replicate padding. To test whether the results depend on this choice, we change the padding of the DPR spatial branch on PVTv2-B2-NoSN, while the register keeps zero padding. All other settings follow Tab.~3. For each choice, we report how the sink is split between TL and the register $g$ and how their norms change, and we evaluate on ADE20K with the protocol of \cref{app:downstream_protocol}. The sink statistics are measured in S4.b2 and averaged over 1,000 ImageNet-1K validation images: the sink share is the attention that the spatial queries give to a token, averaged over queries and heads; the norm is the L2 norm of a token before the final LayerNorm; and $R$ is this norm divided by the largest norm of the spatial tokens other than TL, so that $R$ of TL is $R_{\mathrm{TL}}$. Besides mIoU (mean intersection over union across classes), we report two pixel-level accuracies: mAcc (mean accuracy), the fraction of correctly labeled pixels of each class averaged over classes, and aAcc (all accuracy), the fraction of correctly labeled pixels over all annotated pixels. mAcc weights every class equally, whereas aAcc is dominated by classes that cover many pixels.

\noindent\textbf{Padding choices.}
Let $t\in\mathbb{R}^{H\times W}$ be one channel of the feature map that enters a convolution of the spatial branch; every choice is applied to each channel separately. On PVTv2-B2-NoSN, these convolutions are $3\times3$ DWConvs with a padding of one pixel on each side, and each choice fills this padding as follows:
\begin{itemize}
\setlength{\itemsep}{0pt}\setlength{\parskip}{0pt}\setlength{\topsep}{2pt}
\item \emph{Zero} (Original): every padded entry is zero.
\item \emph{Replicate}: each padded entry copies the nearest boundary entry of $t$, so a padded corner takes the value of the corner entry.
\item \emph{Reflect}: $t$ is mirrored at the border without repeating the boundary entry; \eg, for a $3\times3$ convolution with a one-pixel padding, the padded row above $t$ copies its second row.
\item \emph{Circular}: $t$ is wrapped around, so the padded row above $t$ copies its last row, and the padded column to its left copies its last column.
\item \emph{rcmean}: each padded row or column takes the mean of the adjacent boundary row or column of $t$, and each padded corner takes the mean of the two adjacent boundary lines, counting their shared entry once.
\item \emph{rowcolmean}: a padded entry above or below $t$ in column $x$ takes the mean of column $x$ of $t$, and a padded entry to the left or right in row $y$ takes the mean of row $y$ of $t$; each padded corner takes the mean of the two adjacent boundary lines, as in rcmean.
\item \emph{ringmean}: every padded entry takes the mean of the boundary entries of $t$, \ie, of its outermost ring.
\item \emph{globalmean}: every padded entry takes the mean of all entries of $t$.
\item \emph{dsmean}: every padded entry takes one constant, the mean of $t$ in the Original model over 1,000 ImageNet-1K training images.
\end{itemize}
Replicate, reflect, and circular are copy-based: they copy entries of $t$. The last five choices are statistics-based: they fill the padding with a mean of $t$, computed on each input image except for dsmean. Dsmean is a constant like zero padding and differs from it only in using the expected value of $t$ instead of zero.

\noindent\textbf{Results.}
Every padding choice separates the sink from TL in the same way (\cref{tab:supp_padding_ablation}): the spatial TL token keeps less than 0.01 of the attention, while the register takes over the share and the norm of the original TL, and $R_{\mathrm{TL}}$ drops from 3.89 to 0.66--0.74, below 1. On ADE20K, the choices stay close to Original: mIoU ranges from 26.90 (circular) to 27.30 (replicate and rcmean), against 27.23 for Original, and circular is also the lowest in mAcc and aAcc. Thus, although no padding choice markedly improves the linear probe with DPR alone, every choice moves the corner outlier away from the spatial feature map at its source: the Corner Sink leaves the spatial TL token, the learned sink is kept in the register, and the spatial feature map becomes more interpretable, as shown for replicate padding in Fig.~10. DPR is therefore not tied to replicate padding: any of these border-insensitive paddings can serve as its spatial branch.

\subsection{Unsupervised Object Discovery with LOST}
\label{app:lost}

\begin{table}[!tb]
\centering
\small
\setlength{\tabcolsep}{5pt}
\begin{tabular}{@{}lcc@{}}
\toprule
Model & Original & DPR \\
\midrule
\multicolumn{3}{@{}l}{\scriptsize\textit{For reference}} \\
Whole-image box & \multicolumn{2}{c}{35.9} \\
\midrule
PVTv2-B2-NoSN & 0.0 & \textbf{48.1} \\
VSSD-S & 5.3 & \textbf{39.8} \\
FastVLM & 11.6 & \textbf{42.8} \\
\midrule
CSWin-B & 35.9 & 35.9 \\
TransNeXt-B & 35.9 & 35.9 \\
\bottomrule
\end{tabular}
\caption{
\textbf{LOST CorLoc (\%) on VOC 2012 trainval.} Where the TL outlier breaks LOST, DPR restores it well above the whole-image box; CSWin-B and TransNeXt-B stay at the whole-image box with and without DPR.
}
\label{tab:supp_lost}
\end{table}

\begin{table}[!tb]
\centering
\footnotesize
\setlength{\tabcolsep}{3.5pt}
\begin{tabular}{@{}lcccc@{}}
\toprule
 & \multicolumn{2}{c}{CSWin-B} & \multicolumn{2}{c}{TransNeXt-B} \\
\cmidrule(lr){2-3}\cmidrule(l){4-5}
 & Original & DPR & Original & DPR \\
\midrule
Attention share of TL & 0.116 & 0.005 & 0.536 & 0.007 \\
Mean key cosine & 0.82 & 0.83 & 0.80 & 0.81 \\
Key pairs with cosine $>0.45$ & 93\% & 94.3\% & 97.5\% & 97.8\% \\
TL is the seed & 99.8\% & 0.5\% & 1.2\% & 3.2\% \\
Seed in a GT box & 10\% & 26\% & 38\% & 37\% \\
Best CorLoc & 35.9 & 35.9 & 35.9 & 35.9 \\
\bottomrule
\end{tabular}
\caption{
\textbf{Keys of the first block of the last stage in CSWin-B and TransNeXt-B.} DPR removes the sink in both encoders, but their keys share a dominant direction and carry little object structure, so LOST stays at the whole-image box. Attention share: attention that the spatial queries give to TL (uniform: 0.005). The seed statistics use a Gram bias that sparsifies the graph; a random patch lies in a GT box in about 45\% of the images. Attention and cosine statistics use 200 VOC 2012 trainval images.
}
\label{tab:supp_lost_keys}
\end{table}

\begin{table}[!tb]
\centering
\footnotesize
\setlength{\tabcolsep}{3pt}
\begin{tabularx}{\columnwidth}{@{}lc>{\raggedright\arraybackslash}Xl@{}}
\toprule
Model & Sel. & Convolutions with replicate padding in the DPR spatial branch & IVR block \\
\midrule
PVTv2-B2-NoSN & K & FFN $3\times3$ DWConvs of S3--S4 & S4.b2 \\
TransNeXt-B & K & ConvGLU $3\times3$ DWConvs of S3--S4 & S4.b4 \\
\midrule
CSWin-B & G & $3\times3$ stride-2 merging convolutions into S3 and S4 & S4.b1 \\
VSSD-S & G & $3\times3$ stride-2 DWConvs into S3 and S4 & S4.b4 \\
FastVLM & G & All padded convolutions of S3--S5 & S5.b1 \\
\bottomrule
\end{tabularx}
\caption{
\textbf{Placement of DPR and IVR across architectures.} The convolutions follow the corner selection (Sel.) of each encoder, kernel-oriented (K) or geometry-anchored (G) (\cref{app:padding_mechanism}). IVR is applied in the last attention block of the last stage.
}
\label{tab:supp_xarch_place}
\end{table}

\begin{table*}[!tb]
\centering
\footnotesize
\setlength{\tabcolsep}{2pt}
\begin{tabular*}{\textwidth}{@{\extracolsep{\fill}}lcccccccccc@{}}
\toprule
 & & \multicolumn{2}{c}{Sink share} & \multicolumn{2}{c}{$R_{\mathrm{TL}}$ (model output)} & \multicolumn{4}{c}{ADE20K mIoU$\uparrow$} \\
\cmidrule(lr){3-4}\cmidrule(lr){5-6}\cmidrule(l){7-10}
Model & Sel. & Original (TL) & DPR (TL / $g$) & Original & DPR & Original & IVR & DPR & DPR+IVR \\
\midrule
PVTv2-B2-NoSN & K & 0.401 & 0.002 / 0.402 & 3.67 & 0.63 & 27.23 & 28.62 & 27.30 & \textbf{28.72} \\
 & & & & & & & \scriptsize$+1.39$ & \scriptsize$+0.07$ & \scriptsize$+1.49$ \\
TransNeXt-B & K & 0.426 & 0.009 / 0.400 & 1.00 & 0.41 & 24.74 & 25.10 & 25.40 & \textbf{25.65} \\
 & & & & & & & \scriptsize$+0.36$ & \scriptsize$+0.66$ & \scriptsize$+0.91$ \\
\midrule
CSWin-B & G & 0.048 & 0.002 / 0.048 & 2.25 & 0.56 & \textbf{25.75} & 25.54 & 25.38 & 25.20 \\
 & & & & & & & \scriptsize$-0.21$ & \scriptsize$-0.37$ & \scriptsize$-0.55$ \\
VSSD-S & G & 0.206 & 0.014 / 0.338 & 2.79 & 0.54 & 23.78 & \textbf{23.82} & 23.35 & 23.40 \\
 & & & & & & & \scriptsize$+0.04$ & \scriptsize$-0.43$ & \scriptsize$-0.38$ \\
FastVLM & G & 0.561 & 0.006 / 0.757 & 16.40 & 0.45 & 35.62 & 35.55 & 35.84 & \textbf{36.41} \\
 & & & & & & & \scriptsize$-0.07$ & \scriptsize$+0.22$ & \scriptsize$+0.79$ \\
\bottomrule
\end{tabular*}
\caption{
\textbf{Sink statistics and ADE20K mIoU of DPR and IVR across architectures.} DPR brings $R_{\mathrm{TL}}$ below 1 and moves the sink attention from TL to $g$ in every encoder, while the change in ADE20K mIoU, given below each result relative to Original, differs between encoders. Sel.: corner selection (\cref{tab:supp_xarch_place}). $R_{\mathrm{TL}}$ is measured on the model output read by the probe, \ie, after the last block and the final LayerNorm (the final convolution for FastVLM). The sink statistics use 16 ADE20K validation images at $512\times512$, where a uniform share is 0.004 (0.016 for FastVLM). The mIoU of PVTv2-B2-NoSN follows Tab.~3; the other encoders use a total batch size of 64, 10k iterations, a learning rate of $2\times10^{-3}$, and a 375-iteration warmup. Single seed.
}
\label{tab:supp_xarch}
\end{table*}

\noindent\textbf{Setting.}
Following the protocol of trainable registers and test-time registers, we apply LOST with the attention-key features to five encoders, PVTv2-B2-NoSN, TransNeXt-B, CSWin-B, VSSD-S, and FastVLM, without and with DPR on PASCAL VOC 2012 trainval and report the correct localization (CorLoc). We do not evaluate DeepSeek-OCR-2, since it is trained on document images rather than natural images. LOST builds a graph over the patches of an image, in which two patches are connected if their features correlate positively. It takes the patch with the lowest degree, \ie, the fewest such connections, as the seed, adds low-degree patches that correlate positively with the seed (seed expansion), and predicts the box of the resulting region. As in test-time registers, we manually add a bias to the Gram matrix of the features and report the best configuration. Unlike these works, which sweep the last four layers of a plain ViT, we sweep all blocks of the last stage, \eg, the three blocks of Stage~4 for PVTv2-B2-NoSN, since the number of blocks in the last stage differs between HViTs. Since the official implementation of CSWin-B assumes a square token map whose size is fixed when the model is built, we resize all images to $448\times448$, except for FastVLM, which keeps its input resolution of $1024\times1024$. IVR acts only in the last attention block, where it replaces the value of the register after the keys are computed, so it does not affect the LOST results, and we evaluate only DPR.

\noindent\textbf{DPR restores LOST where the TL outlier breaks it.}
In PVTv2-B2-NoSN, VSSD-S, and FastVLM, the TL outlier takes the seed of the Original model (\cref{fig:supp_lost,fig:supp_lost_fastvlm,fig:supp_lost_vssd}). Its key is anti-correlated with the keys of all other patches, so TL has the lowest degree, the seed expansion never leaves the TL cell, and the predicted box collapses to the corner. LOST thus fails almost completely, below the whole-image box (\cref{tab:supp_lost}). DPR moves the outlier into the register, the seed falls on the object, and CorLoc rises well above the whole-image box. Selecting the block and the bias on one half of the images and evaluating on the other half gives the same configuration for every model.

\noindent\textbf{DPR leaves the overall key similarity unchanged in CSWin-B and TransNeXt-B.}
In these two encoders, LOST stays unchanged by DPR, at the whole-image box (\cref{tab:supp_lost}), although DPR removes the sink. \Cref{tab:supp_lost_keys} analyzes the keys that LOST reads in the first block of the last stage. In both encoders, TL is a strong sink there, and DPR reduces its attention share to about the uniform share. The keys, however, share a dominant direction: almost all pairs have a cosine above 0.45. Without a bias, the graph is therefore complete, all patches have the same degree, and LOST predicts the whole image for both models (\cref{fig:supp_lost_cswin,fig:supp_lost_transnext}). LOST measures the similarity between keys, whereas the sink is an effect between queries and keys, so LOST sees the sink only as far as the TL key differs from the other keys. In CSWin-B, the TL key is less similar to the others: once a bias sparsifies the graph, TL becomes the seed of almost every image, and DPR removes this. In TransNeXt-B, the TL key is as similar to the others as an ordinary key, so TL rarely becomes the seed at any bias; its sink arises in the attention, which normalizes the queries and keys and scales their product with a large learned temperature, so that a small difference between keys becomes a large difference in attention. In both encoders, the seeds after DPR fall in a ground-truth box less often than a random patch, so no bias localizes beyond the whole-image box. DPR thus removes the sink, but LOST cannot benefit, because the keys of these encoders do not separate objects. This may be related to the attention designs of these encoders, \ie, the stripe windows of CSWin-B and the aggregated attention of TransNeXt-B; a further analysis is beyond the scope of this work.

\subsection{Downstream Results across Architectures}
\label{app:cross_arch_evaluation}

\noindent\textbf{Placement of DPR and IVR.}
We evaluate the downstream performance of DPR and IVR on the same five encoders as in \cref{app:lost}. With Algorithm~\ref{alg:supp_pad_search} and the tests of \cref{app:corner_classes}, we locate in each encoder the convolutions that form the TL response and apply DPR to them (\cref{tab:supp_xarch_place}): the spatial branch replaces their zero padding with replicate padding, and the register copies the TL token at the first of these convolutions and keeps zero padding afterwards. The register passes through every token mixer as one more token: it is an additional key in the aggregated attention of TransNeXt-B and in every stripe window of CSWin-B, and an additional term in the global key--value sum of the NC-SSD mixer of VSSD-S, a linear attention without softmax. IVR is applied in the last attention block of the last stage, as in PVTv2.

\noindent\textbf{DPR moves the Corner Sink into the register.}
We measure the attention share of TL and of the register in the block where IVR is applied, and $R_{\mathrm{TL}}$ on the model output (\cref{tab:supp_xarch}); since these shares are measured on ADE20K at $512\times512$ and in a single block, they are not directly comparable to the Stage-4 shares in Sec.~5.1. In all five encoders, DPR brings $R_{\mathrm{TL}}$ below 1 and leaves the spatial TL token at most 0.014 of the attention, while the register receives a share comparable to or larger than that of the original TL. DPR thus removes the corner artifact from the spatial features without removing the sink: the network keeps the attention it allocates to the sink, which now goes to the register. This holds for both kinds of corner selection and for every token mixer through which the register is routed.

\noindent\textbf{IVR makes the sink readable.}
After DPR, the sink still returns the value of the register, which carries no image content. IVR replaces this value with the mean spatial value, so that the attention mass of the sink returns pooled image content to every spatial token (Sec.~5.2). Adding IVR to DPR improves mIoU in PVTv2-B2-NoSN, TransNeXt-B, and FastVLM, where the sink takes a large share of the attention, and DPR+IVR is the best variant in these three encoders (\cref{tab:supp_xarch}). In CSWin-B, whose sink receives only a small share, IVR has little attention to redistribute and does not help. IVR therefore makes the features more readable for the linear probe when the sink holds a substantial part of the attention.

\noindent\textbf{DPR also changes the border.}
DPR alone lowers mIoU in CSWin-B and VSSD-S (\cref{tab:supp_xarch}). DPR removes the TL artifact, but its replicate padding changes the padding seen by every border token, not only by TL, so the frozen backbone also processes border features that differ from those it was trained on; in CSWin-B and VSSD-S, tokens along the top and left borders indeed become brighter after DPR (\cref{fig:supp_dprvis_cswin,fig:supp_dprvis_vssd}). When the sink holds a large share of the attention, as in TransNeXt-B and FastVLM, removing the artifact outweighs this side effect. In CSWin-B and VSSD-S, whose TL receives a smaller share of the attention, the change of the border dominates, and adding IVR does not recover the loss. DPR therefore restores the spatial TL token, but does not fully remove the effect of the border.

\subsection{How IVR Improves Dense Prediction}
\label{app:ivr_explain}

\begin{table}[t]
\centering
\footnotesize
\setlength{\tabcolsep}{3pt}
\begin{tabular}{@{}lcccc@{}}
\toprule
& \multicolumn{2}{c}{Change from Original} & \multicolumn{2}{c}{ADE20K tokens} \\
\cmidrule(lr){2-3}\cmidrule(l){4-5}
& $1-\cos$ & PC1 corr. & 10-NN & Linear \\
\midrule
Original & -- & -- & 0.615 & 0.481 \\
+ IVR & 0.104 & 0.98 & 0.647 & 0.515 \\
\bottomrule
\end{tabular}
\caption{
\textbf{IVR changes the token features little in their dominant direction, but makes them more separable by class.} Change from Original: mean $1-\cos$ between each token without and with IVR, and median correlation of the PC1 maps without and with IVR, after the final LayerNorm on 926 ImageNet images. ADE20K tokens: 10-NN and linear token classification accuracy over 20 classes on the ADE20K validation set.
}
\label{tab:supp_ivr_explain}
\end{table}

\begin{figure*}[t]
\centering
\includegraphics[width=\textwidth]{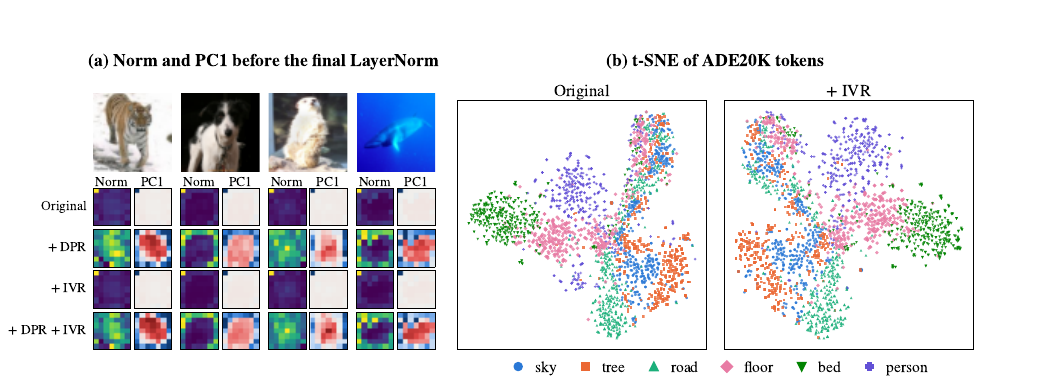}
\caption{
\textbf{IVR on PVTv2-B2-NoSN.} (a) Token norm and PC1 maps before the final LayerNorm, each with its own color scale: adding IVR leaves both nearly unchanged, with or without DPR. (b) t-SNE of ADE20K tokens from six classes: with IVR, the classes are more clearly separated.
}
\label{fig:supp_ivr_explain}
\end{figure*}

IVR leaves the attention weights unchanged and only replaces what the sink returns, so that the attention mass of the sink returns pooled image content to every spatial token (Sec.~5.2). We examine its effect on the output features of PVTv2-B2-NoSN, read after the last block as in the downstream evaluation, applying IVR directly to the original TL sink.

\noindent\textbf{IVR changes the features, but not their dominant spatial pattern.}
IVR changes the direction of the output tokens, but this change is spread over many feature directions rather than concentrated in the dominant one. The norm and PC1 maps with and without IVR are therefore nearly identical (\cref{tab:supp_ivr_explain}, \cref{fig:supp_ivr_explain}(a)), which explains why IVR has little visible effect in the norm and PC1 visualizations.

\noindent\textbf{IVR makes the features more separable by class.}
Although the dominant pattern is unchanged, tokens of the same semantic class become easier to distinguish: both 10-NN and linear token classification improve on ADE20K (\cref{tab:supp_ivr_explain}), and the classes form more clearly separated clusters (\cref{fig:supp_ivr_explain}(b)). This is consistent with the gains of IVR in the linear-probe evaluation of dense prediction (Tab.~3).

\section{Limitations and Future Work}
\label{app:limitations}

\noindent\textbf{Architectural dependence and generalization.}
Our mechanistic analysis focuses primarily on PVTv2, which employs spatial-reduction attention in its first three stages and full self-attention in the final stage. The identified mechanisms of Corner Outlier formation and attention-sink selection may not generalize directly to other hierarchical ViTs. For instance, \cref{app:corner_classes} reveals that some architectures develop the Corner Sink through the sampling geometry of downsampling convolutions rather than learned L-shaped kernels. Different attention mechanisms may also exhibit distinct sink-selection behaviors. Moreover, PVTv2 uses global average pooling (GAP) for classification, leaving open whether introducing CLS tokens or explicit registers during training would alter the formation or computational role of the Corner Sink. Controlled training experiments across architectures could help disentangle how convolutional sampling, attention design, and global aggregation jointly shape this phenomenon.

\noindent\textbf{Intervention limitations and feature interpretability.}
DPR relocates the padding-induced Corner Sink to an explicit register, removing its dominance over spatial feature norms. However, this does not necessarily restore the correspondence between feature magnitude and semantic structure. In some architectures, pre-norm features after DPR still exhibit elevated background responses, with limited foreground--background contrast in token norms, despite showing distinguishable spatial structure in their first principal component (\cref{fig:supp_dprvis_nosn,fig:supp_dprvis_transnext,fig:supp_dprvis_cswin,fig:supp_dprvis_vssd,fig:supp_dprvis_fastvlm,fig:supp_dprvis_dsocr}). This suggests that meaningful feature differences may be encoded in channel-wise patterns rather than reflected by their overall magnitudes. Thus, removing Corner Outliers alone does not guarantee semantically interpretable norm maps. Further investigation is needed to understand how other high-response patterns affect feature-norm visualizations and whether these responses contribute to downstream predictions.

\noindent\textbf{Visual feature compression and cross-modal connectors.}
Convolutional downsampling is widely used for visual feature aggregation and compression, yet our findings show that padded downsampling can introduce spatial biases unrelated to image content. This raises questions for vision-language models, where visual representations may undergo additional token reduction or cross-modal projection before entering the language model. Whether these operations preserve, amplify, or suppress padding-induced biases, and whether such biases affect the information retained under limited visual-token budgets, remains unexplored. Future work could compare padded convolutions, non-overlapping projections, and attention-based resamplers under matched token budgets and computational costs, examining the trade-offs among spatial bias, information preservation, and downstream performance.

\section{Additional Qualitative Results}
\label{app:qualitative_results}

\subsection{Corner Sink Visualization across Architectures and Model Sizes}
\label{app:feature_norm_maps}

\begin{figure*}[p]
    \centering
    \includegraphics[width=0.82\textwidth]{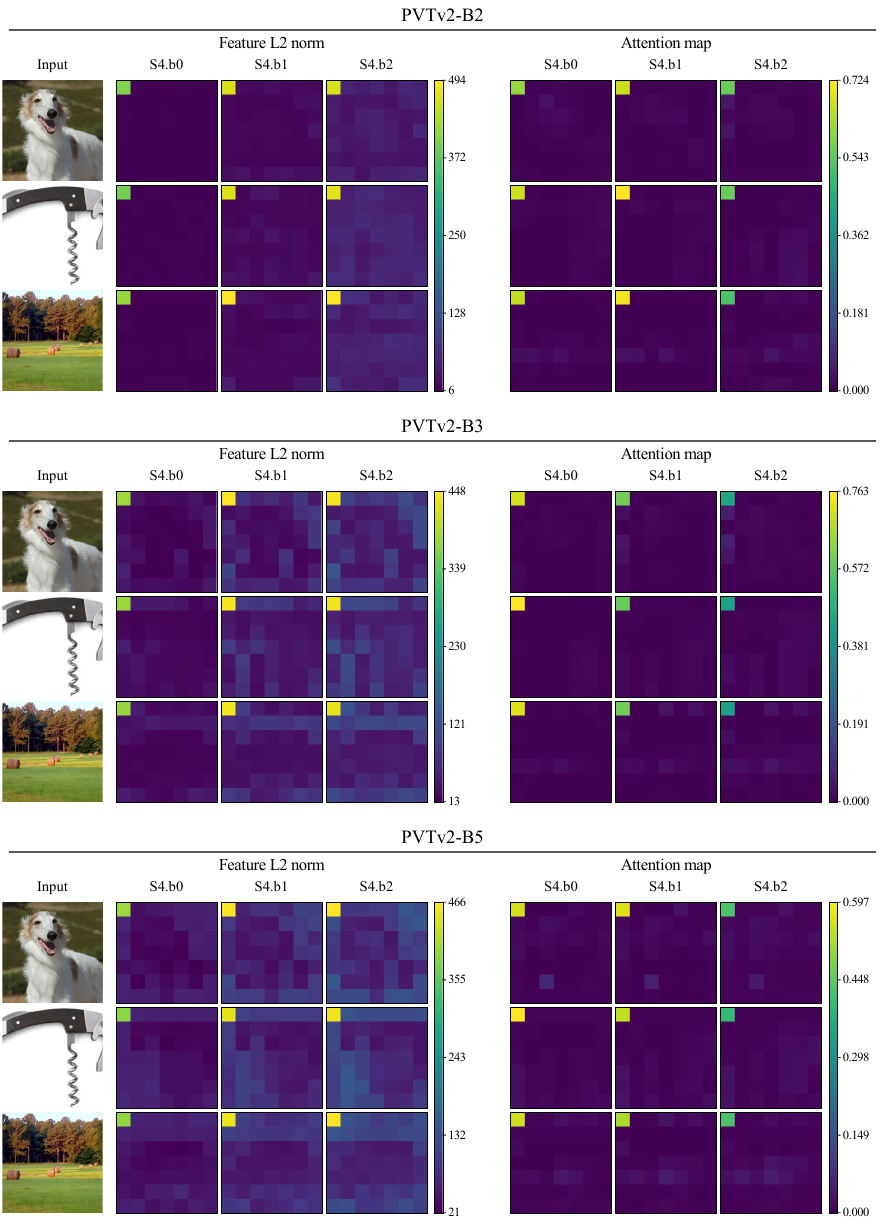}
    \caption{
    \textbf{Feature L2 norm and attention maps in the last stage of PVTv2.} Top to bottom: PVTv2-B2, B3, and B5. For each input, the left group shows the token norms and the right group the attention that each token receives, averaged over heads and queries, for the last three blocks. Within each model, the maps of each group share one linear color scale, given by the color bar on the right.
    }
    \label{fig:supp_e1_pvtv2}
\end{figure*}

\begin{figure*}[p]
    \centering
    \includegraphics[width=\textwidth]{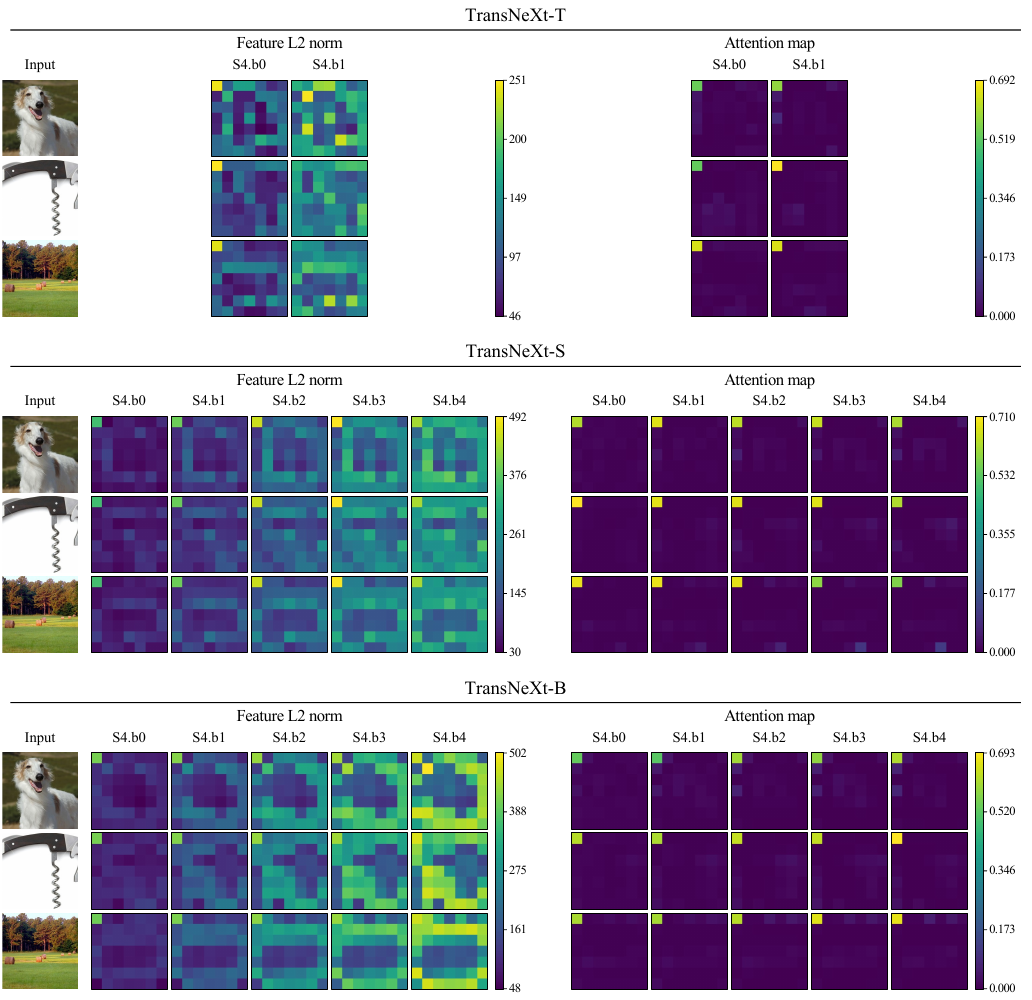}
    \caption{
    \textbf{Feature L2 norm and attention maps in the last stage of TransNeXt.} Top to bottom: TransNeXt-T, S, and B. Layout as in \cref{fig:supp_e1_pvtv2}, but showing all blocks of Stage~4, starting from S4.b0, where $R_{\mathrm{TL}}$ peaks; TransNeXt-T has two blocks in Stage~4.
    }
    \label{fig:supp_e1_transnext}
\end{figure*}

\begin{figure*}[p]
    \centering
    \includegraphics[width=0.625\textwidth]{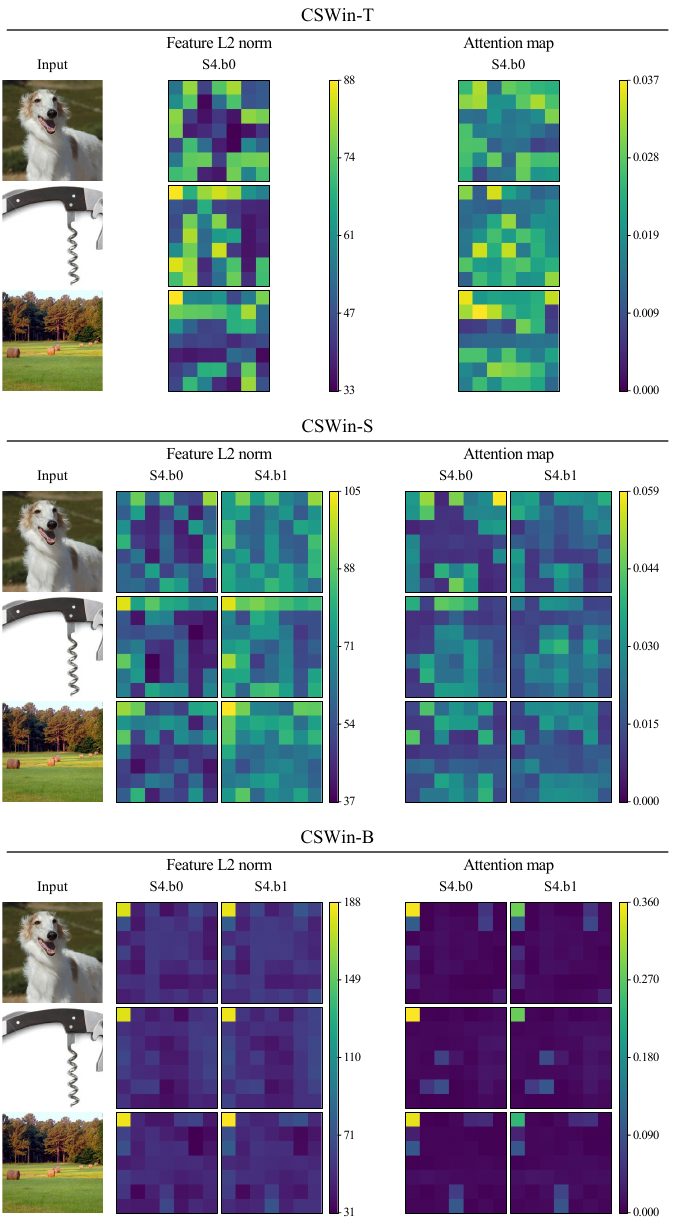}
    \caption{
    \textbf{Feature L2 norm and attention maps in the last stage of CSWin.} Top to bottom: CSWin-T, S, and B. Layout as in \cref{fig:supp_e1_pvtv2}; only Stage~4 uses global attention, with one block in CSWin-T and two in CSWin-S and CSWin-B. Only CSWin-B shows a Corner Sink; in CSWin-T and CSWin-S, neither the norm nor the attention concentrates on TL.
    }
    \label{fig:supp_e1_cswin}
\end{figure*}

\begin{figure*}[p]
    \centering
    \includegraphics[width=0.82\textwidth]{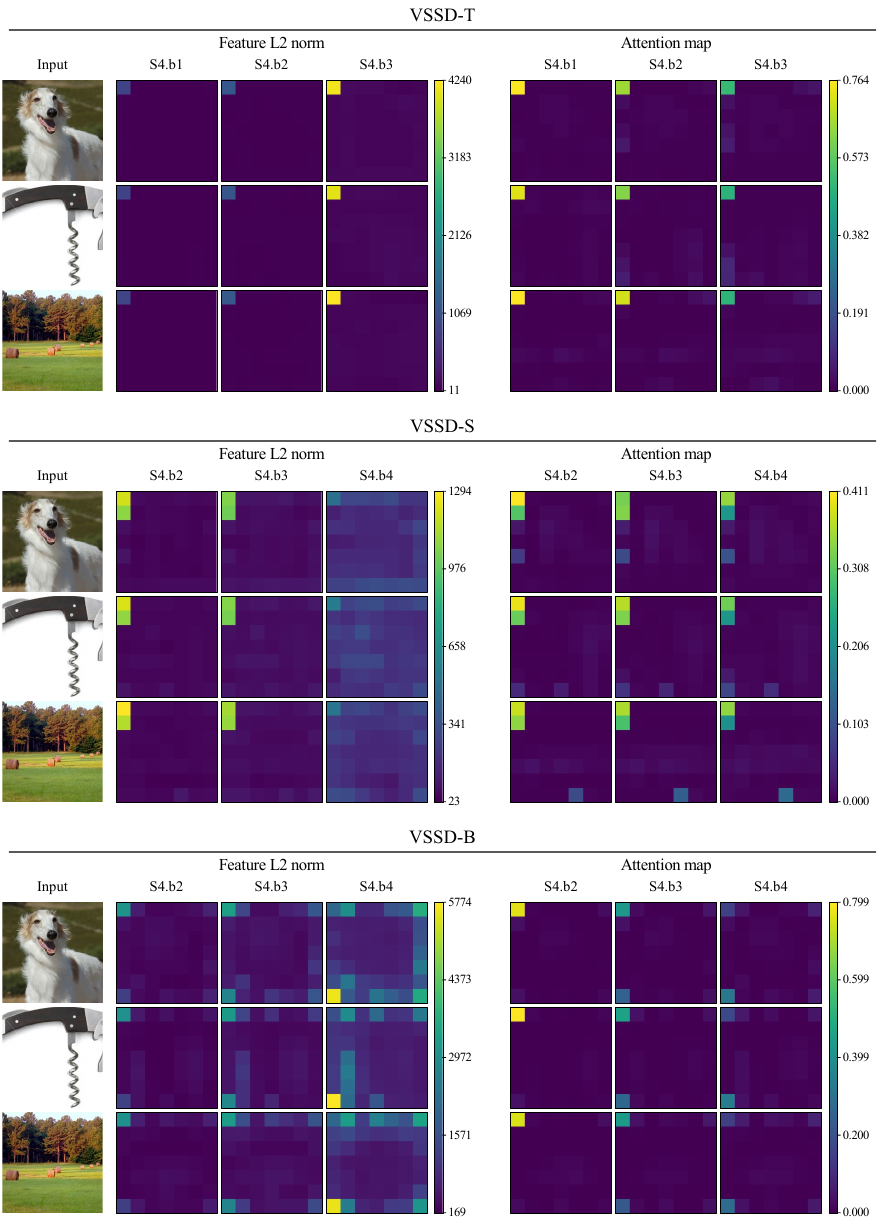}
    \caption{
    \textbf{Feature L2 norm and attention maps in the last stage of VSSD.} Top to bottom: VSSD-T, S, and B. Layout as in \cref{fig:supp_e1_pvtv2}. In VSSD-S, the token directly below TL, at position $(1,0)$, also receives sink attention, and in the earlier blocks shown it also has a high norm. VSSD-B differs from the other sizes: TL is the Corner Sink in the earlier blocks of Stage~4, whereas in the last block a Corner Sink forms at the bottom-left (BL) corner, with a higher norm than TL but a weaker attention concentration.
    }
    \label{fig:supp_e1_vssd}
\end{figure*}

\begin{figure*}[p]
    \centering
    \includegraphics[width=0.625\textwidth]{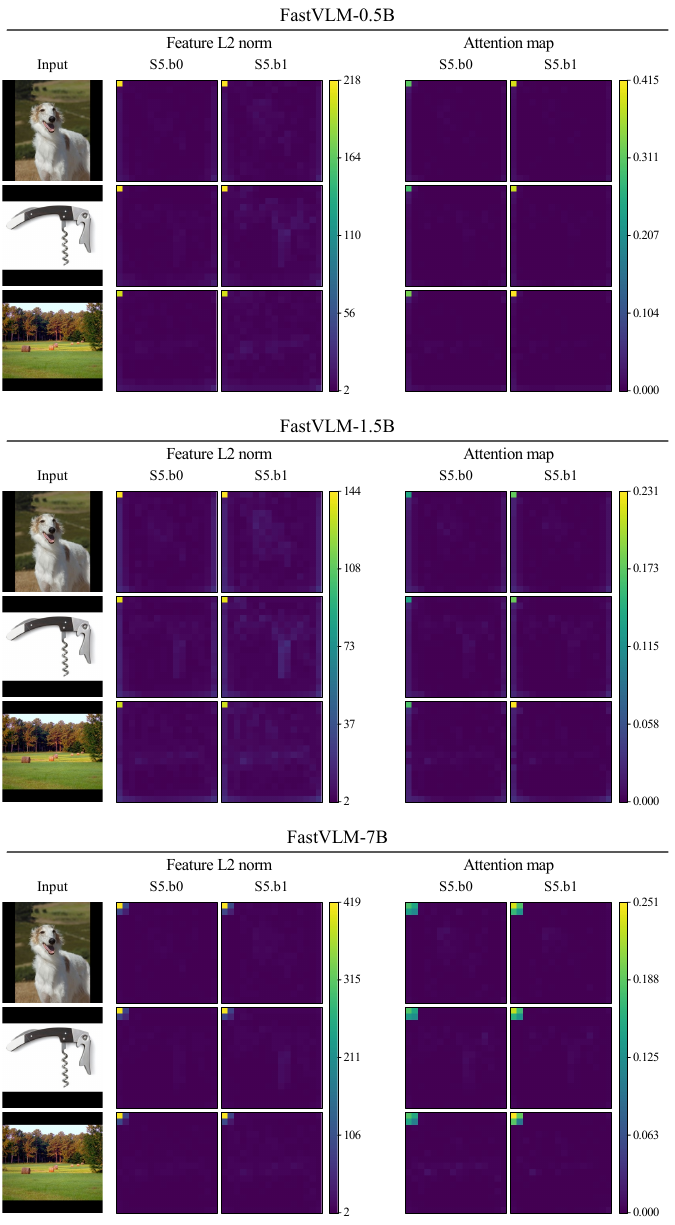}
    \caption{
    \textbf{Feature L2 norm and attention maps in the last stage of the FastViTHD encoders of FastVLM.} Top to bottom: FastVLM-0.5B, 1.5B, and 7B. Layout as in \cref{fig:supp_e1_pvtv2}; the last stage (Stage~5) has two blocks. Inputs are padded to a square and resized to $1024\times1024$, following the official preprocessing. In FastVLM-7B, besides TL, the three tokens adjacent to it also receive sink attention, so the sink covers a $2\times2$ block at the corner.
    }
    \label{fig:supp_e1_fastvlm}
\end{figure*}

\begin{figure*}[p]
    \centering
    \includegraphics[width=0.78\textwidth]{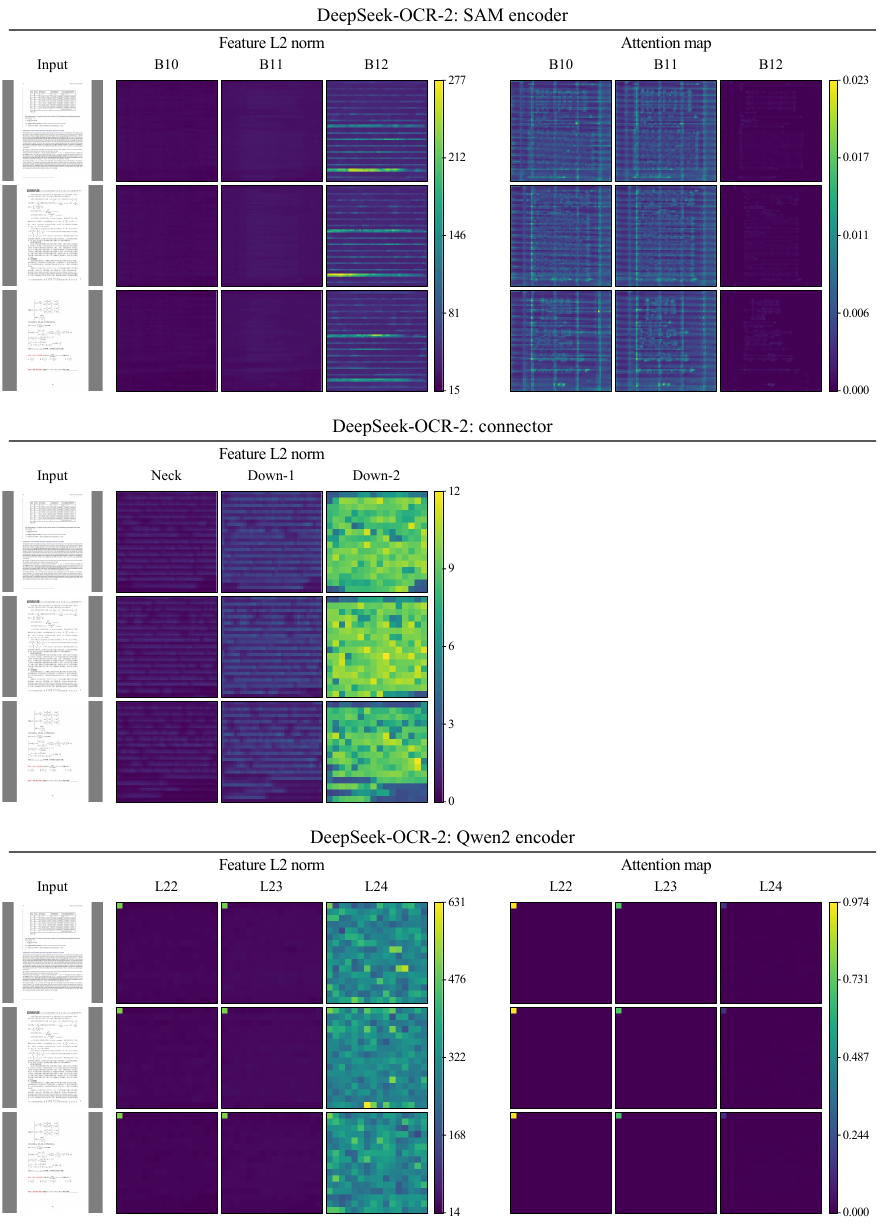}
    \caption{
    \textbf{Feature L2 norm and attention maps of DeepSeek-OCR-2} on three random OmniDocBench pages (global view, $1024\times1024$). Top: last three blocks of the SAM encoder; B10 and B11 attend within $14\times14$ windows, so their attention maps are averaged over the queries of each window, whereas B12 uses global attention. Middle: the convolutional connector, \ie, the neck and the two stride-2 convolutions, which have no attention. Bottom: last three layers of the Qwen2 encoder, which takes the image tokens followed by the same number of learnable queries. Image tokens attend to all image tokens without a causal mask, and we show only the image tokens and the attention among them. In the Qwen2 encoder, the Corner Sink persists up to L23, the second-to-last layer; in the last layer, the norms of the other tokens rise and the attention to TL weakens.
    }
    \label{fig:supp_e1_dsocr}
\end{figure*}

\noindent\textbf{Setting.}
\Cref{fig:supp_e1_pvtv2,fig:supp_e1_transnext,fig:supp_e1_cswin,fig:supp_e1_vssd,fig:supp_e1_fastvlm,fig:supp_e1_dsocr} show the feature L2 norm (left) and the attention map (right) in the last stage of each encoder family, which uses global self-attention in all models, for three sizes from small to large. By default, we show at most the last three blocks of this stage. Within each model, all norm maps share one color scale, and so do all attention maps. TransNeXt reaches its largest $R_{\mathrm{TL}}$ at S4.b0 (\cref{tab:supp_models}), so we show all blocks of its Stage~4. For DeepSeek-OCR-2, we show the SAM encoder, the connector, and the Qwen2 encoder on three OmniDocBench pages.

\noindent\textbf{Observations.}
The maps share four properties across encoder families. First, in every model that forms a Corner Sink, it is a single token at TL whose position does not depend on the input: on all inputs shown, the same corner token has the largest norm and receives the largest share of attention. Second, the high-norm token and the attention sink coincide, so the Corner Sink is both a norm outlier and an attention sink. Third, within most families, the sizes share the same pattern and differ mainly in strength, consistent with \cref{fig:supp_rtl_sizes}; the exceptions are discussed below. Fourth, the attention on TL lasts at least as long as its norm dominance: when the norm dominance of TL decays in the last blocks, the attention can still stay on TL. Three cases deviate from this picture. CSWin-T and CSWin-S form no Corner Sink (\cref{fig:supp_e1_cswin}). In the last block of VSSD-B, a Corner Sink with a higher norm but weaker attention forms at BL (\cref{fig:supp_e1_vssd}). In FastVLM-7B, the three tokens adjacent to TL also receive sink attention (\cref{fig:supp_e1_fastvlm}).

\clearpage
\onecolumn
\subsection{LOST across Architectures}
\label{app:lost_xarch}

\begin{figure*}[!htb]
    \centering
    \includegraphics[width=\textwidth]{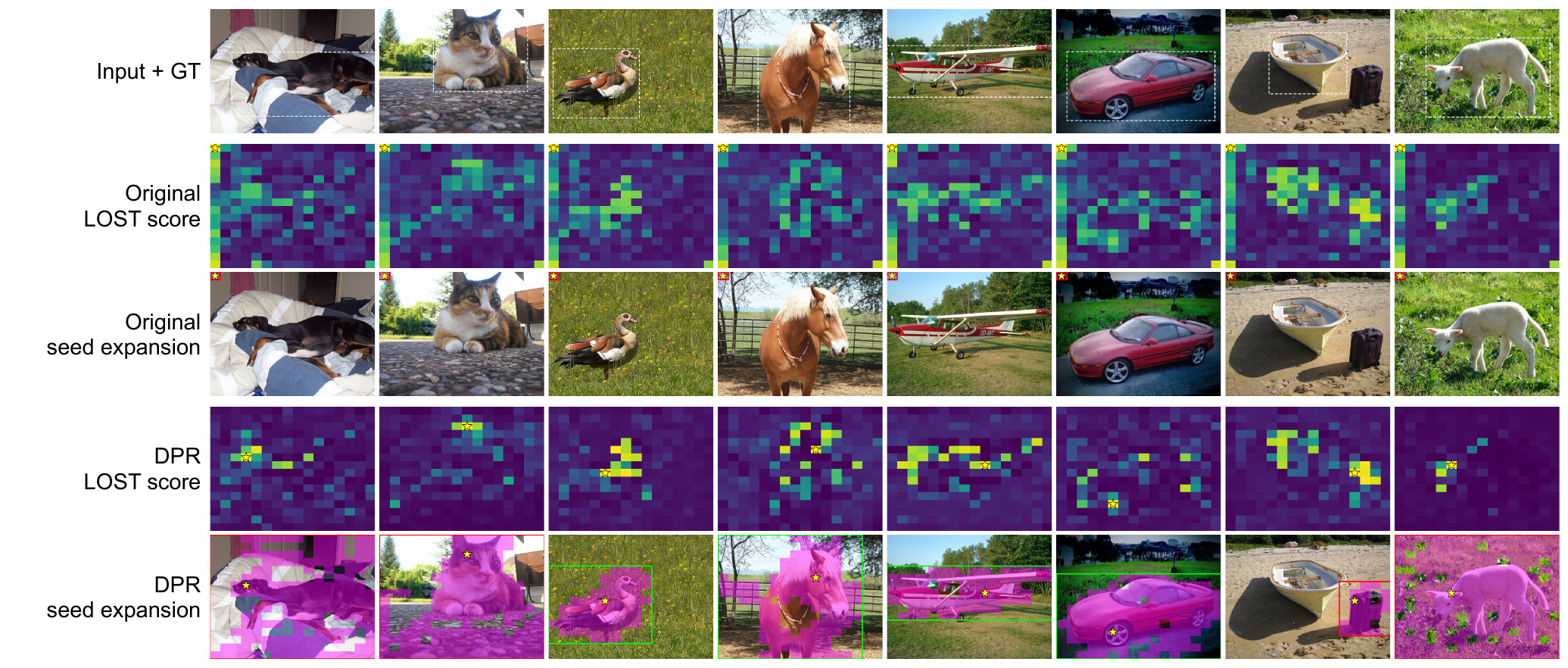}
    \caption{
    \textbf{LOST on FastVLM without and with DPR} (S5.b0, $1024\times1024$). As in PVTv2-B2-NoSN, the TL outlier is the seed of the Original model in all eight images, and the predicted box collapses to the corner; with DPR, the seed leaves TL in all eight images. Layout as in \cref{fig:supp_lost}.
    }
    \label{fig:supp_lost_fastvlm}
\end{figure*}

\begin{figure*}[!htb]
    \centering
    \includegraphics[width=\textwidth]{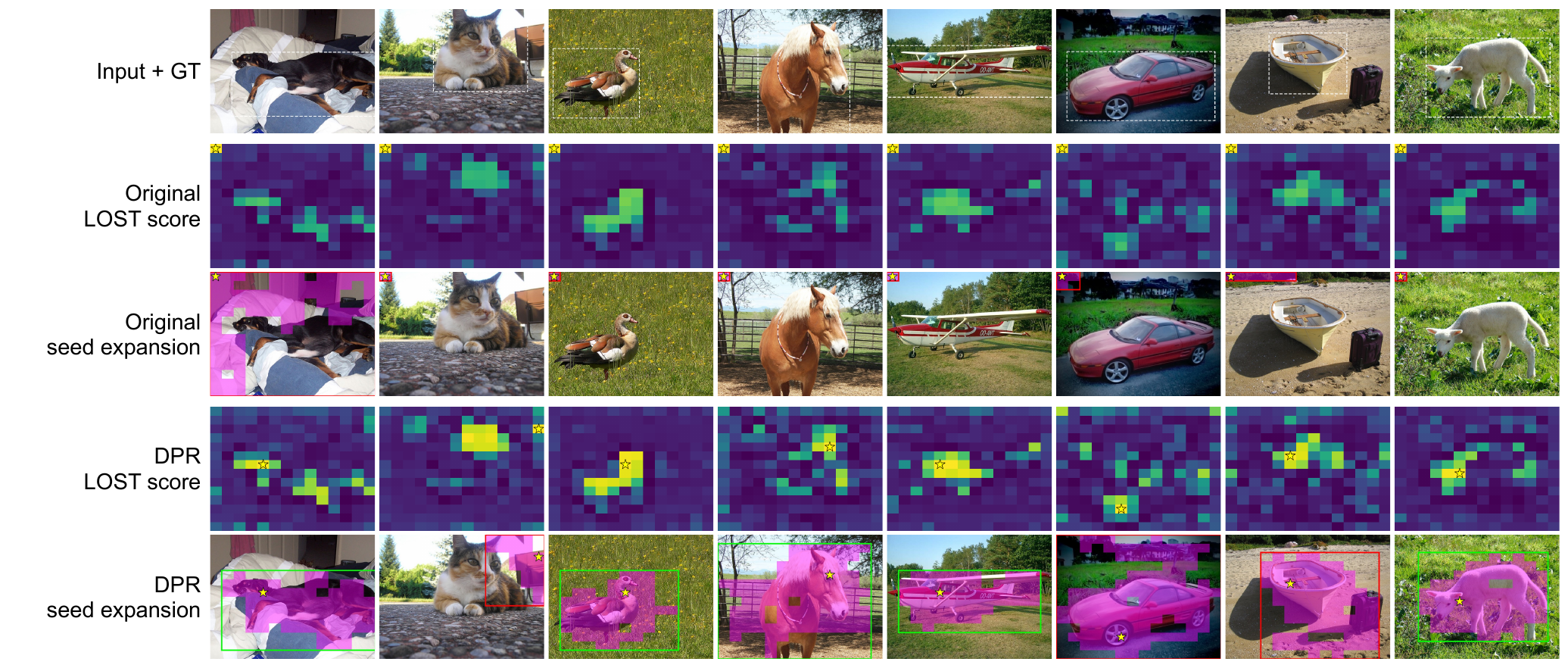}
    \caption{
    \textbf{LOST on VSSD-S without and with DPR} (S4.b0). As in PVTv2-B2-NoSN, the TL outlier is the seed of the Original model in all eight images; with DPR, the seed leaves TL in all eight images. Layout as in \cref{fig:supp_lost}.
    }
    \label{fig:supp_lost_vssd}
\end{figure*}

\begin{figure*}[!htb]
    \centering
    \includegraphics[width=\textwidth]{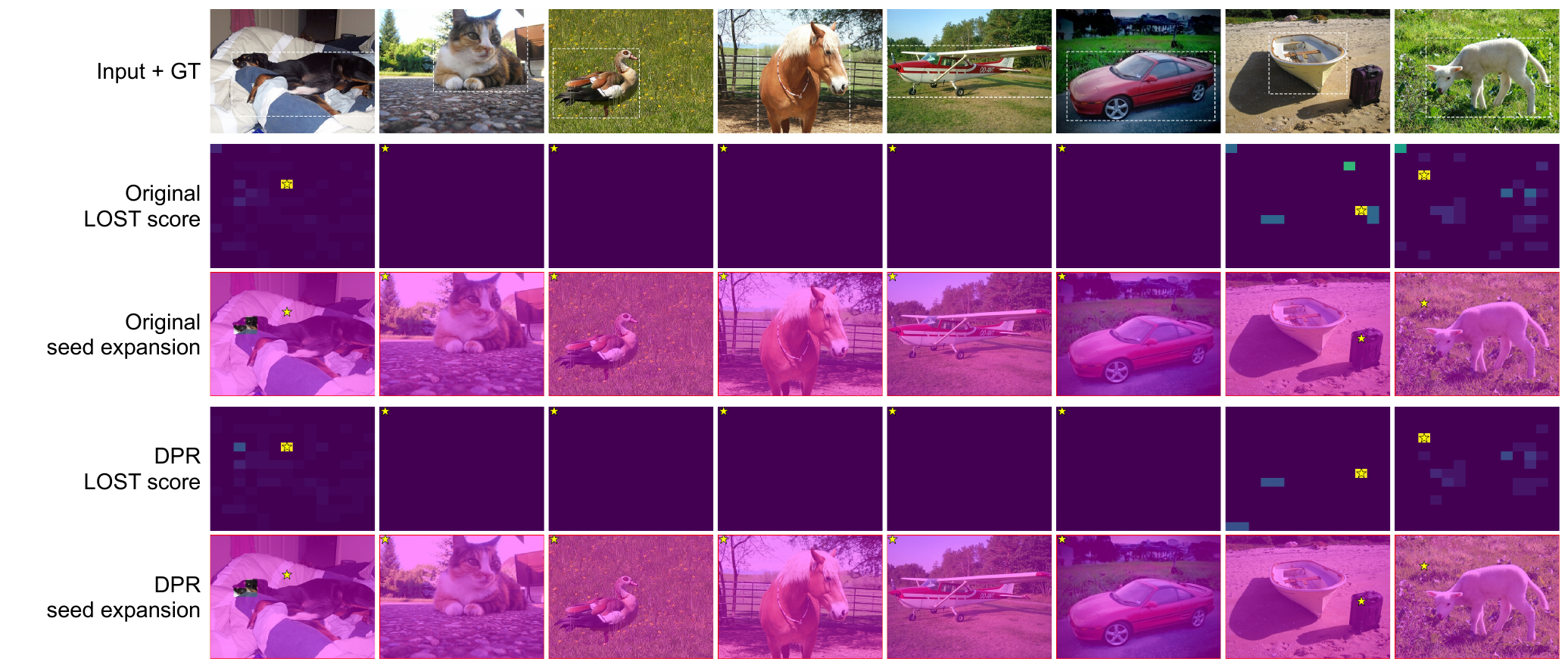}
    \caption{
    \textbf{LOST on CSWin-B without and with DPR} (S4.b0). The graph is nearly complete for both models, so the seed expansion covers the whole image. Where all patches have the same degree, the seed lies on TL only because LOST then takes the first token. Layout as in \cref{fig:supp_lost}.
    }
    \label{fig:supp_lost_cswin}
\end{figure*}

\begin{figure*}[!htb]
    \centering
    \includegraphics[width=\textwidth]{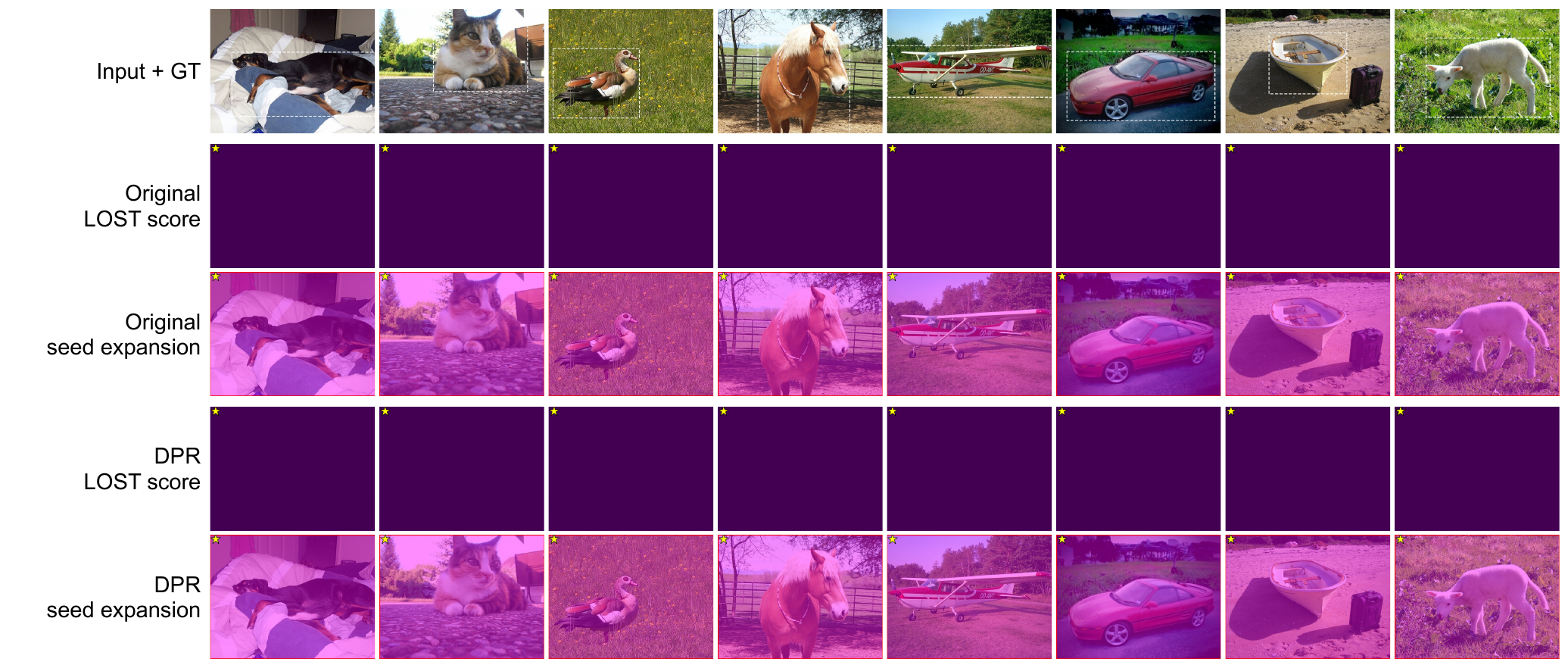}
    \caption{
    \textbf{LOST on TransNeXt-B without and with DPR} (S4.b0). All patches have the same degree for both models, so the prediction is the whole image; TL is not an outlier in these keys. Layout as in \cref{fig:supp_lost}.
    }
    \label{fig:supp_lost_transnext}
\end{figure*}

\Cref{fig:supp_lost_fastvlm,fig:supp_lost_vssd,fig:supp_lost_cswin,fig:supp_lost_transnext} show LOST on the other four encoders of \cref{app:lost} with the same eight images as \cref{fig:supp_lost}. In each encoder, both models use the best configuration of DPR in the last stage (\cref{tab:supp_lost}).

\clearpage
\subsection{Spatial Features after DPR}
\label{app:dpr_vis}

\begin{figure*}[!htbp]
    \centering
    \includegraphics[width=0.85\textwidth]{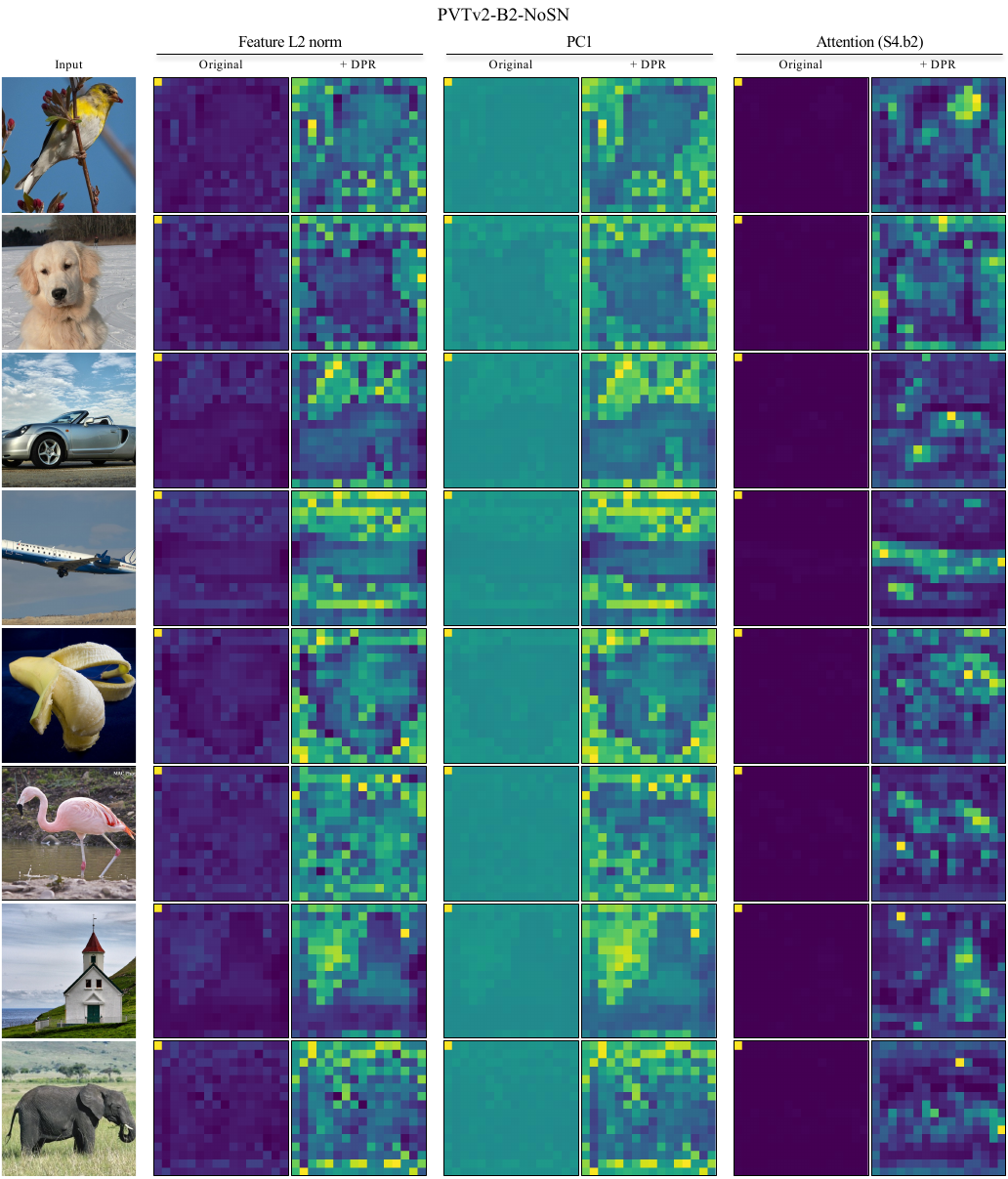}
    \caption{
    \textbf{DPR on PVTv2-B2-NoSN (S4.b2).} Columns: input, feature L2 norm, PC1, and attention, each without and with DPR. Without DPR, TL dominates the norm and the attention, and PC1 is nearly uniform. With DPR, the norm and PC1 follow the objects, and the attention spreads over the object tokens.
    }
    \label{fig:supp_dprvis_nosn}
\end{figure*}

\begin{figure*}[!htbp]
    \centering
    \includegraphics[width=0.85\textwidth]{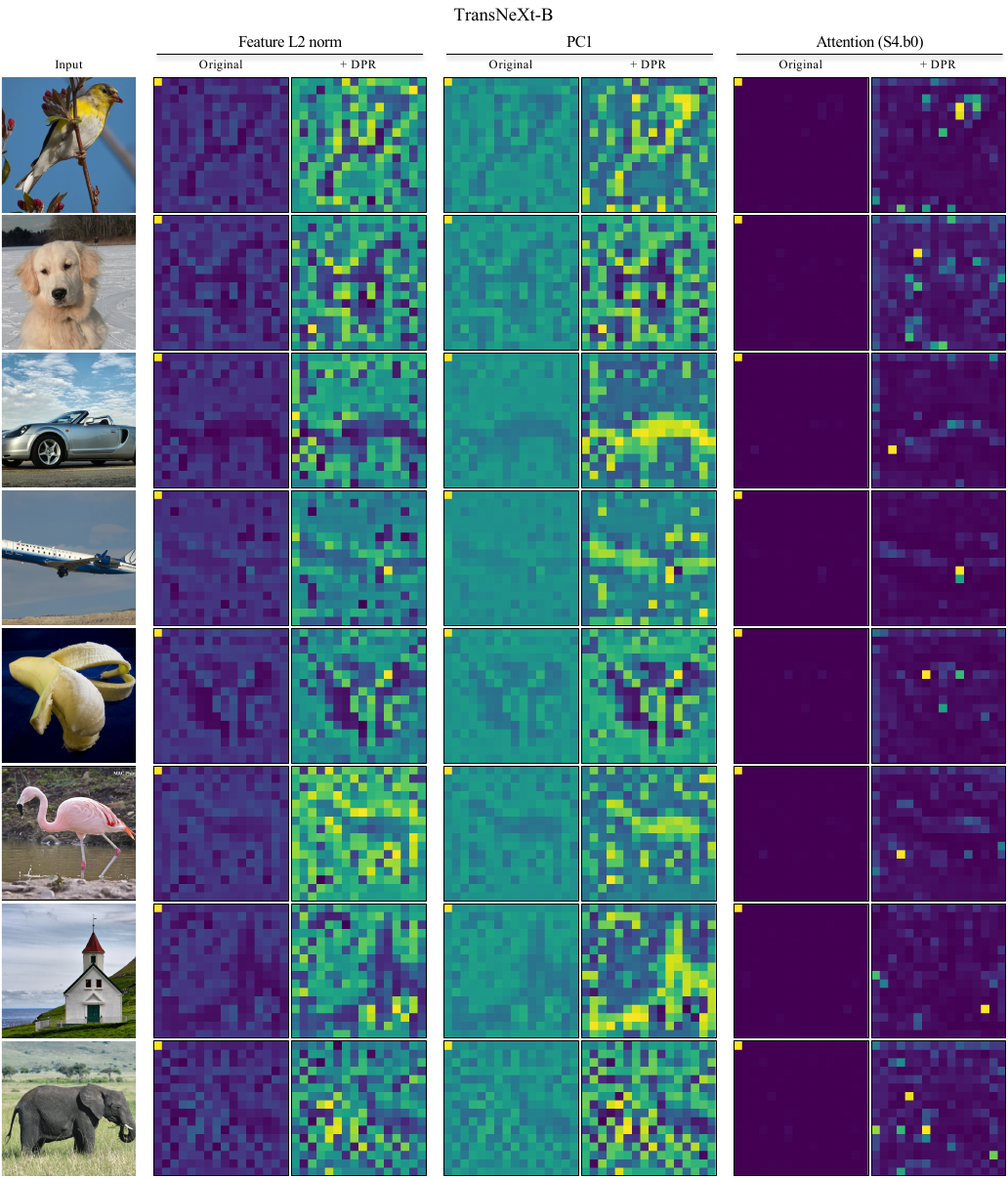}
    \caption{
    \textbf{DPR on TransNeXt-B (S4.b0).} Without DPR, TL dominates the attention, while the norm and PC1 already show some structure. With DPR, the objects become clearer in the norm and PC1, and the attention moves to a few spatial tokens. Layout as in \cref{fig:supp_dprvis_nosn}.
    }
    \label{fig:supp_dprvis_transnext}
\end{figure*}

\begin{figure*}[!htbp]
    \centering
    \includegraphics[width=0.85\textwidth]{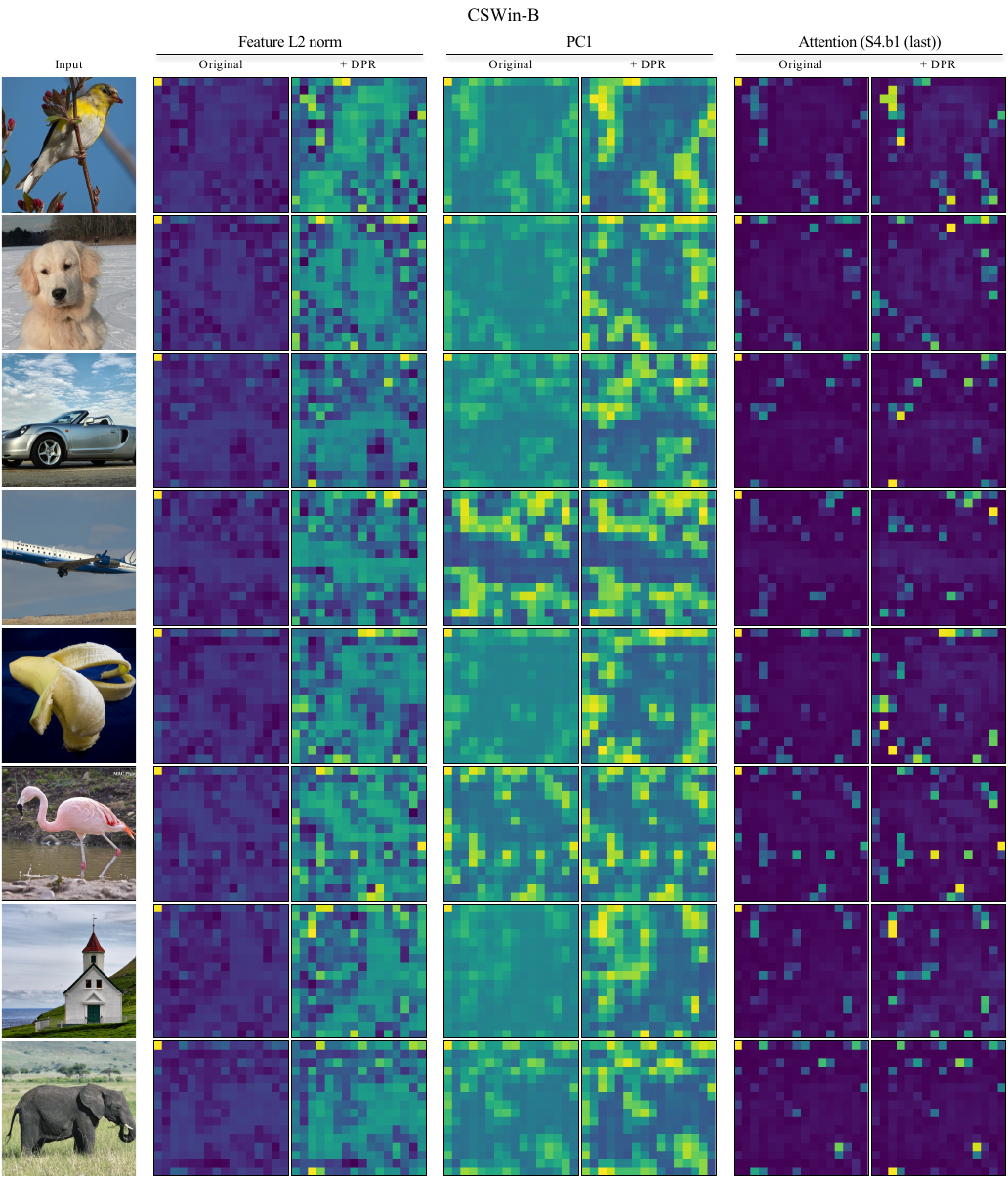}
    \caption{
    \textbf{DPR on CSWin-B (S4.b1).} Without DPR, TL is the brightest token in the norm, and the attention spreads over many tokens. With DPR, TL disappears, but tokens along the top and left borders become brighter in the norm and PC1, in line with the change of the border discussed in \cref{app:cross_arch_evaluation}. Layout as in \cref{fig:supp_dprvis_nosn}.
    }
    \label{fig:supp_dprvis_cswin}
\end{figure*}

\begin{figure*}[!htbp]
    \centering
    \includegraphics[width=0.85\textwidth]{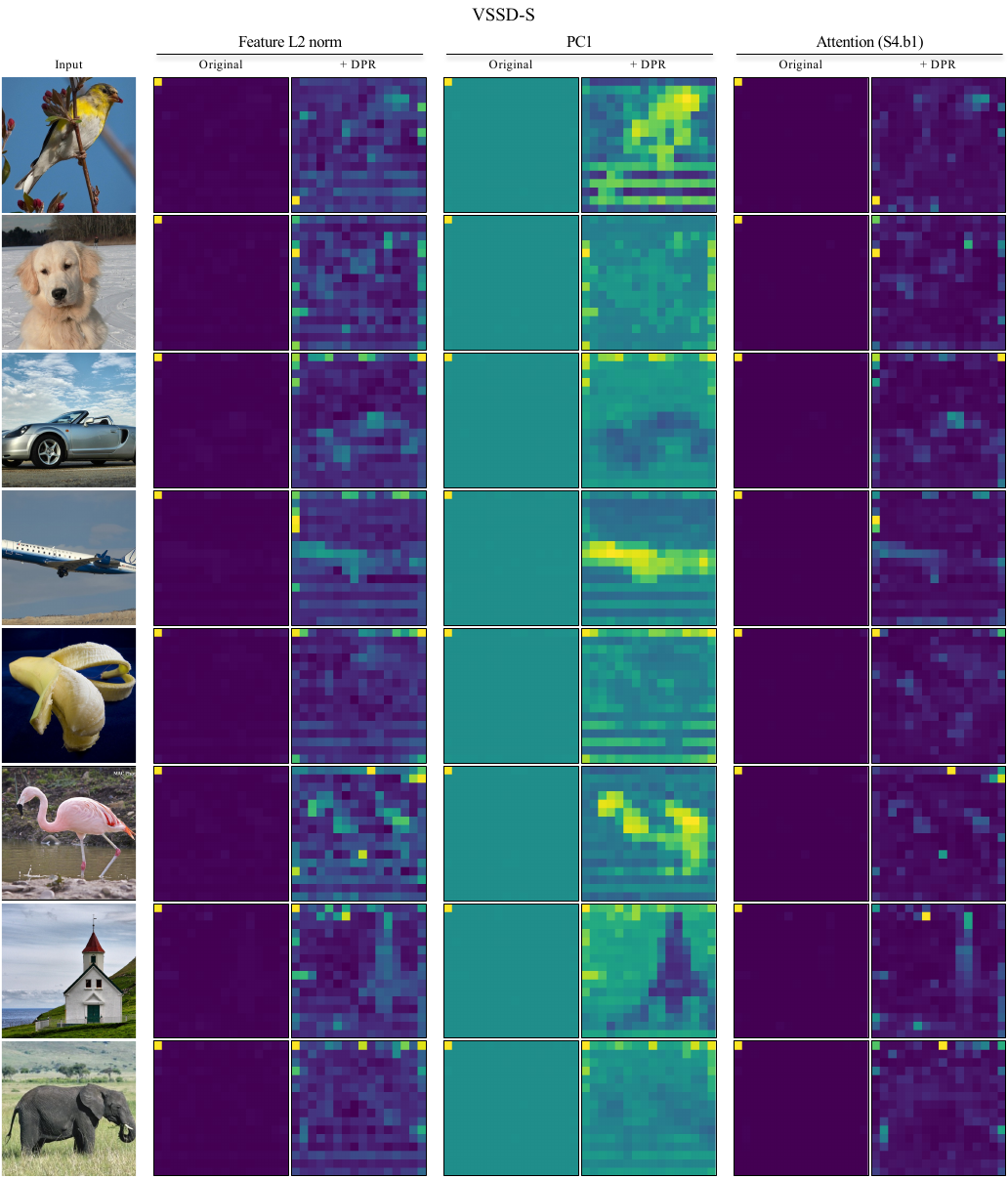}
    \caption{
    \textbf{DPR on VSSD-S (S4.b1).} Without DPR, TL dominates the norm and the attention, and PC1 is uniform. With DPR, PC1 outlines the objects, while tokens along the top and left borders become brighter, as in CSWin-B. Layout as in \cref{fig:supp_dprvis_nosn}.
    }
    \label{fig:supp_dprvis_vssd}
\end{figure*}

\begin{figure*}[!htbp]
    \centering
    \includegraphics[width=0.85\textwidth]{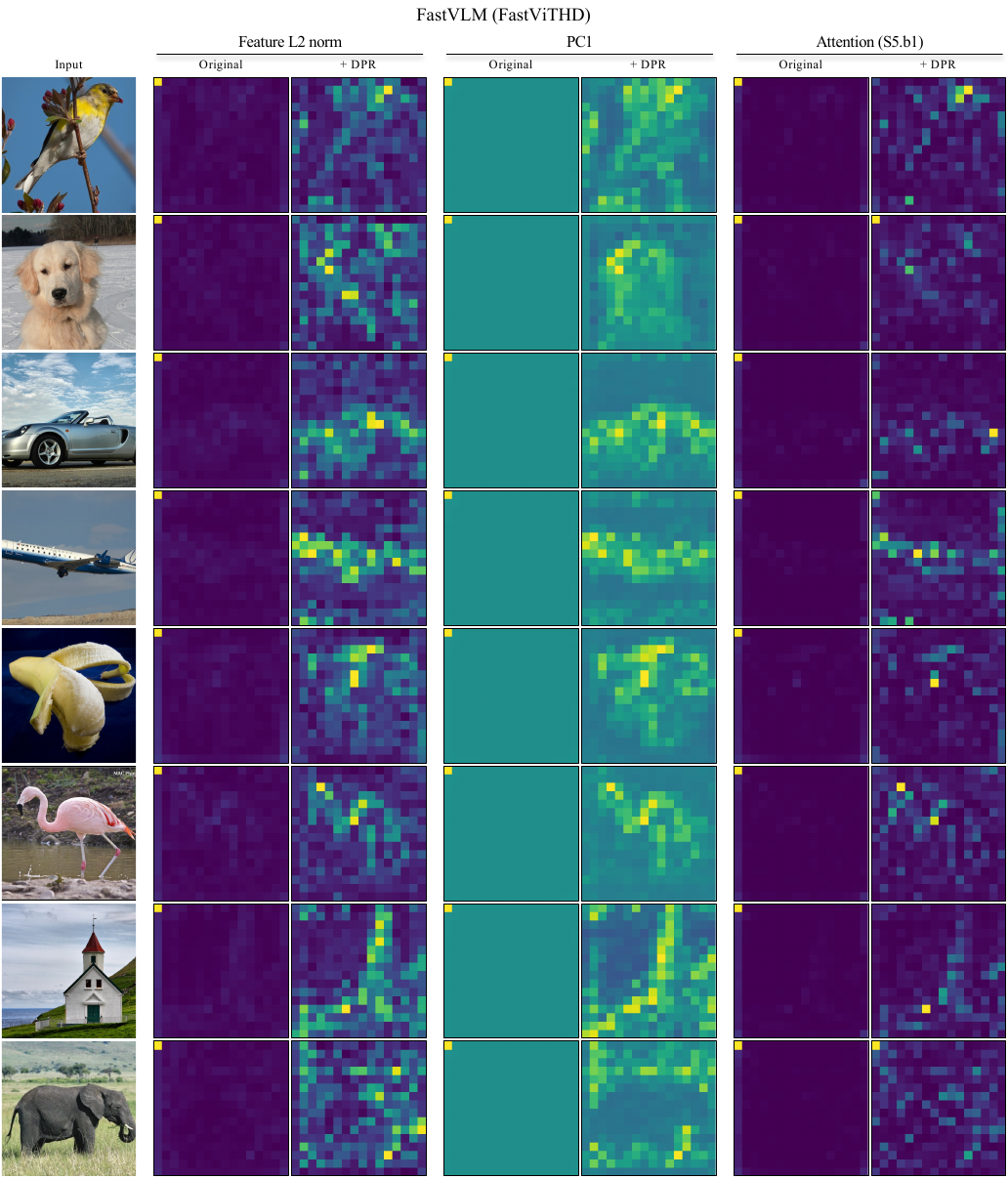}
    \caption{
    \textbf{DPR on FastVLM (S5.b1, $1024\times1024$).} Without DPR, TL dominates the norm and the attention, and PC1 is uniform. With DPR, the norm and PC1 follow the objects. Layout as in \cref{fig:supp_dprvis_nosn}.
    }
    \label{fig:supp_dprvis_fastvlm}
\end{figure*}

\begin{figure*}[!htbp]
    \centering
    \includegraphics[width=0.85\textwidth]{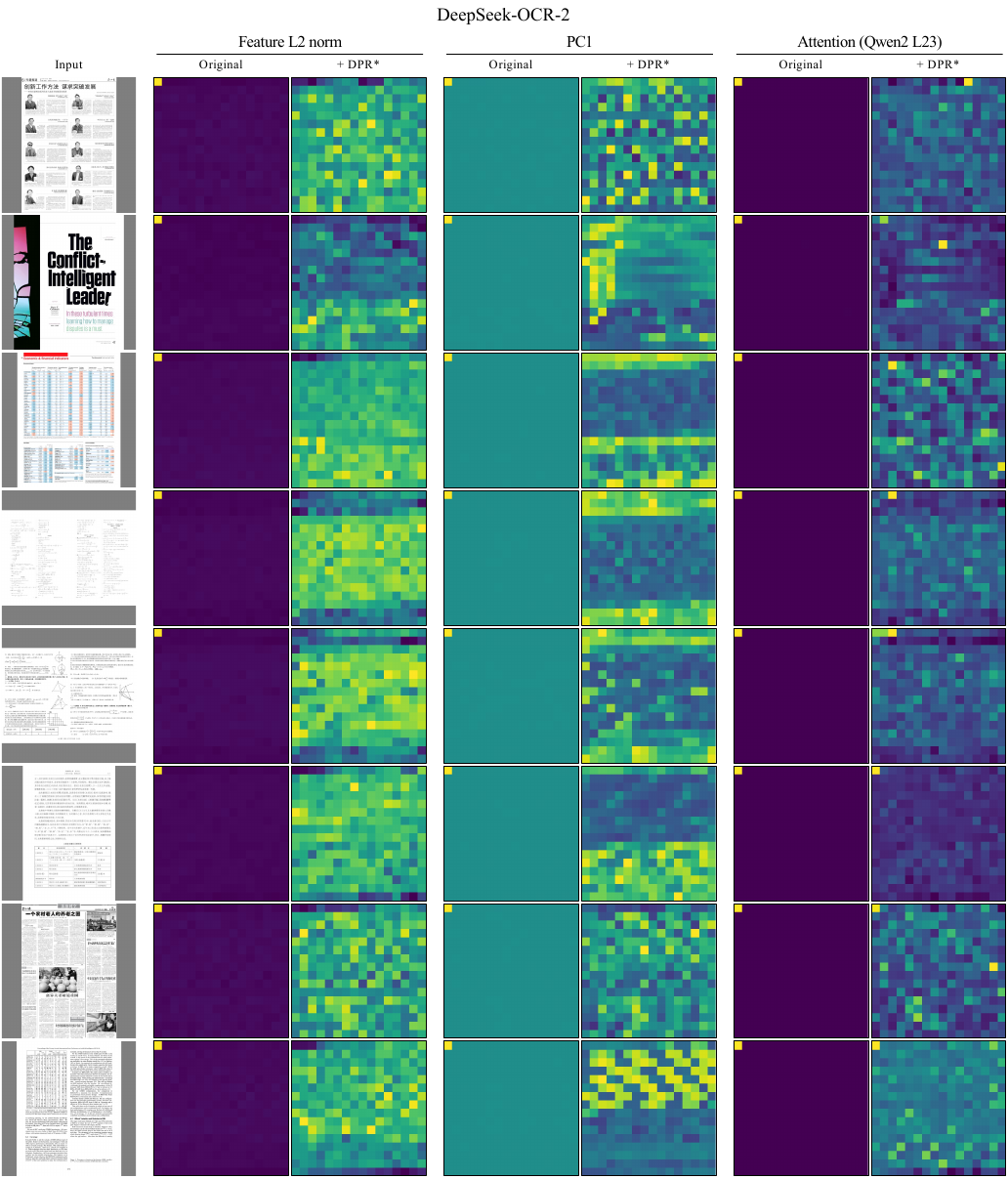}
    \caption{
    \textbf{DPR$^\ast$ on DeepSeek-OCR-2.} DPR$^\ast$ additionally places the register at sequence position zero (Sec.~5.3). Without DPR$^\ast$, TL dominates the norm and the attention, and PC1 is uniform. With DPR$^\ast$, the norm and PC1 reveal the text lines and the layout of the page. Layout as in \cref{fig:supp_dprvis_nosn}.
    }
    \label{fig:supp_dprvis_dsocr}
\end{figure*}

\Cref{fig:supp_dprvis_nosn,fig:supp_dprvis_transnext,fig:supp_dprvis_cswin,fig:supp_dprvis_vssd,fig:supp_dprvis_fastvlm,fig:supp_dprvis_dsocr} compare the Original model with DPR in each encoder (DPR$^\ast$ for DeepSeek-OCR-2) on eight ImageNet-1K validation images, or eight OmniDocBench pages for DeepSeek-OCR-2. For each model, we show the block of \cref{tab:supp_models}: the feature L2 norm of the block output before the final normalization, its first principal component (PC1), and the attention that each spatial token receives, averaged over the spatial queries and heads. IVR is not applied, and the register is not drawn. Each norm and attention map has its own color scale, and PC1 is shown on $[-1, 1]$.

\end{document}